\RequirePackage{silence}
\documentclass[a4paper,twoside,twocolumn,9pt]{article}
\usepackage{extsizes}
\usepackage[super,sort&compress,comma]{natbib}
\usepackage[left=2.25cm, right=2.25cm, top=2cm, bottom=2.25cm]{geometry}
\usepackage{mathptmx}
\usepackage{sectsty}
\usepackage{graphicx}
\usepackage[format=plain,justification=justified,singlelinecheck=false,font={stretch=1.125,small,sf},labelfont=bf,labelsep=space]{caption}
\usepackage{float}
\usepackage{fancyhdr}
\usepackage{fnpos}
\usepackage[english]{babel}
\addto{\captionsenglish}{%
  
}
\usepackage{array}
\usepackage{droidsans}
\usepackage{charter}
\usepackage[T1]{fontenc}
\DeclareFontShape{T1}{cmtt}{b}{n}{<->ssub*cmtt/m/n}{}
\DeclareFontShape{T1}{cmtt}{bx}{n}{<->ssub*cmtt/m/n}{}

\usepackage[dvipsnames]{xcolor}
\usepackage{setspace}
\usepackage[compact]{titlesec}
\usepackage[hyperfootnotes=false]{hyperref}

\definecolor{cream}{RGB}{222,217,201}
\definecolor{rscbar}{RGB}{140,157,175}
\usepackage{colortbl}
\definecolor{stagefill}{HTML}{E0E0E0}
\newcommand{\stage}[1]{{\setlength{\fboxsep}{0pt}\colorbox{stagefill}{\makebox[\dimexpr\linewidth-3pt\relax]{\rule[-0.45ex]{0pt}{2.1ex}#1}}}}
\usepackage{tcolorbox}
\newtcolorbox{answerbox}[1]{colback=rscbar!12, colframe=rscbar, colbacktitle=rscbar!40, coltitle=black, boxrule=0.5pt, arc=0pt, left=4pt, right=4pt, top=3pt, bottom=3pt, toptitle=1pt, bottomtitle=1pt, fonttitle=\sffamily\bfseries\small, title={#1}, before skip=8pt, after skip=8pt}

\usepackage{amsmath}
\usepackage{amssymb}
\usepackage{booktabs}
\usepackage{multirow}
\usepackage{tabularx}
\usepackage{longtable}
\usepackage{etoolbox}
\newsavebox{\RPPtabbox}
\BeforeBeginEnvironment{tabular}{\begin{lrbox}{\RPPtabbox}}
\AfterEndEnvironment{tabular}{\end{lrbox}\ifdim\wd\RPPtabbox>\linewidth\resizebox{\linewidth}{!}{\usebox{\RPPtabbox}}\else\usebox{\RPPtabbox}\fi}
\usepackage[expansion=false,nopatch=footnote]{microtype}
\hypersetup{
  hidelinks,
  breaklinks=true,
  pdftitle={Does machine learning on Raman spectra still need preprocessing? A benchmark from chemometrics to tabular foundation models},
  pdfauthor={Koddenbrock, Lange, Rodner},
}
\usepackage[capitalize,nameinlink]{cleveref}
\crefname{figure}{Fig.}{Figs.}
\Crefname{figure}{Fig.}{Figs.}
\newcommand{\ESI}{SI}
\newcommand{\numDatasets}{70}
\newcommand{\numTargets}{162}

\newcommand{\numModelFamilies}{5}
\newcommand{\numRecipes}{26}
\newcommand{\numOtherRecipes}{\the\numexpr\numRecipes-1\relax}
\newcommand{\numDomains}{4}
\newcommand{\numStudyOneDatasets}{46}
\newcommand{\numStudyOneTargets}{118}
\newcommand{\numStudyOneModels}{15}
\newcommand{\numStudyOneRegModels}{14}
\newcommand{\numStudyOneRegTargets}{106}
\newcommand{\numStudyOneRegDatasets}{34}

\newcommand{\numStudyOneClsTargets}{12}

\newcommand{\numStudyOneRegConfigs}{364}

\newcommand{\numStudyTwoModels}{9}
\newcommand{\numStudyNineDatasets}{10}
\newcommand{\numStudyNineTargets}{15}

\newcommand{\methoddefaults}[1]{\par\smallskip\noindent{\small\textbf{Defaults:} #1.}\par\smallskip}

\usepackage[nowarn,nonumberlist,nopostdot,nogroupskip]{glossaries}
\setacronymstyle{long-short}
\makenoidxglossaries
\glsdisablehyper
\newacronym{snv}{SNV}{standard normal variate}
\newacronym{msc}{MSC}{multiplicative scatter correction}
\newacronym{emsc}{EMSC}{extended multiplicative scatter correction}
\newacronym{pls}{PLS}{partial least squares}
\newacronym{pcr}{PCR}{principal component regression}
\newacronym{rbf}{RBF}{radial basis function}
\newacronym{svm}{SVM}{support vector machine}
\newacronym{rf}{RF}{random forest}
\newacronym{gbm}{GBM}{LightGBM gradient boosting}
\newacronym{xgb}{XGB}{XGBoost}
\newacronym{cnn}{CNN}{convolutional neural network}
\newacronym{sers}{SERS}{surface-enhanced Raman scattering}
\newacronym{cd}{CD}{critical difference}
\newacronym{rmse}{RMSE}{root mean squared error}
\newacronym{rocauc}{ROC AUC}{area under the receiver operating characteristic curve}
\newacronym{snr}{SNR}{signal-to-noise ratio}
\newacronym{sg}{SG}{Savitzky--Golay}
\newacronym{asls}{AsLS}{asymmetric least squares}
\newacronym{gcu}{GCU}{global compositional unmixing}
\newacronym{lvse}{LVSE}{local vibrational subspace encoding}
\newacronym[sort=kNN]{knn}{$k$NN}{$k$-nearest neighbors}
\newacronym{pcalda}{PCA-LDA}{principal component analysis followed by linear discriminant analysis}
\newacronym{plsda}{PLS-DA}{partial least squares discriminant analysis}
\newacronym{nipals}{NIPALS}{non-linear iterative partial least squares}
\newacronym{svr}{SVR}{support vector regression}
\newacronym{airpls}{airPLS}{adaptive iteratively reweighted penalized least squares}
\newacronym{arpls}{arPLS}{asymmetrically reweighted penalized least squares}
\newacronym{bc}{BC}{baseline correction}
\newacronym{crr}{CRR}{cosmic-ray removal}
\newacronym{nmf}{NMF}{non-negative matrix factorization}
\newacronym{cv}{CV}{cross-validation}
\newacronym{nir}{NIR}{near-infrared}
\newacronym{mir}{MIR}{mid-infrared}
\newacronym{ftir}{FTIR}{Fourier-transform infrared}

\newcommand{\glsunsetcommon}{\glsunset{rmse}\glsunset{rocauc}\glsunset{snr}\glsunset{cv}\glsunset{cnn}\glsunset{nir}\glsunset{mir}}
\newacronym{tfm}{TFM}{tabular foundation model}
\newacronym{ba}{BA}{balanced accuracy}

\glsaddall

\begin{document}
\glsunsetcommon

\pagestyle{fancy}
\thispagestyle{plain}
\fancypagestyle{plain}{
\renewcommand{\headrulewidth}{0pt}
\fancyhf{}
\fancyfoot[C]{\footnotesize\sffamily\thepage}
}

\makeFNbottom
\makeatletter
\renewcommand\LARGE{\@setfontsize\LARGE{15pt}{17}}
\renewcommand\Large{\@setfontsize\Large{12pt}{14}}
\renewcommand\large{\@setfontsize\large{10pt}{12}}
\renewcommand\footnotesize{\@setfontsize\footnotesize{7pt}{10}}
\makeatother

\renewcommand{\thefootnote}{\fnsymbol{footnote}}
\renewcommand\footnoterule{\vspace*{1pt}%
\color{cream}\hrule width 3.5in height 0.4pt \color{black}\vspace*{5pt}}
\setcounter{secnumdepth}{5}

\makeatletter
\renewcommand\@biblabel[1]{#1}
\renewcommand\@makefntext[1]%
{\noindent\makebox[0pt][r]{\@thefnmark\,}#1}
\makeatother
\renewcommand{\figurename}{\small{Fig.}~}
\sectionfont{\sffamily\Large}
\subsectionfont{\normalsize}
\subsubsectionfont{\bf}
\setstretch{1.125}
\setlength{\skip\footins}{0.8cm}
\setlength{\footnotesep}{0.25cm}
\setlength{\jot}{10pt}
\titlespacing*{\section}{0pt}{4pt}{4pt}
\titlespacing*{\subsection}{0pt}{15pt}{1pt}

\fancyhf{}
\fancyfoot[C]{\footnotesize\sffamily\thepage}
\renewcommand{\headrulewidth}{0pt}
\renewcommand{\footrulewidth}{0pt}
\setlength{\arrayrulewidth}{1pt}
\setlength{\columnsep}{6.5mm}
\setlength\bibsep{1pt}

\makeatletter
\newlength{\figrulesep}
\setlength{\figrulesep}{0.5\textfloatsep}

\newcommand{\topfigrule}{\vspace*{-1pt}%
\noindent{\color{cream}\rule[-\figrulesep]{\columnwidth}{1.5pt}} }

\newcommand{\botfigrule}{\vspace*{-2pt}%
\noindent{\color{cream}\rule[\figrulesep]{\columnwidth}{1.5pt}} }

\newcommand{\dblfigrule}{\vbox to 0pt{\vspace*{-1pt}%
\noindent\rlap{\color{cream}\rule[-\figrulesep]{\textwidth}{1.5pt}}\vss}}

\makeatother

\renewenvironment{abstract}{}{}

\addtocontents{toc}{\protect\setcounter{tocdepth}{-1}}

\twocolumn[
  \begin{@twocolumnfalse}
\sffamily
{\raggedright\LARGE\textbf{Does machine learning on Raman spectra still need preprocessing? A benchmark from chemometrics to tabular foundation models}\par}
\vspace{0.5cm}
{\large Mario Koddenbrock,\textit{$^{a}$} Christoph Lange,\textit{$^{b}$} Erik Rodner\textit{$^{a}$}\par}
\vspace{0.5cm}
\noindent\normalsize{\begin{abstract}
Raman models now monitor bioreactors, identify bacteria, and screen body fluids for disease, and all of them depend on a preprocessing choice made before training.
Most evidence for that choice comes from studies involving few datasets and models.
\Glspl{tfm}, which have only recently proven strong on tabular data, have also rarely been tested on Raman spectra.
In a large-scale benchmark, we apply \numRecipes{} preprocessing recipes, fixed sequences of steps such as smoothing, baseline correction, and normalization, to \numStudyOneModels{} models, from \gls{pls} to \glspl{tfm}, on \numStudyOneTargets{} regression and classification tasks across \numStudyOneDatasets{} public datasets.
We compare choosing a recipe in advance, one for all models or one per model family, with choosing it for each task by cross-validation on its training data.
Our results show that the model affects the error more than the recipe: even with its recipe chosen per task, no other model beats the \glspl{tfm} on raw spectra.
Preprocessing gains most for the models that are weakest without it and least for the \glspl{tfm}; in regression, recipes with \gls{snv} or scatter correction help most, whereas the second derivative often worsens model performance.
Choosing per task by cross-validation gains most; a recipe chosen in advance is a cheaper default that also improves on no preprocessing, one per model family in regression and one for all models in classification.
Predicting the recipe from dataset properties did not improve on the recipe per model family.
Machine learning on Raman spectra therefore still benefits from preprocessing, but less than from the choice of model.
The \numRecipes{} recipes are available in an open-source Python package\footnotemark[3] with a scikit-learn interface, together with all code, the scores of every configuration\footnotemark[4], and an interactive project page.\footnotemark[5]
\end{abstract}}\par
 \end{@twocolumnfalse} \vspace{0.6cm}
  ]

\renewcommand*\rmdefault{bch}\normalfont\upshape
\rmfamily
\section*{}
\vspace{-1cm}

\footnotetext{\textit{$^{a}$~HTW Berlin, University of Applied Sciences, Berlin, Germany. E-mail: mario.koddenbrock@htw-berlin.de}}
\footnotetext{\textit{$^{b}$~Technische Universit\"at Berlin, Berlin, Germany. }}

\footnotetext[3]{\url{https://pypi.org/project/raman-bench/}}
\footnotetext[4]{\url{https://github.com/ml-lab-htw/RamanPreprocessing}}
\footnotetext[5]{\url{https://ml-lab-htw.github.io/RamanPreprocessing-page/}}

\setcounter{footnote}{5}
\glsresetall
\glsunsetcommon
\section{Introduction}
\label{sec:intro}

Raman spectroscopy illuminates a sample with a laser and records the small part of the light that is scattered at a shifted wavelength; the shifts correspond to molecular vibrations, so the spectrum is a chemical fingerprint of the sample.
Because it needs little sample preparation and works in aqueous media, it is used to monitor bioreactors,\citep{lange2026deep,han2026variable} identify bacteria,\citep{kemmler2013automatic,ho_rapid_2019} diagnose disease from body fluids,\citep{koster2022headneck} and check fuel quality.\citep{voigt2019using}
In each of these uses, a model maps the spectrum to a concentration or class, and chemometric and machine-learning models now do this routinely.\citep{guo_chemometric_2021}

\begin{figure}[!t]
  \centering
  \includegraphics[width=\linewidth]{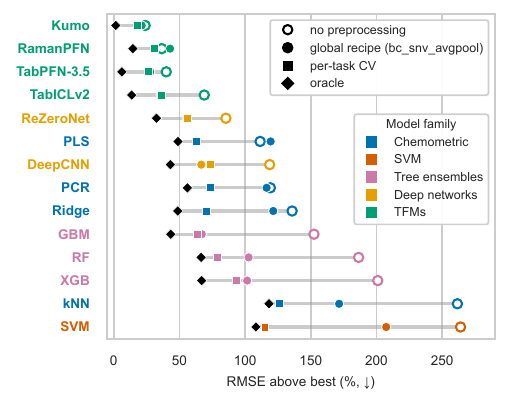}
  \caption{\textbf{The farther a model is from the best configuration without preprocessing, the more preprocessing moves it, but no model reaches the best \acrshortpl{tfm} on raw spectra.}
  Median \acrshort{rmse} of each model above the best of the \numStudyOneRegConfigs{} (model, recipe) configurations of each regression target, without preprocessing, with the global recipe \texttt{bc\_snv\_avgpool}, with the recipe chosen per task by \acrshort{cv} on the training folds, and with the oracle, the model's best recipe for each target chosen on the test folds (an upper bound, \cref{tab:family_recipes}).}
  \label{fig:model_gap}
\end{figure}

Nearly every published chemometric or machine-learning pipeline for Raman data\citep{rinnan_review_2009,guo_chemometric_2021,koddenbrock2026ramanbench} first corrects for fluorescence background, noise, cosmic-ray spikes, and scatter\citep{bocklitz_how_2011,vulchi_artifacts_2024} with some combination of baseline correction, scatter correction, smoothing, and normalization.
Yet the evidence on which preprocessing choices help remains fragmented.
A typical published comparison evaluates a handful of preprocessing recipes, fixed sequences of such steps, on a small number of datasets and models,\citep{storey2019optimized,wahl2022impact,brunel2021automated} and the broader comparisons stay within one application\citep{poth2022extensive} or one spectroscopic technique,\citep{reiter2026tabular} or use only a few datasets.\citep{gariso_comparative_2025}
A finding such as ``\gls{msc}\citep{geladi_linearization_1985} improves \gls{pls} regression\citep{wold_collinearity_1984} on this fermentation dataset'' says little about whether the same recipe helps a convolutional network on a different spectral range, or a \gls{tfm} on a classification task from an unrelated domain.

The literature even disagrees on whether newer model classes need preprocessing at all.
Convolutional networks for Raman classification have been reported to work with little explicit preprocessing beyond a per-spectrum normalization,\citep{liu_deep_2017,ho_rapid_2019} and a \gls{tfm} applied to raw \gls{nir} spectra matched its preprocessing-optimized counterpart in classification, though not in regression.\citep{reiter2026tabular}
Chemometric studies of classical models such as \gls{pls} report the reverse: the choice of preprocessing moves the prediction error by a wide margin.\citep{bocklitz_how_2011,storey2019optimized,blazhko2021comparison}

\begin{table*}[tbp]
\centering
\caption{
\textbf{Earlier studies fixed preprocessing, tuned it, or varied it on few datasets or model families; this work reports the effect of each of \numRecipes{} recipes for \numStudyOneModels{} models from all \numModelFamilies{} families on \numStudyOneTargets{} targets.}
Datasets (targets): for RamanBench, those of its preprocessing sensitivity check.
Recipes: number of preprocessing options compared (1: one pipeline for all models; \citeauthor{reiter2026tabular}: per model).
Models with varied preprocessing: number of models per family whose preprocessing the study varies (chemometric and other linear models, kernel methods, tree ensembles, deep networks, \glspl{tfm}); \citeauthor{poth2022extensive} also include two AutoML systems and \citeauthor{sutliff2024sorting} Gaussian naive Bayes; the deep network of both is a small multilayer perceptron.
Recipe effects: whether the effect of each preprocessing option is reported, not only the result after tuning.
}
\label{tbl:scope_comparison}
\resizebox{\linewidth}{!}{%
\begin{tabular}{l r r r r r r r l l l c}
\toprule
 & & & \multicolumn{5}{c}{\textbf{Models with varied preprocessing}} & & & & \\
\cmidrule(lr){4-8}
\textbf{Study} & \textbf{Datasets (targets)} & \textbf{Recipes} & \textbf{Chemo.} & \textbf{Kernel} & \textbf{Trees} & \textbf{Deep} & \textbf{Found.} & \textbf{Recipe effects} & \textbf{Tasks} & \textbf{Modality} & \textbf{Open?} \\
\midrule
\citeauthor{poth2022extensive} \citeyear{poth2022extensive}\citep{poth2022extensive} & 2 (19) & 248 & 9 & 2 & 4 & 1 & -- & Yes & Regression & Raman & No \\
\citeauthor{sutliff2024sorting} \citeyear{sutliff2024sorting}\citep{sutliff2024sorting} & 1 (1) & 1152 & 5 & 2 & 2 & 1 & -- & Yes & Classification & \acrshort{nir} & Yes \\
\citeauthor{gariso_comparative_2025} \citeyear{gariso_comparative_2025}\citep{gariso_comparative_2025} & 2 (2) & 18 & 4 & -- & -- & 1 & -- & Yes & Both & \acrshort{nir}, \acrshort{mir} & Yes \\
\citeauthor{sineesh2026benchmarking} \citeyear{sineesh2026benchmarking}\citep{sineesh2026benchmarking} & 3 (3) & 1 & -- & -- & -- & -- & -- & No & Classification & Raman & Yes \\
\citeauthor{innocente2026integrated} \citeyear{innocente2026integrated}\citep{innocente2026integrated} & 3 (3) & 12 & -- & 1 & -- & -- & -- & Yes & Classification & Raman & Yes \\
\citeauthor{khanam2026xpectrass} \citeyear{khanam2026xpectrass}\citep{khanam2026xpectrass} & 1 (1) & 1 & -- & -- & -- & -- & -- & No & Classification & \acrshort{ftir} & Yes \\
\citeauthor{lange2026deep} \citeyear{lange2026deep}\citep{lange2026deep} & 1 (8) & 1 & 1 & -- & 2 & -- & -- & No & Regression & Raman & Yes \\
\citeauthor{reiter2026tabular} \citeyear{reiter2026tabular}\citep{reiter2026tabular} & 66 (66) & 30--60 & 2 & -- & 1 & 1 & 1 & No & Both & \acrshort{nir} & -- \\
\citeauthor{deng2026one} \citeyear{deng2026one}\citep{deng2026one} & 6 (6) & 12 & 1 & 1 & 1 & 2 & -- & Yes & Regression & \acrshort{nir} & Data only \\
\citeauthor{koddenbrock2026ramanbench} \citeyear{koddenbrock2026ramanbench}\citep{koddenbrock2026ramanbench} & 60 (140) & 11 & 3 & -- & -- & 7 & -- & Yes & Both & Raman & Yes \\
\midrule
\textbf{This work} & \textbf{\numStudyOneDatasets{} (\numStudyOneTargets{})} & \textbf{\numRecipes{}} & \textbf{5} & \textbf{1} & \textbf{3} & \textbf{2} & \textbf{4} & \textbf{Yes} & \textbf{Both} & \textbf{Raman} & \textbf{Yes} \\
\bottomrule
\end{tabular}%
}
\end{table*}

We ask whether machine learning on Raman spectra still needs preprocessing and, where it does, how to choose it for a new dataset.
The question is most pressing where no expert inspects each new dataset: self-driving laboratories\citep{tom2024selfdriving,lange2025setup} and in-line process monitoring\citep{echtermeyer2021inline} build Raman models for new samples automatically, so the preprocessing has to be chosen by a rule.
We split it into three questions:
\begin{enumerate}
  \item Does the choice of recipe still matter next to the choice of model, now that \glspl{tfm} do well on unprocessed spectra, or can preprocessing let the other models catch up with them (\cref{sec:results_model_vs_recipe})?
  \item Which recipes help which model family, and does this follow from how each family processes the spectra (\cref{sec:results_by_model})?
  \item Can a recipe be chosen in advance, as one global recipe for all models or one recipe per model family, or does it have to be selected per task by \gls{cv} (\cref{sec:results_selection})? An oracle that selects the best recipe for each task retrospectively serves as the upper bound.
\end{enumerate}
We evaluate \numRecipes{} preprocessing recipes, from single steps to multi-step pipelines and \gls{tfm} representations, with \numStudyOneModels{} models from \numModelFamilies{} families on \numStudyOneTargets{} Raman prediction tasks from \numStudyOneDatasets{} datasets in \numDomains{} application domains (selection in \cref{sec:datasets}).
\Cref{tbl:scope_comparison} compares the scope of earlier studies, which \cref{sec:related_benchmarks,sec:related_prep_models} discuss.
Checks against model hyperparameters, preprocessing parameters, spectral quality and spectral region test the robustness of the results (\cref{sec:results_robustness}).
The recipes are released as scikit-learn transformers in a Python package, and the validation and test scores of every model--recipe--target configuration are published with it.

\section{Related work}
\label{sec:related_work}

\subsection{Preprocessing methods for Raman and vibrational spectroscopy}
\label{sec:related_preprocessing}

Baseline correction methods range from iterative polynomial fitting\citep{lieber_automated_2003} to penalized or asymmetric least-squares fits\citep{eilers_baseline_2005,mazet_background_2005} and their adaptively reweighted variants, \gls{airpls}\citep{zhang_baseline_2010} and \gls{arpls}.\citep{baek_baseline_2015}
Scatter correction is dominated by the \gls{snv} transformation,\citep{barnes_standard_1989} \gls{msc}\citep{geladi_linearization_1985} and its extended variant.\citep{martens_extended_1991,afseth_extended_2012}
The \gls{sg} filter\citep{savitzky_smoothing_1964,rinnan_review_2009} serves two purposes: without a derivative it only smooths, and with a first or second derivative it smooths and removes a constant or sloping baseline in one step.

Scatter correction and \gls{sg} derivatives were developed largely for near- and mid-infrared spectroscopy\citep{geladi_linearization_1985,barnes_standard_1989,rinnan_review_2009} and subsequently applied to Raman spectroscopy with little modification, although Raman spectra have artifacts of their own, among them shot noise and cosmic-ray spikes.\citep{whitaker_simple_2018,bocklitz_how_2011,vulchi_artifacts_2024}
Comparative studies on biological Raman spectra have established useful orderings, such as baseline correction before normalization,\citep{afseth_raman_2006} and combinatorial searches over thousands of pipelines report that the \emph{combination} of steps affects the result more than any single step.\citep{martyna2020improving}
In practice recipes are still chosen by domain convention or by a search over candidate pipelines for each dataset,\citep{storey2019optimized,brunel2021automated,wahl2022impact} and no documented rule has been shown to transfer across sample types and model families.

\subsection{Benchmarks of machine learning on spectroscopic data}
\label{sec:related_benchmarks}

Large, standardized benchmarks have only recently become available for Raman spectroscopy.\citep{koddenbrock2026ramanbench,sineesh2026benchmarking}
\citet{koddenbrock2026ramanbench} unify dozens of public Raman datasets under one evaluation protocol and compare chemometric models, deep networks (some designed for Raman spectra, others adapted from general-purpose vision and tabular work) and \glspl{tfm}; we build directly on this work.
Its main protocol fixes preprocessing per model family, and a sensitivity check re-evaluates the three chemometric baselines and seven Raman-specific deep networks over 11 recipes, finding \gls{snv}-based recipes strongest in regression and the published defaults close to the best single recipe.
Tree ensembles, kernel methods and \glspl{tfm} are not part of that check.

\citet{sineesh2026benchmarking} benchmark five published Raman-specific deep neural network classifiers against a random forest and a support vector classifier on three open-source datasets.
They use a shared training and tuning protocol with fixed intensity scaling and compare architectures, not recipes, on an order of magnitude fewer datasets than used here.
\citet{lange2026deep} compare eleven model types, including transformer and in-context learning architectures, on a new bioprocess-monitoring dataset.
For \gls{pls} and the two gradient-boosted tree models CatBoost and \gls{xgb} they use one recipe (removal of an ambient-light peak, an \gls{snr}-based outlier filter, \gls{msc}, an \gls{sg} filter and downsampling) and tune its parameters, the \gls{sg} derivative order included, together with those of the model.
Their deep models are trained on augmented spectra instead.
With this recipe both tree models are clearly more accurate than \gls{pls} ($R^2$ 0.94 against 0.87 averaged over the analytes), and a \gls{tfm} is strong for most analytes but inconsistent across others.
Tree ensembles on preprocessed Raman spectra had been used before: \citet{gao2022machine} predicted the lignin content of poplar from features of processed FT-Raman spectra and found \gls{rf}, LightGBM, CatBoost and \gls{xgb} more accurate than regularized linear models, \gls{svr} and a single decision tree.

\subsection{Preprocessing compared across models}
\label{sec:related_prep_models}

A few studies vary preprocessing and model together.
\citet{poth2022extensive} come closest, testing 248 preprocessing variants (range cuts, \gls{sg} smoothing or derivatives, \gls{snv} or \gls{msc}) against eighteen regression algorithms for 19 analytes on two proprietary Chinese-hamster-ovary cell-culture datasets.
The best preprocessing was algorithm-specific, and the algorithm's class, linear or tree-based, did not predict it.
\citet{gariso_comparative_2025} compare \gls{pls}, two interval-\gls{pls} variants and LASSO with a \gls{cnn} under 18 preprocessing options (mean centering, \gls{snv}, \gls{msc}, \gls{sg} derivatives and wavelet transforms), in 51 model--preprocessing combinations, on a \gls{nir} regression and a \gls{mir} classification dataset with 40 and 273 training samples.
They conclude that with so few samples no combination of preprocessing and model is best throughout, so the combination has to be chosen on the data at hand as part of model development.
\citet{reiter2026tabular} compare TabPFN on raw and on preprocessing-optimized spectra with \gls{pls}, ridge, CatBoost and a one-dimensional \gls{cnn} on 66 \gls{nir} datasets (54 regression, 12 classification tasks), selecting each model's preprocessing per dataset from 30 to 60 candidate pipelines.
Optimized preprocessing improved TabPFN in regression, whereas in classification raw spectra did about as well.
\citet{deng2026one} compare \gls{pls} regression, \gls{svr} with \gls{rbf} kernel, \gls{xgb} and two one-dimensional \glspl{cnn} on raw and preprocessed \gls{nir} spectra of cereal grains, with each model's preprocessing chosen from twelve strategies.
With per-model preprocessing the \gls{svr} led on four of their six datasets, and preprocessing left \gls{cnn} accuracy nearly unchanged except on the two smallest.
\citet{sutliff2024sorting} pair 1152 preprocessing pipelines with eleven classifiers on \gls{nir} spectra of 43 polyolefin resins; smoothing and dimensionality reduction did not raise the scores, so they narrowed the pipelines to 24 before tuning the classifiers.

None of these combines many Raman datasets, models from all five families and one recipe grid applied to every model.
\citeauthor{poth2022extensive}, \citeauthor{sutliff2024sorting}, \citeauthor{gariso_comparative_2025} and \citeauthor{deng2026one} use one to six datasets from one or two sources, \citeauthor{sutliff2024sorting} classification only and \citeauthor{poth2022extensive} and \citeauthor{deng2026one} regression only.
\citeauthor{reiter2026tabular} tune preprocessing as part of model selection and report the tuned result, not the effect of each recipe.
The Raman benchmarks either apply the same recipe to all models, at most with its parameters tuned (\citeauthor{lange2026deep}, on one dataset), or vary it for only a subset of the models (\cref{tbl:scope_comparison}).
What this study adds is how large the effect is for each family, the tree ensembles, the kernel method and the \glspl{tfm} included, how it compares with the choice of model, and whether a recipe chosen on some datasets or folds still helps on others.

\subsection{Methods for selecting preprocessing}
\label{sec:related_methodology}

Once candidate preprocessing steps are selected, a separate question is how their parameters and inclusion should be chosen.
\citet{tschalzev2026tabprep} study this for general tabular data and find that fixing a feature generator's internal parameters by domain-informed heuristics loses little, whereas tuning which generators are included pays off.
Their generators assume heterogeneous tabular columns and do not apply to a Raman spectrum, which is homogeneous, ordered and continuous.

In spectroscopy, selection strategies range from genetic-algorithm search over recipe and parameter combinations\citep{brunel2021automated} and model-based preprocessing fitted to the data\citep{liland_modelbased_2016,tafintseva2021correcting} to trained networks that tune a method's parameters.\citep{kim2026intelligent}
Other work aims to make the pipeline fully automated and self-assessing.\citep{schulze2018developing}
For Raman calibration transfer, \citet{umprecht2025unsupervised} select among candidate pipelines without target-domain labels, and \citet{han2026variable} select a pipeline per target variable on bioreactor data, finding no technique best throughout.
\citet{innocente2026integrated} select Raman preprocessing and \gls{svm} hyperparameters jointly by nested \gls{cv} on three biomedical classification datasets; the joint choice raised accuracy on one dataset from 81 to 90\% and matched the experts' fixed preprocessing on the other two.
For \gls{ftir} spectra, Xpectrass\citep{khanam2026xpectrass} scores candidate denoising, baseline-correction and normalization methods by spectral quality measures and, for normalization, by cross-validated classification scores, and applies the selected pipeline to all 41 classifier configurations it compares.
Learned preprocessing is a further alternative, for example a self-supervised network that denoises and removes the baseline of Raman spectra across devices.\citep{hu2024rspssl}
The \gls{nir} toolkit nirs4all\citep{beurier2026nirs4all} brings automated selection to practitioner software.
The benefit of preprocessing has also been reported to depend on training-set size.\citep{schoot2020investigating}

Following the tabular finding that informed defaults for internal parameters lose little, whereas the choice of steps to include makes a difference, we fix each method's internal parameters at defaults, which a parameter sweep checks (\cref{sec:results_param_sensitivity}), and study recipe inclusion, the combination of steps applied to a given model and dataset.
Re-tuning every method's parameters per dataset would mix two questions: whether a step helps, and how much a fixed hyperparameter-optimization budget can extract.

\subsection{Foundation models for tabular and spectral data}
\label{sec:related_foundation_models}

\Glspl{tfm} are pretrained once on large collections of synthetic tabular tasks and applied to new tasks by in-context learning, without gradient-based fine-tuning,\citep{hollmann_accurate_2025} and have recently been applied to spectra treated as fixed-length feature vectors.\citep{reiter2026tabular,lange2026deep,pan2026ramanpfn}
Reports diverge on how much they depend on input preprocessing.\citep{reiter2026tabular,pan2026ramanpfn}
RamanPFN, a Raman-specific \gls{tfm} architecture by \citet{pan2026ramanpfn}, feeds a frozen \gls{tfm} with two learned spectral representations in place of the raw spectrum: \gls{gcu}, a non-negative compositional decomposition in the spirit of \gls{nmf},\citep{lee_learning_1999} and \gls{lvse}, a local per-region subspace encoding.
We benchmark our reproduction of RamanPFN and also offer both representations as recipes to every other model, so that they can be judged separately from the model they were proposed for.

Spectral foundation models have been built to denoise and remove background themselves\citep{xue2025deep} or pretrained self-supervised on Raman spectra from several domains.\citep{eranti2026raman}
\citet{wei2026attributing} argue that where such models appear insensitive to preprocessing the reason is mostly mechanical.
For spectral (non-tabular) foundation models, per-spectrum affine normalization sends any two spectra related by a positive scaling and an offset to the same encoder input, so the apparent learned invariance is a fixed property of the architecture.
They support this with a normalization-only control on six Raman datasets and an audit across spectral modalities, but do not vary the model and the recipe together.
Whether the same account holds for the \glspl{tfm} applied to spectra here, and how it interacts with model family and data size, has not been tested.
This study evaluates predefined recipes with classical models, deep networks and \glspl{tfm}; learned preprocessors and pretrained spectral encoders are outside its scope.

\section{Methods}
\label{sec:experimental_setup}

The benchmark we use covers \numStudyOneTargets{} Raman prediction tasks, one per target, from \numStudyOneDatasets{} datasets (selection in \cref{sec:datasets}).
We evaluate each of the \numStudyOneModels{} models with each of the \numRecipes{} recipes on each target, a configuration, by three-fold \gls{cv}: the spectra are split into three folds, the model is trained on two of them and tested on the third, and this is repeated until each fold has been the test fold once.
The score of the configuration is the mean of the three test-fold scores.
The folds are stratified by class in classification and unstratified in regression.
The benchmark comprises 129{,}792 fits; hardware and compute are in \cref{sec:appendix_compute}, \ESI{}.

Inside each training fold, every model except \gls{knn} is trained by bagging.
The training fold is split again into three parts, and three models of the same type are trained, each on two of the parts.
Each of these models predicts the part it was not trained on, so every training spectrum receives a prediction from a model that has not seen it.
These predictions give a validation score without using the test fold, and the per-task selection uses this score to choose a recipe (\cref{sec:results_selection}).
Together, the three models form an ensemble, and its prediction on the test fold is the average of their predictions.
Each of the three models fits the recipe on its own two training parts only, so the test fold never influences the preprocessing.
The \gls{knn} model is fitted once on the whole training fold.
Its validation predictions come from leave-one-out, which predicts each training spectrum from all the others.

The folds follow RamanBench's grouping,\citep{koddenbrock2026ramanbench} so that spectra of one sample, subject or specimen never fall into both the training and the test fold.
Datasets with such identifiers (eight classification datasets and one regression dataset, marked in \cref{tab:datasets}, \ESI{}) are grouped by them, and regression datasets without them by their reference values, which keeps spectra with identical values on every target together.
As in RamanBench, classes with fewer than nine spectra are dropped before splitting, and the two largest datasets are subsampled to 30{,}000 spectra.

\subsection{Datasets}
\label{sec:datasets}

The benchmark starts from the target list of RamanBench v1,\citep{koddenbrock2026ramanbench} \numDatasets{} public datasets with \numTargets{} classification and regression targets from chemistry, biology, medicine, and materials science, and applies three filters in a fixed order (\cref{tab:benchmark_funnel}).
RamanBench v1 admits only datasets with at least 10 labeled spectra, so no further size filter is applied.
The first filter removes datasets for which the providers released only preprocessed spectra.
On these, the effect of a recipe cannot be separated from that of the providers' preprocessing.
The next two are the exclusions used in RamanBench: targets on which one model is already perfect or several models tie for the best score in every run of its model sweep, and targets on which no model beats a mean or majority-class baseline, on subject-grouped folds for the subject-structured datasets.
The benchmark holds the remaining \numStudyOneRegTargets{} regression targets from \numStudyOneRegDatasets{} datasets and \numStudyOneClsTargets{} classification targets, one per dataset, \numStudyOneTargets{} targets from \numStudyOneDatasets{} datasets in all.
\Cref{tab:datasets} of the \ESI{} lists them with their source publications.
The seven \gls{sers} datasets are kept together with the conventional Raman ones.

\begin{table*}[tb]
\centering
\footnotesize
\caption{\textbf{Three filters take the \numTargets{} targets of RamanBench v1 to the \numStudyOneTargets{} targets of the benchmark.}
The filters are applied from top to bottom, each to what the filters above it leave; the second and third are the exclusions used in RamanBench, decided on its model sweep.
}
\label{tab:benchmark_funnel}
\begin{tabularx}{\textwidth}{l>{\raggedright\arraybackslash}Xrrrrrr}
\toprule
 & & \multicolumn{2}{c}{Removed} & \multicolumn{4}{c}{Remaining} \\
\cmidrule(lr){3-4}\cmidrule(l){5-8}
Step & Criterion & Datasets & Targets & Datasets & Targets & Class. & Regr. \\
\midrule
RamanBench v1 & Public Raman datasets and their targets & -- & -- & 70 & 162 & 27 & 135 \\
\addlinespace
Provider preprocessing & Only provider-preprocessed spectra published & 19 & 31 & 51 & 131 & 16 & 115 \\
\addlinespace
Trivial & Perfect or tied best score in every sweep run & 3 & 5 & 48 & 126 & 13 & 113 \\
\addlinespace
Not learnable & No model beats the mean or majority-class baseline & 2 & 8 & 46 & 118 & 12 & 106 \\
\midrule
\textbf{Main benchmark} & & & & \textbf{46} & \textbf{118} & \textbf{12} & \textbf{106} \\
\bottomrule
\end{tabularx}

\end{table*}

\subsection{Preprocessing recipes}
\label{sec:recipes}

Each recipe applies its steps in a fixed order with fixed parameters; \texttt{sg\_rubberband\_snv}, for example, smooths each spectrum, subtracts a rubberband baseline and then applies \gls{snv}, and \texttt{none} leaves the spectrum as supplied.
\Cref{tab:recipes} lists the \numRecipes{} recipes and their steps.

\begin{table*}[tb]
\centering
\scriptsize
\caption{\textbf{The \numRecipes{} recipes range from single steps to multi-step pipelines and learned low-dimensional representations, with the unprocessed spectrum (\texttt{none}) as reference.}
Columns are the processing stages in the order in which they are applied, whatever the recipe's name; gray boxes mark the stages a recipe uses and name the method used, and \textbullet{} marks a stage with a single method.
\acrshort{sg}: \acrlong{sg} smoothing or derivative; \acrshort{asls}, \acrshort{airpls}, \acrshort{arpls}: \acrlong{asls}, \acrlong{airpls} and \acrlong{arpls} baseline correction; \acrshort{msc}, \acrshort{emsc}: \acrlong{msc} and \acrlong{emsc}; \acrshort{snv}: \acrlong{snv}; \acrshort{gcu}, \acrshort{lvse}: \acrlong{gcu} and \acrlong{lvse}, the RamanPFN-style representations,\citep{pan2026ramanpfn} which replace the spectrum with low-dimensional features; pooling: the mean of each run of five adjacent channels, or every fifth channel, which shortens the spectrum fivefold.
\acrshort{airpls} follows Eq.~9 of \citet{zhang_baseline_2010} as printed, a variant of the authors' reference implementation (\cref{sec:appendix_airpls}, \ESI{}).
Closed forms and default parameters: \cref{sec:appendix_theory,tab:appendix_recipes}, \ESI{}.}
\label{tab:recipes}
\setlength{\tabcolsep}{0pt}\renewcommand{\arraystretch}{1.1}
\begin{tabularx}{\textwidth}{l*{9}{@{\hspace{4pt}}>{\centering\arraybackslash}X}}
\toprule
Recipe & Cosmic rays & Denoising & Baseline & Scatter & Derivative & \acrshort{snv} & Pooling & Column scaling & Features \\
\midrule
\texttt{none} &  &  &  &  &  &  & &  &  \\
\addlinespace
\multicolumn{10}{@{}l}{\emph{Single steps}} \\
\texttt{sg} &  & \stage{\acrshort{sg}} &  &  &  &  & &  &  \\
\texttt{bc} &  &  & \stage{\acrshort{asls}} &  &  &  & &  &  \\
\texttt{snv} &  &  &  &  &  & \stage{\textbullet} & &  &  \\
\texttt{msc} &  &  &  & \stage{\acrshort{msc}} &  &  & &  &  \\
\texttt{emsc} &  &  &  & \stage{\acrshort{emsc}} &  &  & &  &  \\
\texttt{stdscale} &  &  &  &  &  &  & & \stage{\textbullet} &  \\
\addlinespace
\multicolumn{10}{@{}l}{\emph{Baseline correction with other steps}} \\
\texttt{bc\_sg} &  & \stage{\acrshort{sg}} & \stage{\acrshort{asls}} &  &  &  & &  &  \\
\texttt{bc\_snv} &  &  & \stage{\acrshort{asls}} &  &  & \stage{\textbullet} & &  &  \\
\texttt{bc\_sg\_snv} &  & \stage{\acrshort{sg}} & \stage{\acrshort{asls}} &  &  & \stage{\textbullet} & &  &  \\
\texttt{bc\_sg\_msc} &  & \stage{\acrshort{sg}} & \stage{\acrshort{asls}} & \stage{\acrshort{msc}} &  &  & &  &  \\
\texttt{airpls\_snv} &  &  & \stage{\acrshort{airpls}} &  &  & \stage{\textbullet} & &  &  \\
\texttt{arpls\_snv} &  &  & \stage{\acrshort{arpls}} &  &  & \stage{\textbullet} & &  &  \\
\texttt{sg\_rubberband\_snv} &  & \stage{\acrshort{sg}} & \stage{rubberband} &  &  & \stage{\textbullet} & &  &  \\
\texttt{wavelet\_bc\_snv} &  & \stage{wavelet} & \stage{\acrshort{asls}} &  &  & \stage{\textbullet} & &  &  \\
\addlinespace
\multicolumn{10}{@{}l}{\emph{Other steps followed by \acrshort{snv}}} \\
\texttt{crr\_snv} & \stage{\textbullet} &  &  &  &  & \stage{\textbullet} & &  &  \\
\texttt{sg\_d1\_snv} &  &  &  &  & \stage{\acrshort{sg}, 1st} & \stage{\textbullet} & &  &  \\
\texttt{sg\_d2\_snv} &  &  &  &  & \stage{\acrshort{sg}, 2nd} & \stage{\textbullet} & &  &  \\
\addlinespace
\multicolumn{10}{@{}l}{\emph{Pooling}} \\
\texttt{avgpool} &  &  &  &  &  &  & \stage{mean of 5} &  &  \\
\texttt{bc\_snv\_avgpool} &  &  & \stage{\acrshort{asls}} &  &  & \stage{\textbullet} & \stage{mean of 5} &  &  \\
\texttt{decimate} &  &  &  &  &  &  & \stage{every 5th} &  &  \\
\addlinespace
\multicolumn{10}{@{}l}{\emph{Full pipeline}} \\
\texttt{all} & \stage{\textbullet} & \stage{\acrshort{sg}} & \stage{\acrshort{asls}} & \stage{\acrshort{msc}} &  & \stage{\textbullet} & & \stage{\textbullet} &  \\
\addlinespace
\multicolumn{10}{@{}l}{\emph{Learned representations}} \\
\texttt{gcu} &  &  &  &  &  &  & &  & \stage{\acrshort{gcu}} \\
\texttt{lvse} &  &  &  &  &  &  & &  & \stage{\acrshort{lvse}} \\
\addlinespace
\multicolumn{10}{@{}l}{\emph{Concatenated recipes}} \\
\texttt{gcu\_lvse} & \multicolumn{9}{l}{\texttt{gcu} features and \texttt{lvse} features} \\
\texttt{prep\_ensemble} & \multicolumn{9}{l}{outputs of \texttt{snv}, \texttt{emsc}, \texttt{airpls\_snv} and \texttt{none}} \\
\bottomrule
\end{tabularx}
\end{table*}

\emph{Full pipeline and concatenations.}
Despite its name, \texttt{all} does not use every method of the grid; it chains six steps: cosmic-ray removal, smoothing, baseline correction, \gls{msc}, \gls{snv} and standard scaling.
Its \gls{msc} step has no effect, because the \gls{snv} step after it removes any per-spectrum affine correction with a positive slope (\cref{eq:appendix_snv}, \ESI{}); the recipe is kept as defined, \gls{msc} step included.
Two recipes combine several views of the spectrum: \texttt{prep\_ensemble} concatenates the outputs of \texttt{snv}, \texttt{emsc}, \texttt{airpls\_snv} and \texttt{none}, and \texttt{gcu\_lvse} the \gls{gcu} and \gls{lvse} features.

\emph{Pooling.}
Three recipes shorten the spectrum fivefold: \texttt{avgpool} replaces each run of five adjacent channels with its mean, \texttt{bc\_snv\_avgpool} does the same after baseline correction and \gls{snv}, and \texttt{decimate} keeps every fifth channel without averaging.
\Citet{lange2026deep} downsample spectra in this way before \gls{pls} and gradient-boosted trees, with the stride tuned between 1 and 30, and place average pooling in front of their attention-based networks.
\texttt{decimate} and \texttt{avgpool} differ only in the averaging, so their comparison separates the effect of fewer channels from that of smoothing.

\emph{Parameters.}
All are fixed at defaults (\cref{sec:appendix_theory}, \ESI{}) and never tuned per target; a parameter sweep (\cref{sec:robustness_setup}) checks whether tuning would change the conclusions.

\emph{Augmentation of the deep networks.}
For training stability, the two deep networks alone receive additive-noise augmentation when the two training parts hold at most 2000 spectra.
The recipe is fitted on the original spectra and applied to them and to the noisy copies, and test spectra receive no noise, so recipes that amplify channel noise meet noisier inputs in training than in testing (\cref{eq:appendix_augment}, \ESI{}).

\subsection{Models}
\label{sec:models}

The benchmark comprises \numStudyOneModels{} models across \numModelFamilies{} model families.
The chemometric family is \gls{pls},\citep{wold_collinearity_1984} \gls{pcr},\citep{jolliffe_note_1982} ridge regression,\citep{hoerl_ridge_1970} \gls{knn}\citep{cover_nearest_1967} and a classification-only \gls{pcalda}.
\Gls{pls}, \gls{pcr} and \gls{pcalda} center each channel without scaling it.
The kernel method (only one model in this family) is an \gls{rbf} \gls{svm}\citep{cortes_supportvector_1995} (\gls{svr}\citep{drucker_support_1996} for regression targets).
The tree ensembles are \gls{rf},\citep{breiman_random_2001} \gls{gbm}\citep{ke_lightgbm_2017} and \gls{xgb}.\citep{chen_xgboost_2016}
The deep-learning family consists of the two strongest performers in RamanBench,\citep{koddenbrock2026ramanbench} DeepCNN\citep{liu_deep_2017} and ReZeroNet.\citep{bachlechner_rezero_2021,lange2026deep}
The \glspl{tfm} are TabPFN-3.5,\citep{jaeger2026tabpfn35} TabICLv2,\citep{qu_tabiclv2_2026} Kumo-Tabular\citep{nvidia2026kumotabular} and our reproduction of RamanPFN.\citep{pan2026ramanpfn}

RamanPFN feeds its own spectral representation into a \gls{tfm} (TabPFN-3.5).
All \glspl{tfm} receive the channels as tabular features.
TabPFN-3.5 reads up to 20{,}000 features, gives each ensemble member a random subset of at most 768 and applies no numeric transform.
TabICLv2 passes the features to its eight members unchanged or after a Yeo--Johnson transform, shuffles them between members and clips them at four standard deviations.
Kumo standardizes, power-transforms, robust-scales and clips each feature.
None of them normalizes a spectrum as a whole.

Model hyperparameters are fixed: \gls{pls} uses 10 latent components, \gls{pcr} 20 and \gls{pcalda} 30 principal components (each capped by the number of channels and of training spectra minus one), ridge $\alpha = 1$, \gls{knn} five uniformly weighted neighbors and the \gls{svm} the penalty $C = 1$, the tube width $\varepsilon = 0.1$ and the kernel width $\gamma$ set to the inverse of the number of channels times the variance of the training spectra (scikit-learn's \texttt{"scale"}); the targets are standardized on the training data, so that $\varepsilon$ is in units of their standard deviation.
\Cref{sec:results_tuned_models} of the \ESI{} repeats the analysis with tuned hyperparameters for the linear models and the \gls{svm}.
The tree ensembles, deep networks and \glspl{tfm} run at their RamanBench and AutoGluon defaults.
In classification, four models obtain class scores indirectly: \gls{pls}, \gls{pcr} and ridge regress one-hot class indicators (as in \gls{plsda}\citep{ballabio_classification_2013}), and the \gls{svm} produces decision-function values; the predicted class is the one with the highest score.

\Gls{gbm} returns the training mean on the 27 regression targets of 13 datasets with 14--81 labeled spectra, because LightGBM's default minimum of 20 samples per leaf, which AutoGluon leaves unchanged, permits no split when the two training parts hold 40 rows or fewer.
Every recipe then obtains the identical score, so these 27 (model, target) pools carry no information about preprocessing and are left out of every analysis.
Eleven fits failed, all DeepCNN and ReZeroNet with \texttt{gcu} on the two datasets with 14 spectra, where \gls{gcu} leaves fewer channels than the networks' kernel width; each is scored as the same model's \texttt{none} fit on that fold.

\subsection{Expected preprocessing effects by model family}
\label{sec:tf_predictions}

Each model family processes the spectra in its own way, and this determines which preprocessing it should respond to.
The following paragraphs derive these expectations from theory, family by family, before any experiment; they are the hypotheses behind the second question, which \cref{sec:results_by_model} tests.

\emph{Chemometric models.}
Column centering and scaling cannot remove additive or multiplicative variation that differs from spectrum to spectrum, whereas baseline correction, derivatives, and per-spectrum normalization target exactly that variation.
In the models that reduce dimension first (\gls{pls}, \gls{pcr} and \gls{pcalda}), such high-variance directions unrelated to the target, if left in place, consume latent components.
\Gls{pls} reduces dimension by covariance with the target, whereas \gls{pcr} and \gls{pcalda} reduce by variance alone, so removing high-variance nuisance directions should help \gls{pcr} and \gls{pcalda} more than \gls{pls}.
Centering makes \gls{pls}, \gls{pcr} and \gls{pcalda} invariant to column-wise shifts but not to rescaling.
Standard scaling, which gives every channel unit variance, should therefore change them, as well as ridge and \gls{knn}, which depend on the size of the coefficients or on Euclidean distances.
Whether it helps depends on whether the low-variance channels carry signal or noise.

\emph{Tree ensembles.}
\Glspl{rf} and gradient-boosted trees split single channels at thresholds.
For exact splits, a strictly increasing map of a channel, shared by all spectra, preserves the order of the training samples and hence the possible partitions.
Shifting and scaling a channel, as standard scaling does, also maps the thresholds onto each other, so the predictions are unchanged.
The invariance does not extend to steps that combine neighboring channels, such as smoothing, derivatives, baseline correction and pooling, or to per-spectrum normalization such as \gls{snv}, which rescales each spectrum by its own factor, so the trees can respond to these.

\emph{Kernel method.}
An \gls{rbf} \gls{svm} depends on squared Euclidean distances, in which rescaling channel $j$ by $\theta_j$ scales its term by $\theta_j^2$.
With this $\gamma$ a factor common to all channels cancels, so unlike the trees it should respond to standard scaling, which weights the channels unequally, and like them to per-spectrum normalization.

\emph{\Glspl{tfm}.}
For \glspl{tfm} applied to spectra, no earlier study has derived such expectations (\cref{sec:related_foundation_models}).
None of the four normalizes a spectrum as a whole (\cref{sec:models}), so like the other families they should respond to per-spectrum normalization and scatter correction.
The \texttt{gcu} and \texttt{lvse} recipes replace the spectrum with unsupervised low-dimensional features, which can discard analyte signal.
RamanPFN already computes these features in front of its tabular backbone, so the two recipes should add little for it.

\subsection{Metrics and aggregation}
\label{sec:outcomes}

\emph{Metrics.}
Primary metrics are \gls{rmse} for regression\citep{koddenbrock2026ramanbench,erickson2025tabarena} and \gls{ba}, the mean of the per-class recalls, for binary and multiclass classification.
Accuracy is the usual classification metric of Raman studies.\citep{ho_rapid_2019,sineesh2026benchmarking,innocente2026integrated}
\Gls{ba} equals it when the classes are balanced but, unlike it, is not inflated by class imbalance.\citep{brodersen2010balanced}
Scores are averaged over the three folds, and regression and classification are analyzed separately.
The exception is the absolute performance of a regression model, which pools the out-of-fold predictions of all three folds into the cross-validated $R^2$, $Q^2 = 1 - \mathrm{PRESS}/\mathrm{TSS}$, where PRESS (predictive residual error sum of squares) sums their squared errors and TSS (total sum of squares) the squared deviations of all test targets from their mean.

\emph{Main outcome.}
Following TabPrep,\citep{tschalzev2026tabprep} the main outcome is the change of a configuration against the same model without preprocessing (\texttt{none}) on the same target.
For \gls{ba} it is the difference in percentage points (pp).
For \gls{rmse} it is $100\,(e^{d} - 1)$\% with $d = \log(\mathrm{RMSE}_{\text{recipe}} / \mathrm{RMSE}_{\texttt{none}})$, which for a single pair is the plain relative change.
Summaries are taken over $d$ and converted back only for reporting.\citep{tornqvist1985relative}
This makes a halving and a doubling of the error cancel and removes the dependence on the units of each target.

\emph{Summaries.}
Each change is summarized as the median over (model, target) pairs.
Its 95\% interval\citep{agarwal2021precipice,erickson2025tabarena} comes from 2000 bootstrap resamples of whole datasets,\citep{field2007bootstrapping} since targets of one dataset share samples and measurement conditions.
We call a change significant when this interval excludes zero.
Datasets that share samples or a measurement campaign, such as one sample set measured on two instruments, form a dataset family (\cref{tab:datasets}, \ESI{}); the benchmark has 14 regression and 11 classification families.
Weighting every family equally and resampling whole families is reported as a sensitivity check (\cref{tab:family_sensitivity}, \ESI{}).

\emph{Ranks.}
As a secondary summary, recipes are ranked by the native metric within each (model, target) pair, and the ranks are averaged within each (model, dataset family) block, so that related targets count once per model.
A Friedman test and the Nemenyi post-hoc test at the 5\% level compare the block ranks, shown as \gls{cd} diagrams.\citep{demsar2006statistical}
Scores on a target that agree to within a relative $10^{-6}$ count as ties, and tied ranks are averaged.

\emph{How often a recipe hurts.}
We count the pairs worse than \texttt{none}.
Where stated, we count only pairs worse by at least 5\% in \gls{rmse} or 2~pp in \gls{ba}, because a small change goes either way by chance.

\emph{Comparing models.}
A change against \texttt{none} says whether a recipe helps a model, not how good the model then is compared with the other models.
Following the improvability of TabArena,\citep{erickson2025tabarena} we compare models by the distance of a configuration to the best configuration of its target over all models and recipes.
This distance is the \gls{rmse} above the best, in \%, and the \gls{ba} below the best, in pp.
A two-way analysis of variance (ANOVA)\citep{montgomery2017design} of the fold scores per target estimates how much of the variation the model and the recipe explain.
The interaction of model and recipe is tested with an F-test against the fold-to-fold residual.

\emph{Ways of choosing a recipe.}
For a new dataset it is not known which recipe helps a model.
The reference is the model on the unprocessed spectra (\texttt{none}).
We compare three ways of choosing one, each scored by its change against \texttt{none}:
\begin{enumerate}
  \item \emph{Global recipe}: the same for every model, chosen over all models and datasets (\texttt{bc\_snv\_avgpool} in regression, \texttt{sg\_rubberband\_snv} in classification).
  \item \emph{Family recipe}: chosen over the models of the same model family (\cref{sec:models}) on all other datasets.
  \item \emph{Per-task \gls{cv}}: following nested cross-validation,\citep{cawley2010over} chosen per target by the score on the validation parts inside each training fold, so the test fold is never used.
\end{enumerate}
We also report the oracle, the best recipe per (model, target) pair chosen on its test folds, as the ceiling.
The global and family recipes are each the one recipe, \texttt{none} included, that lowers the median error most, the way \citet{probst2019tunability} choose default hyperparameters.

\emph{A model's best recipe.}
Per model, the gain from preprocessing is the change of the model's best recipe against \texttt{none}.
The model's best recipe is the recipe chosen for that model on all targets of the task type.
Like the oracle, it is chosen on the targets it is scored on.
It therefore shows how much adaptation is available, not how a deployable rule would perform.

\emph{Carry-over to new datasets.}
To estimate how much of this gain carries over to new datasets, we reuse the benchmark's fits, with no new folds and no refitted models.
The dataset families are split at random into two halves, 200 times.
Each time, the model's best recipe is chosen on one half, and its change against \texttt{none} is measured on the other.
Because whole dataset families are split, the recipe is never chosen on a relative of a scored dataset.
We report the median change over the held-out targets, taken as the median over the 200 splits.
Its 95\% interval comes from a bootstrap over datasets that repeats the 200 splits in each resample.
It shows how much the result depends on which datasets the benchmark contains.

\begin{figure*}[t]
  \centering
  \includegraphics[width=\linewidth]{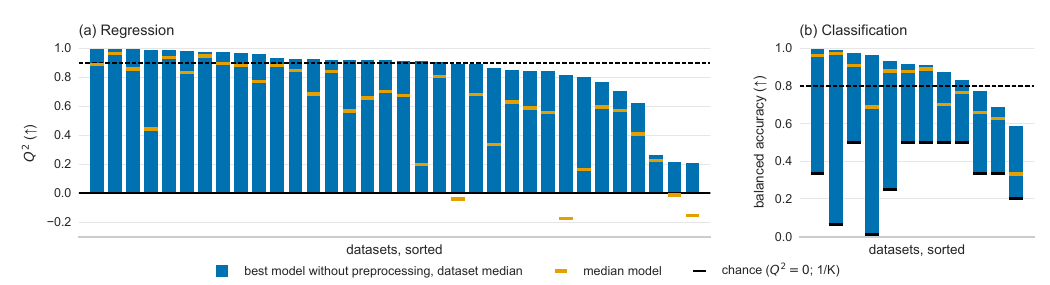}
  \caption{\textbf{Without preprocessing the best model predicts most datasets well, a typical model far fewer.}
  One bar per dataset, sorted by the best model without preprocessing: (a) its median $Q^2$ over the dataset's regression targets, (b) its \acrshort{ba} on each classification dataset (one target each).
  Bars start at chance (black): $Q^2 = 0$, which predicting the mean scores, and $1/K$ for $K$ classes.
  Orange: the median model, the median over all models without preprocessing (per regression dataset, the median over its targets).
  Dashed lines: $Q^2 = 0.90$ and \acrshort{ba} $= 0.80$.}
  \label{fig:absolute}
\end{figure*}

\subsection{Small data}
\label{sec:tiny_setup}

Of the benchmark's regression targets, \numStudyNineTargets{} from \numStudyNineDatasets{} datasets have 14 to 45 labeled spectra; their test folds hold 3 to 15 spectra, and per-task \gls{cv} chooses on validation parts of similar size.
\Cref{sec:tiny_datasets} of the \ESI{} reports the rules on these targets.

\subsection{Robustness checks}
\label{sec:robustness_setup}

Two checks test whether the conclusions depend on parameters the benchmark fixes (protocols and results in \cref{sec:appendix_protocols}, \ESI{}).
The linear models and the \gls{svm} are refitted with their hyperparameters tuned on each training fold, and a parameter sweep varies twelve preprocessing steps around their defaults.
The preprocessing parameter sweep uses the \numStudyTwoModels{} chemometric, kernel and tree-ensemble models (without \gls{pcalda} on regression targets), scored as in the benchmark; the checks of the next subsection use all models of the benchmark.

\subsection{Spectral quality and spectral regions}
\label{sec:quality_setup}

Across the benchmark, spectral quality varies together with the samples, instruments and targets.
A few datasets keep the samples fixed and change only the acquisition or the spectral range: they measure the same samples in different ways or come with a range defined by their source.
Four checks ask whether recipe benefit follows spectral quality: a label-free quality proxy, two acquisition times of the same mixtures, and averaging of replicate spectra or of spectra of one sample from several instruments (\cref{sec:spectral_quality}, \ESI{}).

\label{sec:regions_setup}
Three checks ask whether a restricted spectral range defined by the data source does better than the full spectrum, as the model input or as the range on which \gls{msc} is fitted (\cref{sec:source_regions_setup}, \ESI{}).

\section{Results}
\label{sec:results}

\Cref{sec:results_model_vs_recipe} compares how much the recipe and the model change the error.
\Cref{sec:results_by_model} measures which recipes help each model family across the benchmark, and \cref{sec:results_selection} asks how to choose a recipe for a new dataset: chosen in advance from these measurements, or selected per task by \gls{cv}.
\Cref{sec:results_robustness} tests the robustness of the results.
The main text reports model families; the results for every recipe and every model are in \cref{sec:appendix_native_results} of the \ESI{}.

\subsection{The model matters more than the recipe}
\label{sec:results_model_vs_recipe}

Without preprocessing most datasets are already predicted well, but only by the right model (\cref{fig:absolute}).
The best model reaches a median $Q^2 \geq 0.90$ on 20 of the 34 regression datasets and a \gls{ba} of 0.80 or more on 9 of the 12 classification datasets.
A typical model, the median over all models, does so on only 3 regression and 6 classification datasets.

\begin{figure}[t]
  \centering
  \includegraphics[width=\linewidth]{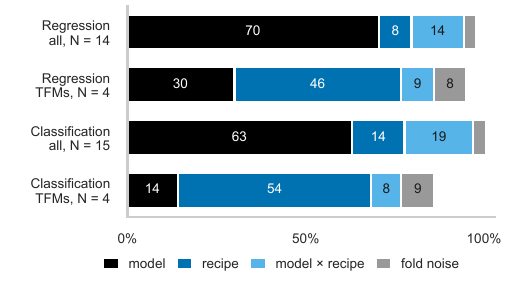}
  \caption{\textbf{The choice of model changes the score far more than the choice of recipe.}
  Among the \acrshortpl{tfm} the recipe share is larger only because the four models perform similarly.
  Shares of the variance in log \acrshort{rmse} (regression) or \acrshort{ba} (classification) across a target's configurations explained by the model, the recipe and their interaction, with the part of the interaction that fold-to-fold noise alone would produce shown separately.
  Medians over targets (they need not add up to 100\%), for all models and for the four \acrshortpl{tfm} alone; N: number of models.
  Shares from a two-way ANOVA per target (\cref{sec:outcomes}); the interaction exceeds the fold-to-fold noise ($p < 0.05$) on all \numStudyOneRegTargets{} regression and 11 of the 12 classification targets.}
  \label{fig:variance_shares}
\end{figure}

Most of the variation between a target's configurations comes from the model (\cref{fig:variance_shares}).
Across the configurations of a regression target, the model accounts for a median of 70\% of the variance in log \gls{rmse} and the recipe for 8\%; in classification, too, the model dominates.
Which recipe is best also depends on the model: the interaction of model and recipe exceeds the fold-to-fold noise on nearly every target.
\Cref{sec:results_by_model} examines the recipes per model family for this reason.

\begin{figure*}[t]
  \centering
  \includegraphics[width=\linewidth]{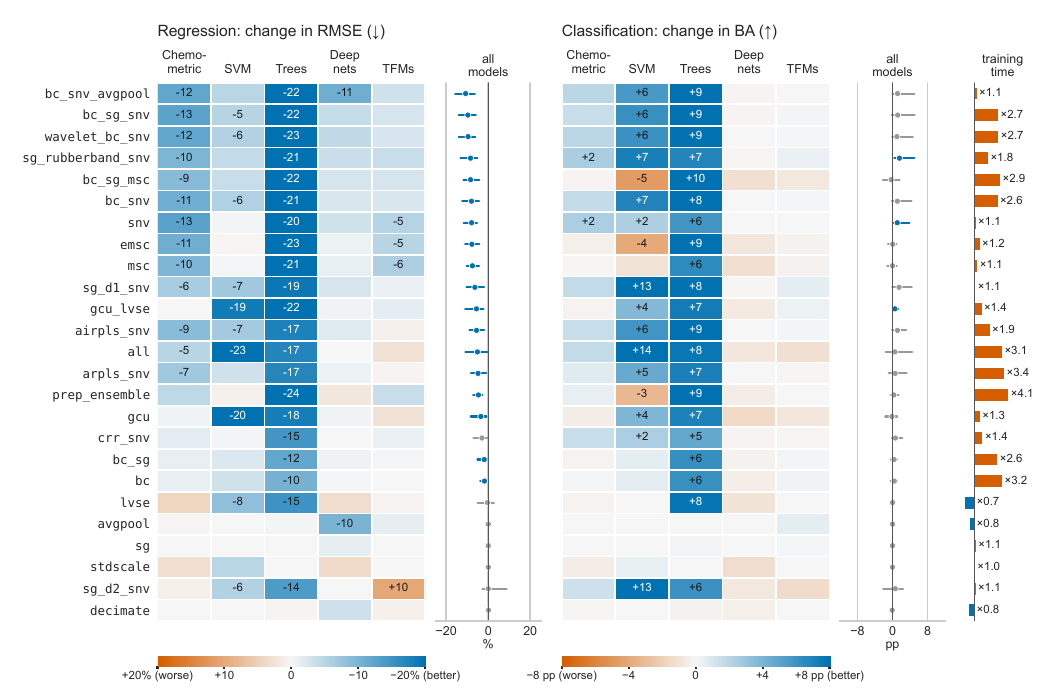}
  \caption{\textbf{Recipes that contain \acrshort{snv} improve the chemometric models, the \acrshort{svm} and the tree ensembles in both task types; the \acrshortpl{tfm} change much less, and the deep networks gain mainly from pooling.}
  Scatter correction (\texttt{msc}, \texttt{emsc}) helps in regression but not in classification; smoothing alone, column-wise scaling, decimation and the second derivative bring little in either.
  Cells: median change against \texttt{none} over the (model, target) pairs of a family, in \acrshort{rmse} (\%, \numStudyOneRegTargets{} targets) or balanced accuracy (pp, \numStudyOneClsTargets{} targets); blue is better, numbers mark changes of at least 5\% or 2~pp.
  Whiskers: median over the pairs of all models with dataset-clustered 95\% bootstrap interval, colored where it excludes zero.
  Right: median training time relative to \texttt{none}.
  Rows sorted by the regression median.}
  \label{fig:effect_map}
\end{figure*}

With a recipe chosen per task, the other models still trail the \glspl{tfm} in regression and only match them in classification.
The best of the ten other regression models, each with its recipe chosen per task, beats the best \gls{tfm} without preprocessing on only 22 of the \numStudyOneRegTargets{} regression targets.
In classification the two are on par (\cref{tab:chem_vs_tfm}, \ESI{}).
\begin{answerbox}{1. How much does the recipe matter compared with the model?}
The model matters more than the recipe, and preprocessing does not let the other models catch up: on raw spectra a \acrfull{tfm} is the strongest choice.
\end{answerbox}

\subsection{Which recipes help which model family}
\label{sec:results_by_model}

\begin{figure}[!t]
  \centering
  \includegraphics[width=\columnwidth]{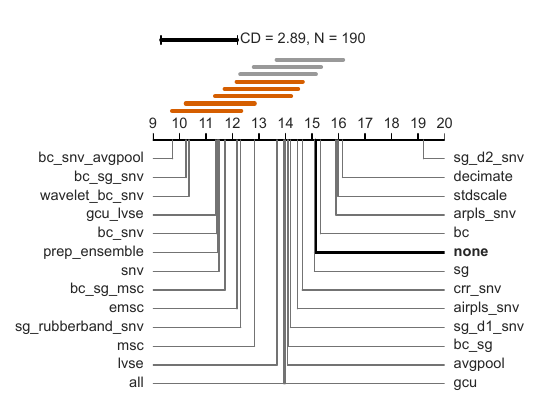}\\[4pt]
  \includegraphics[width=\columnwidth]{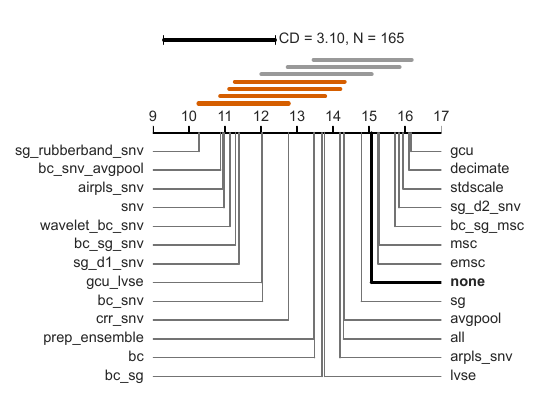}
  \caption{\textbf{In regression nine of the \numOtherRecipes{} recipes rank significantly above no preprocessing and one below it, in classification seven, all containing \acrshort{snv}, and in neither task type can the leading recipes be ordered further.}
  Critical-difference diagrams for regression (top) and classification (bottom): each recipe is placed at its mean rank over the (model, dataset family) blocks, a model's ranks on the targets of one family averaged first (1 = best), recipes joined by a bar are not significantly different at the 5\% level (Nemenyi test), and bars that include \texttt{none} are gray.
  N: number of (model, dataset family) blocks.}
  \label{fig:cd_diagrams}
\end{figure}

How much preprocessing gains for a model depends on how far the model is from the best configuration without it (\cref{fig:model_gap}; correlation over the models in \cref{sec:appendix_per_model}, \ESI{}).
The farther a family starts, the more it gains (\cref{tab:family_recipes}): with the recipe chosen per task by \gls{cv}, the \gls{svm} lowers its \gls{rmse} by a median of 34.1\%, the \glspl{tfm} by 6.4\%.
For the \gls{svm} this more than halves the distance to the best configuration (\cref{fig:model_gap}).
Classification shows the same pattern (\cref{tab:native_model_gains}, \ESI{}).
Preprocessing narrows the distance without closing it: even with the oracle, \gls{pls} stays 49.0\% above the best configuration (\cref{tab:oracle_vs_used}, \ESI{}).

\Cref{fig:effect_map} shows which recipes produce these gains in each family.
In regression the recipes that normalize each spectrum or correct its scatter lead in every family, and every family recipe contains such a step (\cref{tab:family_recipes}).
The family recipe gains most for the \gls{svm} and the tree ensembles and least for the deep networks and the \glspl{tfm}; for the \glspl{tfm} no other recipe gains more (\cref{fig:effect_map}).
The models of a family need not share its recipe: most have another best recipe of their own (\cref{fig:model_recipe_change}, \ESI{}).
In classification the leading recipes also contain \gls{snv}, but only three raise \gls{ba} significantly, a few datasets carry most of the gain, and the scatter corrections that lead in regression barely change \gls{ba}.

Rank tests ask a different question than the medians: whether a recipe beats \texttt{none} consistently across models and dataset families (\cref{fig:cd_diagrams}).
In regression only half of the recipes that lower the median error significantly pass it, and the second derivative (\texttt{sg\_d2\_snv}) ranks significantly below \texttt{none} and every other recipe.
In classification more recipes pass it than raise the median \gls{ba} significantly.

\begin{table*}[t]
\centering
\footnotesize
\caption{\textbf{Choosing per task by \acrshort{cv} beats both the family and the global recipe in every regression family and over all models in classification.}
Rules as in \cref{sec:outcomes}.
Family recipe: the recipe shown is chosen on all datasets; each dataset is scored with the choice on all other datasets.
Median: change against no preprocessing, in \% of \acrshort{rmse} or pp of \acrshort{ba}, median over the (model, target) pairs of the family or of all models with its 95\% bootstrap interval; gray where the interval includes zero; bold: the largest gain among the three rules left of the oracle, an upper bound chosen on the test folds.
Worse: share of pairs worse than no preprocessing.
Per-task \acrshort{cv} against the family recipe on the same pairs: a median of 3.7\% lower \acrshort{rmse} (1.2 to 7.7) and 1.3~pp higher \acrshort{ba} (0.6 to 3.3), better on 63\% and 74\% of the pairs.}
\label{tab:family_recipes}
\setlength{\tabcolsep}{4pt}
\begin{tabular}{@{}l !{\hspace{8pt}} r@{}l@{\,}lr !{\hspace{8pt}} l r@{}l@{\,}lr !{\hspace{8pt}} r@{}l@{\,}lr !{\hspace{8pt}} r@{}l@{\,}l@{}}
\toprule
 & \multicolumn{4}{c}{Global recipe} & \multicolumn{5}{c}{Family recipe} & \multicolumn{4}{c}{Per-task \acrshort{cv}} & \multicolumn{3}{c}{Oracle} \\
\cmidrule(lr){2-5}\cmidrule(lr){6-10}\cmidrule(lr){11-14}\cmidrule(lr){15-17}
Family (models) & \multicolumn{3}{c}{Median} & Worse (\%) & Recipe & \multicolumn{3}{c}{Median} & Worse (\%) & \multicolumn{3}{c}{Median} & Worse (\%) & \multicolumn{3}{c}{Median} \\
\midrule
\multicolumn{17}{@{}l}{\emph{Regression: \acrshort{rmse} (\%) $\downarrow$; global recipe \texttt{bc\_snv\_avgpool}}} \\[0.1em]
Chemometric (4) & $-12$ & $.1$ & ${}_{[-20.7,\,-5.1]}$ & 33 & \texttt{snv} & $-9$ & $.5$ & ${}_{[-17.6,\,-2.6]}$ & 33 & $\mathbf{-18}$ & $\mathbf{.2}$ & ${}_{[-25.3,\,-13.0]}$ & 18 & $-25$ & $.0$ & ${}_{[-31.6,\,-20.3]}$ \\
\acrshort{svm} (1) & $-4$ & $.9$ & ${}_{[-14.6,\,-0.3]}$ & 29 & \texttt{all} & $-23$ & $.3$ & ${}_{[-34.3,\,-13.0]}$ & 15 & $\mathbf{-34}$ & $\mathbf{.1}$ & ${}_{[-42.7,\,-22.9]}$ & 8 & $-35$ & $.3$ & ${}_{[-43.1,\,-24.5]}$ \\
Tree ensembles (3) & $-22$ & $.0$ & ${}_{[-29.9,\,-16.3]}$ & 10 & \texttt{prep\_ensemble} & $-24$ & $.1$ & ${}_{[-31.7,\,-18.1]}$ & 6 & $\mathbf{-31}$ & $\mathbf{.7}$ & ${}_{[-38.4,\,-23.6]}$ & 4 & $-37$ & $.5$ & ${}_{[-45.3,\,-30.2]}$ \\
Deep networks (2) & $-10$ & $.8$ & ${}_{[-19.2,\,-4.2]}$ & 29 & \texttt{bc\_snv\_avgpool} & $-6$ & $.2$ & ${}_{[-12.8,\,-1.9]}$ & 33 & $\mathbf{-12}$ & $\mathbf{.3}$ & ${}_{[-23.8,\,-6.4]}$ & 20 & $-21$ & $.5$ & ${}_{[-32.1,\,-14.9]}$ \\
\acrshortpl{tfm} (4) & \textcolor{gray}{$-3$} & \textcolor{gray}{$.2$} & \textcolor{gray}{${}_{[-9.0,\,+0.5]}$} & 43 & \texttt{msc} & $-5$ & $.8$ & ${}_{[-9.5,\,-3.2]}$ & 30 & $\mathbf{-6}$ & $\mathbf{.4}$ & ${}_{[-10.7,\,-3.4]}$ & 32 & $-18$ & $.5$ & ${}_{[-30.9,\,-13.5]}$ \\
\midrule
All models (14) & $-10$ & $.8$ & ${}_{[-15.8,\,-6.4]}$ & 30 & \emph{per family} & $-11$ & $.3$ & ${}_{[-16.1,\,-8.3]}$ & 26 & $\mathbf{-16}$ & $\mathbf{.9}$ & ${}_{[-22.8,\,-12.8]}$ & 19 & $-25$ & $.8$ & ${}_{[-32.7,\,-21.3]}$ \\
\midrule
\multicolumn{17}{@{}l}{\emph{Classification: \acrshort{ba} (pp) $\uparrow$; global recipe \texttt{sg\_rubberband\_snv}}} \\[0.1em]
All models (15) & $+1$ & $.6$ & ${}_{[+0.4,\,+5.0]}$ & 28 & \emph{per family} & \textcolor{gray}{$+0$} & \textcolor{gray}{$.6$} & \textcolor{gray}{${}_{[0.0,\,+1.9]}$} & 39 & $\mathbf{+1}$ & $\mathbf{.8}$ & ${}_{[+1.1,\,+5.9]}$ & 14 & $+3$ & $.6$ & ${}_{[+2.2,\,+7.0]}$ \\
\bottomrule
\end{tabular}
\end{table*}

\begin{figure*}[tbp]
  \centering
  \includegraphics[width=\linewidth]{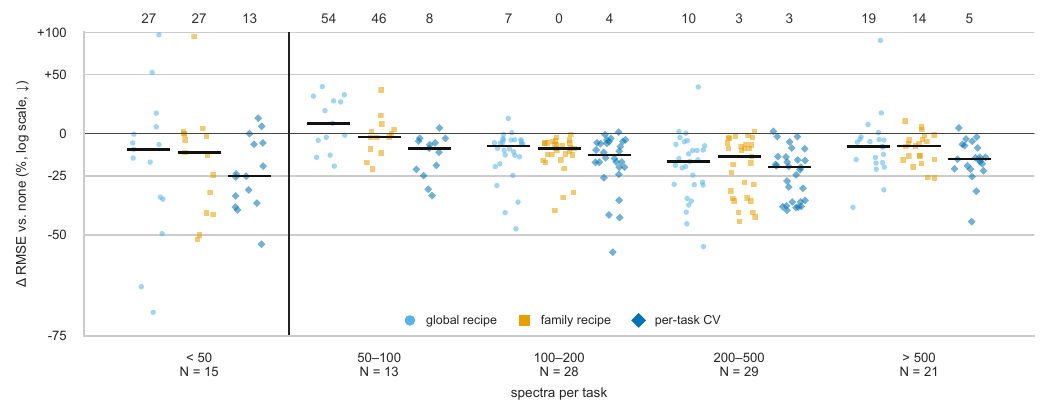}
  \caption{\textbf{Per-task \acrshort{cv} gains more than the global and family recipes at every dataset size.}
  Points: targets, median change in \acrshort{rmse} against \texttt{none} over the models, on a log-ratio axis; bars: group medians; numbers on top: share of targets worse than \texttt{none} (\%).
  Groups by number of labeled spectra (N: targets).}
  \label{fig:selection_by_size}
\end{figure*}

\Cref{fig:model_recipe_change} in the \ESI{} tests the expectations of \cref{sec:tf_predictions} model by model.
Column-wise standard scaling, to which the trees are invariant and the \gls{svm} is not, leaves the tree ensembles unchanged, helps only the \gls{svm} and makes the chemometric models and the deep networks slightly worse.
\texttt{snv} lowers the error of \gls{pcr} and \gls{pls} by about the same amount.
\texttt{gcu\_lvse} raises the error of RamanPFN, which computes these features itself, yet in regression it is among the three best recipes of the \gls{svm} and \gls{xgb}.
The other \glspl{tfm} respond to per-spectrum normalization: their best regression recipes are \texttt{snv} (Kumo), \texttt{emsc} (TabICLv2) and \texttt{prep\_ensemble} (TabPFN-3.5), which contains both.
\begin{answerbox}{2. Which models gain, and from which recipes?}
Preprocessing gains most where the model is weakest without it, and in regression the step that gains is a per-spectrum normalization or scatter correction.
\end{answerbox}

\subsection{Choosing a recipe for a new dataset}
\label{sec:results_selection}

The rows for all models in \cref{tab:family_recipes} compare the global recipe, the family recipe, per-task \gls{cv} and the oracle in both task types (\cref{sec:outcomes}); classification has no rows per model family, since its 12 targets are too few to compare the families.
Per-task \gls{cv} gains most in both task types and is worse than \texttt{none} on the fewest (model, target) pairs.
It lowers \gls{rmse} by a median of 16.9\% and raises \gls{ba} by 1.8~pp, and it beats the family recipe on 63\% of the (model, target) pairs in regression and 74\% in classification.
In regression the family recipe gains slightly more than the global recipe; in classification it gains less and is worse than \texttt{none} on 39\% of the pairs.
For the chemometric models per-task \gls{cv} is also the reliable choice, since their family recipe does not lower the error of \gls{pls}, \gls{pcr} and ridge significantly (\cref{tab:native_model_gains}, \ESI{}).
Recipe selectors trained on descriptors of the dataset do not choose clearly better recipes than the family recipe (\cref{sec:results_meta_selector}, \ESI{}).

\label{sec:results_tiny_datasets}
Per-task \gls{cv} leads at every dataset size, most clearly when data are scarce (\cref{fig:selection_by_size}).
No rule avoids every failure: even per-task \gls{cv} is worse than \texttt{none} on 19\% of the regression pairs.
Failures become rarer with more data, without a sharp threshold.
On the \numStudyNineTargets{} targets with fewer than 50 labeled spectra per-task \gls{cv} lowers \gls{rmse} by a median of 25\% (\cref{tab:small_data}, \ESI{}).
\begin{answerbox}{3. Can a recipe be chosen in advance?}
Per-task \acrshort{cv} is the best rule at every dataset size; chosen in advance, the family recipe is the cheaper default in regression and the global recipe in classification.
\end{answerbox}

\subsection{Robustness of the results}
\label{sec:results_robustness}

Four checks test whether these results depend on parameters the benchmark fixes or on properties of the spectra; their protocols and full results are in the \ESI{}.

\subsubsection{Model and preprocessing parameters}
\label{sec:results_param_sensitivity}

Tuning the hyperparameters of the linear models and the \gls{svm} leaves the regression ordering of the recipes nearly unchanged and reorders only the leading recipes in classification; the \gls{svm}'s recipe depends on its hyperparameters, and tuned it gains most from \texttt{bc\_sg\_msc} (\cref{sec:results_tuned_models}, \ESI{}).
Tuning the preprocessing parameters gains less than choosing the recipe: even the best value in the sweep raises \gls{ba} by at most 1.5~pp and lowers \gls{rmse} by at most 3.4\% against the default (\cref{tab:study2_best}, \ESI{}).

\subsubsection{Spectral quality and spectral regions}
\label{sec:results_spectral_quality}

The benefit of a recipe shows no consistent dependence on spectral quality: of 250 tests per task type, model family and recipe, 32 are significant, 25 with larger gains on cleaner spectra and seven on noisier ones, and averaging replicate spectra before modeling does not beat averaging the predictions of the single spectra, except for the \glspl{tfm} (\cref{sec:appendix_quality_results}, \ESI{}).
Restricting the input to a fingerprint region, or fitting \gls{msc} on a nominally peak-free interval, does not help in general (\cref{sec:results_microgel_fp,sec:results_sugar_region,sec:results_lange_msc}, \ESI{}).

\section{Discussion}
\label{sec:discussion}

The model sets how well a Raman target can be predicted, and the recipe adjusts it (\cref{sec:results_model_vs_recipe}).
Careful preprocessing cannot make up for a weak model, and a \gls{tfm} does not need it to lead: on most regression targets no other model, even with its per-task recipe, overtakes the best \gls{tfm} on the raw spectra.
This leads to the following practical guideline: choose the model first, a \gls{tfm} wherever hardware and prediction time allow (\cref{fig:speed_vs_score}, \ESI{}), and then the recipe for that model.

The order of the gains follows from what each family can absorb (\cref{sec:tf_predictions,sec:results_by_model}).
A scatter factor or a sloping baseline changes from one spectrum to the next, so no column-wise operation removes it; a model that does not normalize each spectrum has to fit around it, and per-spectrum normalization or scatter correction removes it before training.
This is why these steps lead in every family in regression.
Standard scaling changes the chemometric models, here for the worse, presumably because it gives the low-variance channels between the bands, which carry mostly noise, the same weight as the bands; it helps the \gls{svm} and leaves the tree ensembles unchanged, as their invariance predicts, and \texttt{gcu\_lvse} does not help RamanPFN, which computes these features itself.
Only the expectation that \gls{pcr} gains more than \gls{pls} from scatter correction did not hold.

The \glspl{tfm} also respond to preprocessing: their family recipe in regression is \texttt{msc}, a per-spectrum scatter correction, whereas column-wise scaling, which they appear to absorb, changes nothing.
This is consistent with the argument of \citet{wei2026attributing} that pretrained spectral encoders look insensitive to preprocessing because they normalize every spectrum internally: the \glspl{tfm} used here have no such step, and TabICLv2 and TabPFN-3.5 gain when a recipe supplies it.
The argument does not explain why Kumo and RamanPFN barely change, since neither normalizes each spectrum: Kumo transforms each feature (column) on its own, and RamanPFN feeds TabPFN its own derived features (\cref{sec:models}).
The RamanPFN-style representation, \texttt{gcu\_lvse}, serves some other models well but not all (\cref{sec:results_by_model}), so a representation proposed with one architecture can transfer to others.

Our results partly agree with \citet{poth2022extensive}, who found the best preprocessing to be algorithm-specific and not predictable from the algorithm class: a recipe per model family is a useful default, but models of one family still prefer different recipes.
Like \citet{deng2026one} on \gls{nir} data, we find that the preferred preprocessing differs between model classes.
The second derivative selected for \gls{pls} there, however, raises its regression error on our Raman targets (\cref{fig:model_recipe_change}, \ESI{}), which suggests that such recommendations do not carry over between spectroscopic techniques.

As a recipe chosen in advance we recommend the family recipe in regression (\cref{tab:family_recipes}).
That recipes with \gls{snv} lead in Raman regression is not new: the sensitivity check of RamanBench\citep{koddenbrock2026ramanbench} found it for chemometric models and deep networks, and here the regression family recipe of every model family contains \gls{snv} or a scatter correction.
If one recipe has to serve every regression model, plain \texttt{snv} is a simple candidate: it is among the leading recipes, costs almost no extra training time and is the family recipe of the chemometric models (\cref{fig:effect_map}).
The global recipe, \texttt{bc\_snv\_avgpool}, adds baseline correction before \texttt{snv} and average pooling after it, and the rank tests do not separate the two (\cref{fig:cd_diagrams}).
In classification the global recipe, \texttt{sg\_rubberband\_snv}, is the better default, since the family recipes gain less (\cref{sec:results_selection}), though on far fewer targets.

The gap to the oracle shows how much a perfect choice could gain, not what a selection procedure will achieve.
In practice the choice is between a recipe chosen in advance and one chosen per task by \gls{cv} (\cref{sec:results_selection}).
A recipe chosen in advance needs no fitting on the new data but encodes only what a family needs on average; per-task \gls{cv} also adapts to the dataset, at the cost of fitting every recipe.
That it keeps its lead on the smallest datasets, whose validation folds hold only a few spectra, suggests that datasets differ in what they need more than the noise of the selection costs; the recipes chosen in advance help there mainly on the acid titrations (\cref{tab:small_data}, \ESI{}), though the few targets from other sources are thin evidence.
Both rules run without an expert inspecting the spectra, so the entire selection can be automated, for example in a self-driving laboratory or an in-line monitor that has to model a new sample type.\citep{tom2024selfdriving,lange2025setup}

Neither rule eliminates failures.
Per-task \gls{cv} includes no preprocessing among its candidates, so its remaining failures come from the noise of the validation folds,\citep{schneider2025overtuning} which a further \gls{cv} on the same data does not remove.
Tuning the preprocessing parameters per dataset promises little: in the parameter sweep even the best value in-sample gains less than the choice of recipe (\cref{sec:results_param_sensitivity}).

That neither spectral quality (\cref{sec:results_spectral_quality}) nor other dataset properties (\cref{sec:results_meta_selector}, \ESI{}) predict which recipe helps argues against choosing a recipe from how noisy the spectra look.
Our tests cannot rule out a dependence, since the noise proxy is confounded with task type and domain, but they give no basis for such a rule.
For replicate spectra, averaging predictions rather than spectra makes better use of the redundancy, except for the \glspl{tfm}.

\emph{Limitations.}
Our conclusions are bounded by several design choices.
The benchmark consists of public datasets, which may favor well-controlled laboratory acquisitions over in-line or field measurements, where preprocessing could gain more.
The benchmark contains far fewer classification than regression targets, so the classification results are less certain.
The recipes are fixed sequences of common steps; other orders and combinations of the same steps were not tested.
No learned preprocessor, such as a network trained to denoise and remove the baseline,\citep{hu2024rspssl} and no pretrained spectral encoder\citep{eranti2026raman} was tested.
Model hyperparameters are fixed too.
Tuning changes the regression ordering little and reorders the leading classification recipes, but every recipe that beats \texttt{none} significantly by default still does when tuned (\cref{sec:results_tuned_models}, \ESI{}).

\section{Conclusions}
\label{sec:conclusion}

Preprocessing still changes the error of every model family we tested, the \glspl{tfm} included, but much less than the model does.
Without preprocessing the best \gls{tfm} of each target is at least as good as the other models with their recipe chosen per task, better in regression and on par in classification.
How much a recipe helps depends on the model family: the farther a family is from the best configuration without preprocessing, the more it gains, and the \glspl{tfm} gain least.
In regression, recipes containing \gls{snv} or a scatter correction lead, and plain \gls{snv}, the family recipe of the chemometric models, does so at almost no extra cost.
In classification, which rests on far fewer tasks, a recipe per model family gains less than one recipe for all models.
These conclusions largely held with tuned model hyperparameters and with varied preprocessing parameters.
Our tests found no consistent dependence of the recipe benefit on spectral quality.
In regression, selectors trained on dataset properties did not find a clearly better recipe than the family recipe.
Even per-task \gls{cv} does not avoid every failure: individual models still did worse with it than without preprocessing at every dataset size.

\begin{answerbox}{Rules for a new Raman dataset}
\raggedright\setlength{\leftmargini}{1.3em}
\begin{enumerate}
\setlength{\itemsep}{2pt}\setlength{\parsep}{0pt}
\item Choose the model first: where hardware and prediction time allow, use a \acrlong{tfm}.
\item Where compute allows, choose the recipe per task by \acrshort{cv} inside the training folds; \acrshort{pls}, \acrshort{pcr} and ridge need it most.
\item Otherwise use the family recipe in regression and \texttt{sg\_rubberband\_snv} in classification as cheap defaults.
\item Avoid the second derivative, and column-wise scaling except for the \acrshort{svm}.
\item Below 100 labeled spectra, choose the recipe per task.
\end{enumerate}
\end{answerbox}

\section*{Author contributions}
Contributions are given in the CRediT taxonomy.
Mario Koddenbrock: conceptualization, methodology, software, formal analysis, data curation, visualization, writing -- original draft.
Christoph Lange: conceptualization, methodology, resources, writing -- review and editing.
Erik Rodner: conceptualization, methodology, supervision, funding acquisition, writing -- review and editing.

\section*{Conflicts of interest}
There are no conflicts to declare.

\section*{Data availability}
All datasets are public third-party data, loaded with the open-source \texttt{raman-data} package; no new spectra were recorded.
We published the \numRecipes{} recipes and each of their steps with a scikit-learn interface in the open-source \texttt{raman-bench} package.
The code, together with all configurations and all results, is available at \url{https://github.com/ml-lab-htw/RamanPreprocessing}.
The code version used for this article will be archived on Zenodo upon acceptance, and its DOI will be added here.

\section*{Acknowledgments}
This work was funded by the Deutsche Forschungsgemeinschaft (DFG, German Research Foundation) under grants FIP-12 (Project-ID 528483508) and MEDEA (Project-ID 561489561).

\bibliography{references}
\bibliographystyle{rsc}

\newgeometry{onecolumn,left=3cm,right=3cm,top=2cm,bottom=2.25cm}
\onecolumn
\glsresetall
\glsunsetcommon
\renewcommand{\appendix}{}
\setcounter{section}{0}
\setcounter{table}{0}
\setcounter{figure}{0}
\setcounter{equation}{0}
\renewcommand{\thesection}{S\arabic{section}}
\renewcommand{\thetable}{S\arabic{table}}
\renewcommand{\thefigure}{S\arabic{figure}}
\renewcommand{\theequation}{S\arabic{equation}}
\renewcommand{\theHsection}{S\arabic{section}}
\renewcommand{\theHtable}{S\arabic{table}}
\renewcommand{\theHfigure}{S\arabic{figure}}
\renewcommand{\theHequation}{S\arabic{equation}}
\renewcommand{\figurename}{Fig.}
\subsectionfont{\sffamily\normalsize}
\titlespacing*{\section}{0pt}{3.5ex plus 1ex minus .2ex}{2.3ex plus .2ex}
\titlespacing*{\subsection}{0pt}{3.25ex plus 1ex minus .2ex}{1.5ex plus .2ex}

\begin{center}
{\sffamily\Large\textbf{Supplementary information}}\\[1ex]
{\sffamily\large Does machine learning on Raman spectra still need preprocessing? A benchmark from chemometrics to tabular foundation models}\\[1ex]
{\sffamily Mario Koddenbrock, Christoph Lange and Erik Rodner}
\end{center}

\addtocontents{toc}{\protect\setcounter{tocdepth}{2}}
\setcounter{tocdepth}{2}
\makeatletter\renewcommand*\l@subsection{\@dottedtocline{2}{1.5em}{2.9em}}\makeatother
\tableofcontents

\setlength{\glsdescwidth}{0.75\linewidth}
\printnoidxglossary[sort=letter,style=long,title=Abbreviations]

\section{Datasets of the benchmark}
\label{sec:appendix_datasets}

\Cref{tab:datasets} lists the datasets and targets of the benchmark with their source publications; the selection is described in \cref{sec:datasets} of the main article.

\begin{table*}[tbp]
\centering
\caption{\textbf{The benchmark's 46 datasets and 118 targets.}
Descriptions of the datasets, their acquisition and their targets are in the cited publications.
Family: datasets that share samples or a measurement campaign form one dataset family (--: a family of one dataset).
$^{a}$~Classes with fewer than nine spectra dropped; $^{b}$~subsampled to 30{,}000 spectra;
$^{c}$~split by subject or specimen;
$^{d}$~channels not equally spaced in Raman shift;
$^{e}$~surface-enhanced Raman scattering.
}
\label{tab:datasets}
\footnotesize
\begin{tabular}{@{}lclrrrrcl@{}}
\toprule
Dataset & Task & Family & Datasets & Targets & Spectra & Features & Range (cm$^{-1}$) & Ref. \\
\midrule
\multicolumn{9}{@{}l}{\textit{Materials science}} \\
ML Raman Open Dataset (MLROD)$^{b}$ & Class. & -- & 1 & 1 & 130{,}061 & 1{,}836 & 141--1100 & \citep{berlanga2022convolutional} \\
RRUFF Minerals$^{a}$ & Class. & -- & 1 & 1 & 1{,}162 & 1{,}142 & 303--853 & \citep{lafuentepower} \\
Synthetic Organic Pigments$^{a}$ & Class. & -- & 1 & 1 & 325 & 561 & 1189--1651 & \citep{fremout2012identification} \\
\midrule
\multicolumn{9}{@{}l}{\textit{Biology}} \\
\textit{E.~coli} Fermentation$^{d}$ & Regr. & \textit{E.~coli} & 1 & 2 & 379 & 1{,}870 & 391--3385 & \citep{lange2025setup} \\
\textit{E.~coli} Metabolites Dig4Bio$^{d}$ & Regr. & \textit{E.~coli} & 1 & 3 & 384 & 1{,}869 & 391--3384 & \citep{lange2025setup} \\
\textit{R.~eutropha} Copolymer Fermentations & Regr. & -- & 1 & 6 & 82 & 2{,}776 & 405--3180 & \citep{lange2024data} \\
\textit{Streptococcus thermophilus} Ferm. Kaiser & Regr. & -- & 1 & 1 & 14 & 1{,}501 & 300--1800 & \citep{streptococcus2026kaiser} \\
Bio-Catalysis Monitoring of AXP$^{d}$ & Regr. & -- & 1 & 4 & 344 & 2{,}048 & $-32$ to 3385 & \citep{koddenbrock2026ramanbench} \\
Bioprocess Analytes$^{d}$ & Regr. & Bioprocess & 8 & 24 & 2{,}261 & 486--5{,}472 & 300--3500 & \citep{lange2025comparing} \\
Bioprocess Analytes \textit{E.~coli} Metabolites$^{d}$ & Regr. & \textit{E.~coli} & 1 & 2 & 1{,}920 & 594 & 402--1599 & \citep{lange2025setup} \\
Bioprocess Monitoring$^{d}$ & Regr. & Bioprocess & 1 & 8 & 6{,}960 & 1{,}870 & 391--3385 & \citep{lange2026deep} \\
Locust Phase State (Hemolymph)$^{c,d}$ & Class. & -- & 1 & 1 & 5{,}000 & 855 & 928--2269 & \citep{holman2026datasets} \\
Mutant Wheat$^{b}$ & Class. & -- & 1 & 1 & 53{,}134 & 1{,}748 & 296--2043 & \citep{sen2023differentiation} \\
Yeast Fermentation & Regr. & -- & 1 & 4 & 58 & 1{,}900 & 401--2300 & \citep{legner2019application} \\
\midrule
\multicolumn{9}{@{}l}{\textit{Medicine}} \\
AIT Blood Glucose (SERS)$^{c,d,e}$ & Regr. & -- & 1 & 1 & 35 & 1{,}999 & $-1392$ to 2746 & \citep{ait2024glucose} \\
CSPP Serum Metabolites$^{c,d,e}$ & Class. & -- & 1 & 1 & 150 & 2{,}048 & $-310$ to 3271 & \citep{esposito2021label} \\
Prostate Cancer SERS Serum$^{c,e}$ & Class. & -- & 1 & 1 & 12{,}601 & 725 & -- & \citep{xue2025deep,bi2024sersomes} \\
Saliva Alzheimer$^{c}$ & Class. & Saliva & 1 & 1 & 1{,}151 & 885 & 401--1598 & \citep{bertazioli2024integrated} \\
Saliva COVID-19$^{c}$ & Class. & -- & 1 & 1 & 2{,}501 & 885 & 401--1598 & \citep{bertazioli2024integrated} \\
Saliva Parkinson$^{c}$ & Class. & Saliva & 1 & 1 & 1{,}476 & 885 & 401--1598 & \citep{bertazioli2024integrated} \\
Stroke SERS Serum$^{c,d,e}$ & Class. & -- & 1 & 1 & 4{,}020 & 724 & 200--2000 & \citep{xue2025deep} \\
\midrule
\multicolumn{9}{@{}l}{\textit{Chemistry}} \\
Acetic Concentration & Regr. & Acid titration & 1 & 2 & 42 & 11{,}084 & 100--3425 & \citep{echtermeyer2021inline} \\
Adenine SERS Trial$^{e}$ & Regr. & Adenine & 4 & 4 & 3{,}516 & 534 & 400--1999 & \citep{fornasaro2020surface} \\
Chlorinated Sample Identification$^{d}$ & Class. & -- & 1 & 1 & 230 & 2{,}473 & 350--3500 & \citep{flanagan2023comparative} \\
Citric Concentration & Regr. & Acid titration & 1 & 1 & 45 & 11{,}084 & 100--3425 & \citep{echtermeyer2021inline} \\
Formic Concentration & Regr. & Acid titration & 1 & 3 & 24 & 11{,}084 & 100--3425 & \citep{echtermeyer2021inline} \\
Gasoline Properties (Benchtop) & Regr. & Gasoline & 1 & 12 & 179 & 961 & 98--3801 & \citep{voigt2019using,legner2019using} \\
Gasoline Properties (Handheld) & Regr. & Gasoline & 1 & 12 & 179 & 1{,}901 & 400--2300 & \citep{voigt2019using,legner2019using} \\
Itaconic Concentration & Regr. & Acid titration & 1 & 2 & 21 & 11{,}689 & $-37$ to 3470 & \citep{echtermeyer2021inline} \\
Levulinic Concentration & Regr. & Acid titration & 1 & 2 & 36 & 11{,}084 & 100--3425 & \citep{echtermeyer2021inline} \\
Microgel Size & Regr. & -- & 1 & 1 & 235 & 11{,}084 & 100--3425 & \citep{koronaki2024nonlinear} \\
Microgel Synthesis Flow vs. Batch & Regr. & -- & 1 & 1 & 14 & 11{,}084 & 100--3425 & \citep{kaven2021line} \\
Microgel Synthesis in Flow & Regr. & -- & 1 & 1 & 86 & 11{,}084 & 100--3425 & \citep{kaven2024data} \\
Succinic Concentration & Regr. & Acid titration & 1 & 2 & 70 & 11{,}567 & $-20$ to 3450 & \citep{echtermeyer2021inline} \\
Sugar Mixtures (High SNR)$^{d}$ & Regr. & Sugar & 1 & 4 & 1{,}960 & 2{,}000 & 142--3685 & \citep{georgiev2024hyperspectral} \\
Sugar Mixtures (Low SNR)$^{d}$ & Regr. & Sugar & 1 & 4 & 7{,}840 & 2{,}000 & 142--3685 & \citep{georgiev2024hyperspectral} \\
\midrule
Total & & & 46 & 118 & 238{,}495 & & & \\
\bottomrule
\end{tabular}
\end{table*}

Since every preprocessing step works on the channel index (\cref{sec:appendix_notation}), the spacing of the channels matters.
On 32 of the \numStudyOneDatasets{} datasets the channels are equally spaced in Raman shift.
On the other 14, marked $^{d}$ in \cref{tab:datasets}, the step between neighboring channels changes along the spectrum, by a factor of 1.2 to 5.2.
On these datasets smoothing windows, derivatives, penalties, pooling and the axis of rubberband and \gls{emsc} count channels rather than equal Raman-shift intervals.

\clearpage
\appendix

\section{Preprocessing methods and recipes}
\label{sec:appendix_theory}

This section gives the closed form of every preprocessing method in the \numRecipes{} recipes, to which the Methods refer (\cref{sec:recipes,sec:tf_predictions} of the main article).
The benchmark fixes every preprocessing parameter at a default, listed at the end of each method's subsection; \cref{tab:study2_best} gives the values tested in the parameter sweep (\cref{sec:appendix_param_results}).

\subsection{Notation and preprocessing operators}
\label{sec:appendix_notation}

A Raman spectrum is $\mathbf{x} \in \mathbb{R}^{p}$ with $j$-th intensity $x_j$, a dataset of $N$ spectra is $\mathbf{X} \in \mathbb{R}^{N \times p}$ with row $n$ written $\mathbf{x}_n$, and targets are $\mathbf{y} \in \mathbb{R}^N$ with scalar entries $y_n$; $n \in \{1, \dots, N\}$ indexes samples and $j \in \{1, \dots, p\}$ channels.
A recipe is a sequence of $k$ preprocessing steps; step $i \in \{1, \dots, k\}$ is a map $T_i : \mathbb{R}^{p_{i-1}} \to \mathbb{R}^{p_i}$ with $p_0 = p$, and the recipe is their composition $T = T_k \circ \cdots \circ T_1 : \mathbb{R}^{p} \to \mathbb{R}^{p_k}$, in the fixed pipeline order given in the Methods (\cref{sec:recipes} of the main article).
In each method's definition, $\mathbf{x}$ and $\mathbf{X}$ denote the step's input, the output of all earlier steps.
Every quantity computed across spectra is estimated on the spectra a model is trained on, and reused unchanged on validation and test spectra; quantities of a single spectrum, such as its baseline or its \gls{snv} statistics, are computed for every spectrum on its own.
Most primitives preserve dimensionality, $p_i = p_{i-1}$; exceptions are pooling, decimation, \gls{gcu}, \gls{lvse} and the concatenations of recipes, each flagged where defined below.

Standard notation: $\mathbf{1}$ is the all-ones vector and $\mathbf{I}$ the identity matrix, each with its size as subscript, $\operatorname{diag}(\mathbf{v})$ constructs a diagonal matrix from vector $\mathbf{v}$, and $\oslash$ denotes elementwise division.
The pipeline receives the intensities but not the Raman-shift axis, so every step works on the channel index.
The two steps that need an axis (rubberband and \gls{emsc}) use the channel position $\boldsymbol{\nu}$, equally spaced on $[-1, 1]$.
Any affine rescaling of $\boldsymbol{\nu}$ gives the same rubberband baseline and the same \gls{emsc} correction, and the interval only keeps the powers in \gls{emsc} numerically well conditioned.
The training-set mean spectrum and column-centered design matrix and target are
\begin{equation}
  \bar{\mathbf{x}} = \frac{1}{N} \sum_{n=1}^{N} \mathbf{x}_n \in \mathbb{R}^{p},
  \qquad
  \mathbf{X}_c = \mathbf{X} - \mathbf{1}_N \bar{\mathbf{x}}^{\top},
  \qquad
  \mathbf{y}_c = \mathbf{y} - \bar{y}\, \mathbf{1}_N,
  \label{eq:centering}
\end{equation}
with $\bar{y} = \frac{1}{N} \sum_n y_n$.

\subsection{Partial least squares}
\label{sec:appendix_pls}

\Gls{pls} compresses the spectrum into a few latent components, each a weighted sum of the channels chosen to covary as strongly as possible with the target, and regresses the target on them.
\Gls{pls} regression centers every column of $\mathbf{X}$ and $\mathbf{y}$ (\cref{eq:centering}) and does not scale them.
The fit is therefore invariant to column-wise shifts of $\mathbf{X}$ but not to rescaling: rescaling channel $j$ by $\theta_j$ multiplies its contribution to the first latent score by $\theta_j^2$, so external standard scaling changes the fit (\cref{sec:tf_predictions} of the main article).
\Gls{pls} then extracts $A \le \min(N - 1,\, p)$ latent components by \gls{nipals} deflation,\citep{wold_collinearity_1984} each defined by the weight vector that maximizes the covariance between a linear combination of the channels and the residual target; $A$ is its only hyperparameter.
For a $C$-class target the labels are one-hot encoded, centered column by column and fitted jointly (\gls{pls}2).

\subsection{Baseline correction methods}

Baseline correction removes a smooth additive background by estimating a baseline $\mathbf{z} \in \mathbb{R}^{p}$ and returning $\mathbf{x} - \mathbf{z}$.
In Raman spectra this background comes mostly from fluorescence and is broad, while the peaks are narrow.
The three penalized methods below fit a smooth curve to the spectrum and lower the weight of channels that lie above it, so that the curve follows the spectrum between the peaks and passes underneath them.
Let $\mathbf{D} \in \mathbb{R}^{(p-2) \times p}$ be the second-difference operator, so $(\mathbf{D} \mathbf{z})_j = z_j - 2 z_{j+1} + z_{j+2}$, and let $\boldsymbol{\omega} \in \mathbb{R}_{\ge 0}^{p}$ hold per-channel weights.
Given $\boldsymbol{\omega}$, the baseline solves
\begin{equation}
  \begin{split}
    \mathbf{z}(\boldsymbol{\omega})
    &= \operatorname*{arg\,min}_{\mathbf{z} \in \mathbb{R}^{p}}
      \ \sum_{j=1}^{p} \omega_j\, (x_j - z_j)^2 + \lambda \lVert \mathbf{D} \mathbf{z} \rVert_2^{2} \\
    &= \bigl( \operatorname{diag}(\boldsymbol{\omega}) + \lambda \mathbf{D}^{\top} \mathbf{D} \bigr)^{-1} \operatorname{diag}(\boldsymbol{\omega})\, \mathbf{x},
  \end{split}
  \label{eq:appendix_baseline_solve}
\end{equation}
with $\lambda > 0$ trading data fidelity against baseline smoothness.

\subsubsection{Asymmetric least squares (\texorpdfstring{\acrshort{asls}}{AsLS})}
\glsunset{asls}

Channels above the curve, mostly peaks, get a small weight $\alpha$ and channels below it the weight $1 - \alpha$, so the curve sinks beneath the peaks.
The Eilers--Boelens estimator\citep{eilers_baseline_2005} alternates \cref{eq:appendix_baseline_solve} with the asymmetric update
\begin{equation}
  \omega_j \leftarrow
  \begin{cases}
    \alpha, & x_j > z_j, \\
    1 - \alpha, & x_j \le z_j,
  \end{cases}
  \label{eq:appendix_asls}
\end{equation}
for a fixed number of iterations, with asymmetry parameter $\alpha$.

\methoddefaults{smoothness $\lambda = 10^{5}$, asymmetry $\alpha = 0.01$, 10 iterations}

\subsubsection{\texorpdfstring{\acrshort{airpls}}{airPLS}}
\label{sec:appendix_airpls}

The \gls{airpls} step\citep{zhang_baseline_2010} keeps \cref{eq:appendix_baseline_solve} but, at iteration $t$, sets the weight of every channel on or above the current baseline to zero and reweights the rest by how far below it they lie:
\begin{equation}
  \omega_j^{(t)} =
  \begin{cases}
    0, & x_j \ge z_j, \\[2pt]
    \exp\!\bigl( t\, (x_j - z_j) \big/ \lVert (\mathbf{x} - \mathbf{z})_{-} \rVert_1 \bigr), & x_j < z_j,
  \end{cases}
  \label{eq:appendix_airpls}
\end{equation}
where $(\mathbf{x} - \mathbf{z})_{-}$ collects the negative residuals.
Iteration stops when $\lVert (\mathbf{x} - \mathbf{z})_{-} \rVert_1$ falls below a fraction $\mathrm{tol}$ of $\lVert \mathbf{x} \rVert_1$ or after a maximum number of iterations.

\Cref{eq:appendix_airpls} is Eq.~9 of \citet{zhang_baseline_2010} as printed, which is what the software used here implements; since $x_j - z_j < 0$ wherever the weight is nonzero, its exponent is negative, so the weights lie below one and shrink with the distance below the baseline.
The authors' reference implementation instead uses $\lvert x_j - z_j \rvert$ in the exponent, so that weights are at least one and grow with the distance below the baseline, and also reweights the two end channels.

\methoddefaults{smoothness $\lambda = 10^{5}$, tolerance $\mathrm{tol} = 10^{-3}$, at most 15 iterations}

\subsubsection{\texorpdfstring{\acrshort{arpls}}{arPLS}}

The \gls{arpls} step\citep{baek_baseline_2015} replaces the hard cut with a logistic weight applied to every channel:
\begin{equation}
  \omega_j \leftarrow \Bigl( 1 + \exp\!\bigl( 2\, (e_j - (-\mu_{-} + 2 \sigma_{-})) / \sigma_{-} \bigr) \Bigr)^{-1},
  \qquad e_j = x_j - z_j,
  \label{eq:appendix_arpls}
\end{equation}
with $\mu_{-}$ and $\sigma_{-}$ the mean and standard deviation of the negative residuals, for a fixed number of iterations.

\methoddefaults{smoothness $\lambda = 10^{5}$, at most 15 iterations}

\subsubsection{Rubberband}

The rubberband step\citep{beleites_hyperspec} is non-iterative and hyperparameter-free.
Its name describes the baseline: a rubber band stretched beneath the spectrum and pulled up against it touches the spectrum only at a few channels, at both ends and at low points between the peaks, and runs straight in between.
These channels form the vertex set $\mathcal{H}$ of the lower convex hull of the points $\{ (\nu_j, x_j) \}_{j=1}^{p}$: channel $h$ belongs to $\mathcal{H}$ when some straight line through $(\nu_h, x_h)$ has every other point above it.
The baseline is the band, the piecewise-linear interpolant through these vertices; it never lies above the spectrum, so the corrected spectrum is non-negative and zero at the vertices:
\begin{equation}
  z_j = \operatorname{interp}\bigl( \nu_j;\ \{ \nu_h \}_{h \in \mathcal{H}},\ \{ x_h \}_{h \in \mathcal{H}} \bigr),
  \qquad
  T_{\mathrm{RB}}(\mathbf{x}) = \mathbf{x} - \mathbf{z}.
  \label{eq:appendix_rubberband}
\end{equation}

\subsection{Smoothing and derivative methods}

\subsubsection{Savitzky--Golay smoothing}

The \gls{sg} filter\citep{savitzky_smoothing_1964} replaces each intensity with the value at that point of a degree-$o$ polynomial fitted by least squares to $w$ surrounding channels.
This is a fixed linear map:
\begin{equation}
  T_{\mathrm{SG}}(\mathbf{x}) = \mathbf{G}_{w,o}\, \mathbf{x}.
  \label{eq:appendix_sg}
\end{equation}
The filter is low-pass: it keeps the parts of a spectrum that change slowly from channel to channel and damps those that change from one channel to the next.
It therefore lowers noise, which is largely independent between channels, and leaves peaks that span many more than $w$ channels nearly unchanged, while it flattens and broadens peaks only a few channels wide.

\methoddefaults{window $w = 9$, polynomial order $o = 3$}

\subsubsection{Wavelet denoising}

A discrete wavelet transform splits the spectrum into a coarse approximation and, at each halving of the resolution, the detail that the halving loses, each coefficient tied to a position along the spectrum.
Peaks concentrate in a few large detail coefficients and noise spreads over many small ones, so shrinking every detail coefficient toward zero by a common threshold removes mostly noise and keeps the peaks.
The wavelet denoising step\citep{donoho_ideal_1994} decomposes $\mathbf{x}$ with this transform, soft-thresholds the detail coefficients and reconstructs the spectrum:
\begin{equation}
  T_{\mathrm{WT}}(\mathbf{x}) = \boldsymbol{\Psi}^{-1} \bigl( \mathbf{h},\ S_{\eta}(\mathbf{d}_1),\ \dots,\ S_{\eta}(\mathbf{d}_L) \bigr),
  \qquad
  S_{\eta}(u) = \operatorname{sign}(u) \max(\lvert u \rvert - \eta,\ 0),
  \label{eq:appendix_wavelet}
\end{equation}
where $\boldsymbol{\Psi}$ is the transform with $L$ decomposition levels (capped at the largest level the spectrum length allows) and symmetric boundary extension, and $\boldsymbol{\Psi}^{-1}$ is its inverse.
The transform maps $\mathbf{x}$ to the approximation coefficients $\mathbf{h}$ of level $L$ and the detail coefficients $\mathbf{d}_1, \dots, \mathbf{d}_L$ from the finest to the coarsest level.
The operator $S_{\eta}$ acts elementwise on the detail coefficients only, and the universal threshold is $\eta = \hat{\sigma} \sqrt{2 \ln p}$ with $\hat{\sigma}$ the median-absolute-deviation noise estimate from the finest detail band.

\methoddefaults{wavelet sym7, $L = 4$ levels}

\subsubsection{Savitzky--Golay derivatives}

A derivative responds to how fast the intensity changes, not to its level, so slowly varying backgrounds shrink and narrow peaks stand out; taking it from the local polynomial fit, not from differences of neighboring channels, keeps the noise from being amplified.
The derivative step takes the analytic $d$-th derivative of the same local polynomial fit:
\begin{equation}
  T_{\mathrm{D}}^{(d)}(\mathbf{x}) = \mathbf{G}_{w,o}^{(d)}\, \mathbf{x},
  \qquad d \in \{ 1, 2 \}.
  \label{eq:appendix_sg_deriv}
\end{equation}
A degree-$(d-1)$ polynomial baseline lies in the null space of $\mathbf{G}_{w,o}^{(d)}$, so first derivatives remove per-spectrum constant offsets and second derivatives also remove linear tilts.

\methoddefaults{$(w, o) = (11, 2)$ for the first and $(15, 2)$ for the second derivative}

\subsection{Scatter and scaling corrections}

\subsubsection{Standard normal variate}

Scattering and changes in focus or laser power shift and scale whole spectra; \gls{snv} removes both by giving every spectrum mean zero and standard deviation one.
The \gls{snv} step\citep{barnes_standard_1989} standardizes each spectrum by its own channel-wise mean and standard deviation:
\begin{equation}
  T_{\mathrm{SNV}}(\mathbf{x}) = \frac{\mathbf{x} - \mu_{\mathbf{x}} \mathbf{1}_p}{\sigma_{\mathbf{x}}},
  \label{eq:appendix_snv}
\end{equation}
where $\mu_{\mathbf{x}} = \frac{1}{p} \sum_j x_j$ and $\sigma_{\mathbf{x}} = \sqrt{\frac{1}{p}\sum_j (x_j - \mu_{\mathbf{x}})^2}$ are the mean and standard deviation of one spectrum over its channels.
\Gls{snv} is exactly invariant to any per-spectrum affine rescaling $\mathbf{x} \mapsto a\mathbf{x} + b\mathbf{1}_p$ with $a > 0$, the affine-equivalence condition under which spectral foundation models have been argued to be preprocessing-invariant.\citep{wei2026attributing}
For the same reason a per-spectrum affine correction directly before \gls{snv} has no effect: \gls{msc} followed by \gls{snv}, as in the \texttt{all} recipe, equals \gls{snv} alone for every spectrum with a positive \gls{msc} slope $a$ (\cref{eq:appendix_msc}).

\subsubsection{Multiplicative and extended multiplicative scatter correction}

\Gls{msc} treats each spectrum as the mean spectrum, shifted and scaled by its own scatter, estimates that shift and scale by regression on the mean spectrum and undoes them; \gls{emsc} adds a smooth polynomial to the same regression and so also removes a baseline.
The \gls{msc} step\citep{geladi_linearization_1985} fits each spectrum by ordinary least squares to a reference $\mathbf{r}$ (the training column-mean of the step's input), $\mathbf{x} \approx b\, \mathbf{1}_p + a\, \mathbf{r}$, and removes the fitted affine transform; here the per-spectrum slope $a$ and intercept $b$ minimize $\lVert \mathbf{x} - a \mathbf{r} - b \mathbf{1}_p \rVert_2^2$.
\Gls{emsc}\citep{martens_extended_1991,afseth_extended_2012} augments the fit with a polynomial in $\boldsymbol{\nu}$, $\mathbf{x} \approx c_0\, \mathbf{1}_p + c_1\, \mathbf{r} + \sum_{l=1}^{Q} c_{l+1}\, \boldsymbol{\nu}^{l}$, with coefficients $c_0, \dots, c_{Q+1}$ fitted per spectrum by least squares, $c_1$ the coefficient of the reference, and $\boldsymbol{\nu}^{l}$ the elementwise $l$-th power of $\boldsymbol{\nu}$.
The two corrections are
\begin{align}
  T_{\mathrm{MSC}}(\mathbf{x}) &= \frac{\mathbf{x} - b\, \mathbf{1}_p}{a},
  \label{eq:appendix_msc} \\[4pt]
  T_{\mathrm{EMSC}}(\mathbf{x}) &= \frac{\mathbf{x} - c_0\, \mathbf{1}_p - \sum_{l=1}^{Q} c_{l+1}\, \boldsymbol{\nu}^{l}}{c_1}.
  \label{eq:appendix_emsc}
\end{align}

\methoddefaults{polynomial order $Q = 4$}

\subsubsection{Standard scaling}

Standard scaling works on the channels, not the spectra: it gives every channel mean zero and unit variance over the training spectra, so weak and strong bands enter with equal weight.
The standard scaling step centers and scales each channel using the training-set column mean $\boldsymbol{\mu}$ and standard deviation $\boldsymbol{\sigma}$:
\begin{equation}
  T_{\mathrm{SS}}(\mathbf{x}) = (\mathbf{x} - \boldsymbol{\mu}) \oslash \boldsymbol{\sigma}.
  \label{eq:appendix_stdscale}
\end{equation}
Its expected effect on each model family is set out in \cref{sec:tf_predictions} of the main article.

\subsection{Pooling and decimation}
\label{sec:appendix_pooling}

Both steps shorten the spectrum from $p$ to $\lfloor p/q \rfloor$ channels, with window and stride $q$; channels that do not fill a last window are dropped.
Average pooling replaces each window with its mean, and decimation keeps the window's first channel:
\begin{equation}
  T_{\mathrm{AP}}(\mathbf{x})_m = \frac{1}{q} \sum_{j=(m-1)q+1}^{mq} x_j,
  \qquad
  T_{\mathrm{DEC}}(\mathbf{x})_m = x_{(m-1)q+1},
  \qquad
  m = 1, \dots, \lfloor p/q \rfloor.
  \label{eq:appendix_pool}
\end{equation}
Both are fixed linear maps with no fitted state.
Average pooling divides the standard deviation of noise that is independent between channels by $\sqrt{q}$ and merges features that lie within one window; decimation keeps the noise of single channels, and a band narrower than $q$ channels can fall between two kept channels.

\methoddefaults{window and stride $q = 5$ for both}

\subsection{Cosmic-ray removal and representation-replacing steps}

\subsubsection{Cosmic-ray removal}

Cosmic rays hitting the detector cause spikes one or two channels wide, far sharper than any Raman band; the despiker finds them as outliers among the differences between neighboring channels and replaces them with their neighbors.
The Whitaker--Hayes despiker\citep{whitaker_simple_2018} flags channel $j$ when the modified $z$-score of the first difference $\Delta_j$ exceeds a threshold $\tau$:
\begin{equation}
  \zeta_j = \frac{0.6745\, \lvert \Delta_j - \operatorname{median}(\boldsymbol{\Delta}) \rvert}{\operatorname{MAD}(\boldsymbol{\Delta})},
  \qquad
  \mathcal{S} = \{ j : \zeta_j > \tau \},
  \label{eq:appendix_crr}
\end{equation}
where $\boldsymbol{\Delta}$ holds the first differences of the spectrum, $\Delta_j = x_{j+1} - x_j$, and $\operatorname{MAD}$ is the median absolute deviation from the median.
The flags are computed once; the despiker then replaces each flagged intensity by the mean of its non-flagged neighbors within $\pm m$ channels and unflags it, repeating the pass until no flag is left or a pass changes nothing.

\methoddefaults{threshold $\tau = 6$, neighbor half-width $m = 3$}

\subsubsection{Global compositional unmixing (\texorpdfstring{\acrshort{gcu}}{GCU})}
\glsunset{gcu}

\Gls{gcu} treats each spectrum as a non-negative mixture of a few component spectra, learns these components from the training spectra and describes every spectrum by how much of each it contains.
The \gls{gcu} step of RamanPFN,\citep{pan2026ramanpfn} reimplemented here as a stand-alone step, replaces the spectrum with non-negative factorization coordinates.
A single global shift maps spectra to the non-negative orthant: $\mathbf{x}^{+}$ is $\mathbf{x}$ minus the global minimum of the training matrix, clipped at zero, and $\mathbf{X}_{\mathrm{train}}^{+}$ stacks the shifted training spectra.
A \gls{nmf} of rank $\rho_{\mathrm{eff}} = \min(\rho, N, p_{i-1})$, the requested rank $\rho$ capped by the number $N$ of rows of $\mathbf{X}_{\mathrm{train}}^{+}$ and the number of input channels, is fitted on $\mathbf{X}_{\mathrm{train}}^{+}$:
\begin{equation}
  (\mathbf{B}, \mathbf{H})
  = \operatorname*{arg\,min}_{\mathbf{B} \ge 0,\ \mathbf{H} \ge 0}
    \bigl\lVert \mathbf{X}_{\mathrm{train}}^{+} - \mathbf{B} \mathbf{H} \bigr\rVert_F^{2},
  \qquad
  \mathbf{B} \in \mathbb{R}_{\ge 0}^{N \times \rho_{\mathrm{eff}}},\ \ \mathbf{H} \in \mathbb{R}_{\ge 0}^{\rho_{\mathrm{eff}} \times p_{i-1}}.
  \label{eq:appendix_gcu_fit}
\end{equation}
At transform time the endmember matrix $\mathbf{H}$ is frozen and each spectrum is projected onto it:
\begin{equation}
  T_{\mathrm{GCU}}(\mathbf{x})
  = \operatorname*{arg\,min}_{\mathbf{a} \in \mathbb{R}_{\ge 0}^{\rho_{\mathrm{eff}}}} \bigl\lVert \mathbf{x}^{+} - \mathbf{H}^{\top} \mathbf{a} \bigr\rVert_2^{2},
  \label{eq:appendix_gcu_transform}
\end{equation}
mapping $\mathbb{R}^{p} \to \mathbb{R}^{\rho_{\mathrm{eff}}}$.

\methoddefaults{requested rank $\rho = 16$}

\subsubsection{Local vibrational subspace encoding (\texorpdfstring{\acrshort{lvse}}{LVSE})}
\glsunset{lvse}

\Gls{lvse} cuts the spectrum into contiguous regions and describes each by its few main patterns of variation across the training spectra, so local band information survives in a short vector.
The \gls{lvse} step of RamanPFN,\citep{pan2026ramanpfn} reimplemented here as a stand-alone step, partitions the channels into $R$ contiguous regions of nearly equal width, indexed by $s \in \{1, \dots, R\}$, and for each region standardizes with the training-set per-channel statistics, takes the singular value decomposition, and keeps the top $k_s$ right singular vectors as the columns of $\mathbf{V}_s \in \mathbb{R}^{|\mathcal{R}_s| \times k_s}$:
\begin{equation}
  \mathbf{u}_s = \mathbf{V}_s^{\top} \bigl( (\mathbf{x}_{\mathcal{R}_s} - \boldsymbol{\mu}_s) \oslash \boldsymbol{\sigma}_s \bigr) \in \mathbb{R}^{k_s},
  \qquad
  T_{\mathrm{LVSE}}(\mathbf{x}) = [\, \mathbf{u}_1;\ \dots;\ \mathbf{u}_R \,] \in \mathbb{R}^{\sum_{s=1}^{R} k_s},
  \label{eq:appendix_lvse}
\end{equation}
where $\mathbf{x}_{\mathcal{R}_s}$ is the sub-vector of $\mathbf{x}$ on the channels $\mathcal{R}_s$ of region $s$, $\boldsymbol{\mu}_s$ and $\boldsymbol{\sigma}_s$ are the training-set per-channel mean and standard deviation on those channels, and $k_s = \min(\kappa, |\mathcal{R}_s|, N)$, with grid defaults $R = 16$, $\kappa = 4$ (so $\sum_s k_s = 64$ absent clipping).

\methoddefaults{$R = 16$ regions, per-region rank $\kappa = 4$}

\subsection{Combined recipes and augmentation}

\subsubsection{Preprocessing ensemble}

The ensemble recipe runs four independent preprocessing blocks on the same input and concatenates their outputs:
\begin{equation}
  \begin{split}
    T_{\mathrm{ens}}(\mathbf{x}) = \bigl[\,
      &T_{\mathrm{SNV}}(\mathbf{x});\ \ T_{\mathrm{EMSC}}(\mathbf{x});\ \\
      &(T_{\mathrm{SNV}} \circ T_{\mathrm{airPLS}})(\mathbf{x});\ \ \mathbf{x} \,\bigr] \in \mathbb{R}^{4p},
  \end{split}
  \label{eq:appendix_ensemble}
\end{equation}
where the fourth block is the raw spectrum.
The downstream model then sees all four views at once, through its weights or its splits, so the supervised fit can weight the views by the signal they carry instead of committing to one recipe in advance.

\subsubsection{Combined \texorpdfstring{\acrshort{gcu}}{GCU} and \texorpdfstring{\acrshort{lvse}}{LVSE}}

The \texttt{gcu\_lvse} recipe runs both representation-replacing steps on the same input and concatenates:
\begin{equation}
  T_{\mathrm{gcu\,lvse}}(\mathbf{x})
  = \bigl[\, T_{\mathrm{GCU}}(\mathbf{x});\ \ T_{\mathrm{LVSE}}(\mathbf{x}) \,\bigr]
  \in \mathbb{R}^{\rho_{\mathrm{eff}} + \sum_{s} k_s},
  \label{eq:appendix_gcu_lvse}
\end{equation}
which at the defaults gives a map $\mathbb{R}^{p} \to \mathbb{R}^{80}$.

\subsubsection{Augmentation}

Augmentation is a training-only stochastic expansion used only for the deep networks.
Like the recipe, it is applied only to the two training parts of each of the three models, never to the validation part.
The recipe's fitted quantities (reference spectra, scaling statistics, \gls{nmf} and singular-vector bases) are estimated on the unaugmented raw spectra, the noisy copies are then drawn from those raw spectra, and the fitted recipe is applied to originals and copies alike.
When active, it appends $n_{\mathrm{aug}}$ noisy copies of every training spectrum to the originals:
\begin{equation}
  \tilde{\mathbf{x}} = \mathbf{x} + \boldsymbol{\varepsilon},
  \qquad
  \boldsymbol{\varepsilon} \sim \mathcal{N}(\mathbf{0},\ \sigma_{\varepsilon}^{2} \mathbf{I}_p),
  \qquad
  \sigma_{\varepsilon} = \gamma \cdot \operatorname{sd}(\mathbf{X}),
  \label{eq:appendix_augment}
\end{equation}
where $\operatorname{sd}(\mathbf{X})$ is the scalar standard deviation over all entries of the raw training matrix.
Settings for the deep networks: $\gamma = 0.01$ and $n_{\mathrm{aug}} = 19$ (20 times the training rows).
Augmentation is applied only when the two training parts hold at most 2000 spectra, which is the case for 33 of the \numStudyOneDatasets{} benchmark datasets, and skipped above that.

\methoddefaults{noise scale $\gamma = 0.01$, $n_{\mathrm{aug}} = 19$ copies}

\subsection{Composition of the \numRecipes{} recipes}

\Cref{tab:appendix_recipes} lists each recipe as a composition of the primitives above.

\begin{table}[tbp]
\centering
\small
\setlength{\tabcolsep}{5pt}
  \caption{\textbf{Every recipe is a composition of a few operators.}
    The \numRecipes{} recipes of the benchmark are composed of the operators of \crefrange{eq:appendix_baseline_solve}{eq:appendix_augment}; the rightmost step is applied first, and a bracket concatenates blocks computed from the same input.
    $T_{\mathrm{SG}}$: \acrshort{sg} smoothing; $T_{\mathrm{D}}^{(d)}$: \acrshort{sg} $d$-th derivative; $T_{\mathrm{AsLS}}, T_{\mathrm{airPLS}}, T_{\mathrm{arPLS}}, T_{\mathrm{RB}}$: baseline corrections; $T_{\mathrm{WT}}$: wavelet denoising; $T_{\mathrm{SNV}}$: per-spectrum normalization; $T_{\mathrm{MSC}}, T_{\mathrm{EMSC}}$: scatter corrections; $T_{\mathrm{SS}}$: standard scaling; $T_{\mathrm{AP}}, T_{\mathrm{DEC}}$: average pooling and decimation; $T_{\mathrm{CRR}}$: cosmic-ray removal; $T_{\mathrm{GCU}}, T_{\mathrm{LVSE}}$: representation-replacing steps.
    Output dimension at default parameters; \acrshort{gcu} keeps at most as many components as the model has training spectra.}
  \label{tab:appendix_recipes}
\begin{tabular}{@{}lll@{}}
    \toprule
    Recipe & Composition $T$ & Output dim. \\
    \midrule
    \texttt{none}                  & $\mathrm{id}$ & $p$ \\
    \addlinespace
    \multicolumn{3}{@{}l}{\emph{Single steps}} \\
    \texttt{sg}                    & $T_{\mathrm{SG}}$ & $p$ \\
    \texttt{bc}                    & $T_{\mathrm{AsLS}}$ & $p$ \\
    \texttt{snv}                   & $T_{\mathrm{SNV}}$ & $p$ \\
    \texttt{msc}                   & $T_{\mathrm{MSC}}$ & $p$ \\
    \texttt{emsc}                  & $T_{\mathrm{EMSC}}$ & $p$ \\
    \texttt{stdscale}              & $T_{\mathrm{SS}}$ & $p$ \\
    \addlinespace
    \multicolumn{3}{@{}l}{\emph{Baseline correction with other steps}} \\
    \texttt{bc\_sg}                & $T_{\mathrm{AsLS}} \circ T_{\mathrm{SG}}$ & $p$ \\
    \texttt{bc\_snv}               & $T_{\mathrm{SNV}} \circ T_{\mathrm{AsLS}}$ & $p$ \\
    \texttt{bc\_sg\_snv}           & $T_{\mathrm{SNV}} \circ T_{\mathrm{AsLS}} \circ T_{\mathrm{SG}}$ & $p$ \\
    \texttt{bc\_sg\_msc}           & $T_{\mathrm{MSC}} \circ T_{\mathrm{AsLS}} \circ T_{\mathrm{SG}}$ & $p$ \\
    \texttt{airpls\_snv}           & $T_{\mathrm{SNV}} \circ T_{\mathrm{airPLS}}$ & $p$ \\
    \texttt{arpls\_snv}            & $T_{\mathrm{SNV}} \circ T_{\mathrm{arPLS}}$ & $p$ \\
    \texttt{sg\_rubberband\_snv}   & $T_{\mathrm{SNV}} \circ T_{\mathrm{RB}} \circ T_{\mathrm{SG}}$ & $p$ \\
    \texttt{wavelet\_bc\_snv}      & $T_{\mathrm{SNV}} \circ T_{\mathrm{AsLS}} \circ T_{\mathrm{WT}}$ & $p$ \\
    \addlinespace
    \multicolumn{3}{@{}l}{\emph{Other steps followed by \acrshort{snv}}} \\
    \texttt{crr\_snv}              & $T_{\mathrm{SNV}} \circ T_{\mathrm{CRR}}$ & $p$ \\
    \texttt{sg\_d1\_snv}           & $T_{\mathrm{SNV}} \circ T_{\mathrm{D}}^{(1)}$ & $p$ \\
    \texttt{sg\_d2\_snv}           & $T_{\mathrm{SNV}} \circ T_{\mathrm{D}}^{(2)}$ & $p$ \\
    \addlinespace
    \multicolumn{3}{@{}l}{\emph{Pooling}} \\
    \texttt{avgpool}               & $T_{\mathrm{AP}}$ & $\lfloor p/5 \rfloor$ \\
    \texttt{bc\_snv\_avgpool}      & $T_{\mathrm{AP}} \circ T_{\mathrm{SNV}} \circ T_{\mathrm{AsLS}}$ & $\lfloor p/5 \rfloor$ \\
    \texttt{decimate}              & $T_{\mathrm{DEC}}$ & $\lfloor p/5 \rfloor$ \\
    \addlinespace
    \multicolumn{3}{@{}l}{\emph{Full pipeline}} \\
    \texttt{all}                   & $T_{\mathrm{SS}} \circ T_{\mathrm{SNV}} \circ T_{\mathrm{MSC}} \circ T_{\mathrm{AsLS}} \circ T_{\mathrm{SG}} \circ T_{\mathrm{CRR}}$ & $p$ \\
    \addlinespace
    \multicolumn{3}{@{}l}{\emph{Learned representations}} \\
    \texttt{gcu}                   & $T_{\mathrm{GCU}}$ & 16 \\
    \texttt{lvse}                  & $T_{\mathrm{LVSE}}$ & 64 \\
    \addlinespace
    \multicolumn{3}{@{}l}{\emph{Concatenated recipes}} \\
    \texttt{gcu\_lvse}             & $[\, T_{\mathrm{GCU}};\ T_{\mathrm{LVSE}} \,]$ & 80 \\
    \texttt{prep\_ensemble}        & $[\, T_{\mathrm{SNV}};\ T_{\mathrm{EMSC}};\ T_{\mathrm{SNV}} \circ T_{\mathrm{airPLS}};\ \mathrm{id} \,]$ & $4p$ \\
    \bottomrule
\end{tabular}
\end{table}

\section{Additional results of the benchmark}
\label{sec:appendix_native_results}

This section collects the benchmark's results that the main article summarizes: how well the targets are predicted at all, the summaries with dataset families as the unit, the gains of recipe selection for every model, the chemometric models against the \glspl{tfm} with their computing times, and the choice of a recipe from dataset descriptors.

\subsection{Absolute performance}
\label{sec:appendix_absolute}

The main article reports changes against \texttt{none}; \cref{tab:absolute} shows that they are measured on accurate models.
In regression the best model without preprocessing stays below $Q^2 = 0.5$ only on Microgel Size and two datasets of 14 and 35 spectra (Microgel Synthesis Flow vs.\ Batch and AIT Blood Glucose).
Even on the five datasets at $Q^2 \geq 0.99$ the oracle lowers \gls{rmse} by 30 to 58\%, so a target predicted almost perfectly still leaves room for preprocessing.

\begin{table*}[tbp]
\centering
\footnotesize
\caption{\textbf{Most targets are predicted well; the relative effects of the main article are measured on accurate models.}
$Q^2$: cross-validated $R^2$ over the out-of-fold predictions of the three outer folds; \texttt{none}: the best model without preprocessing; $\Delta$\acrshort{rmse}, oracle: median change in \acrshort{rmse} over the dataset's (model, target) pairs from the model without preprocessing to the model with its best recipe on the test folds (the oracle of the main article), the largest gain preprocessing can give; $\Delta$\acrshort{ba}, oracle: the same in percentage points of \acrshort{ba}, over the target's models; chance: $1/K$ for $K$ classes.}
\label{tab:absolute}
\setlength{\tabcolsep}{4pt}
\begin{minipage}[t]{0.52\linewidth}\centering
\begin{tabular}[t]{@{}lrrr@{}}
\toprule
\multicolumn{4}{@{}l}{\textit{Regression, medians per dataset}} \\
Dataset & Targets & $Q^2$ & $\Delta$\acrshort{rmse} (\%) \\
 & & \texttt{none} & oracle \\
\midrule
Succinic Concentration & 2 & $1.00$ & $-35$ \\
Sugar Mixtures (High SNR) & 4 & $1.00$ & $-35$ \\
Citric Concentration & 1 & $0.99$ & $-58$ \\
Itaconic Concentration & 2 & $0.99$ & $-47$ \\
\textit{R.~eutropha} Copolymer Fermentations & 6 & $0.99$ & $-30$ \\
Acetic Concentration & 2 & $0.98$ & $-71$ \\
\textit{S.~thermophilus} Fermentations Kaiser & 1 & $0.98$ & $-21$ \\
Sugar Mixtures (Low SNR) & 4 & $0.97$ & $-27$ \\
Bioprocess Monitoring & 8 & $0.97$ & $-24$ \\
Levulinic Concentration & 2 & $0.96$ & $-52$ \\
Gasoline Properties (Benchtop) & 12 & $0.94$ & $-17$ \\
Bioprocess Analytes \textit{E.~coli} Metabolites & 2 & $0.93$ & $-17$ \\
Bioprocess Analytes Metrohm & 3 & $0.93$ & $-49$ \\
Bioprocess Analytes Kaiser & 3 & $0.92$ & $-28$ \\
Adenine (Colloidal Gold) & 1 & $0.92$ & $-44$ \\
Microgel Synthesis in Flow & 1 & $0.92$ & $-24$ \\
Formic Concentration & 3 & $0.92$ & $-41$ \\
Bioprocess Analytes Anton 532 & 3 & $0.91$ & $-22$ \\
Bioprocess Analytes Timegate & 3 & $0.91$ & $-54$ \\
\textit{E.~coli} Metabolites Dig4Bio & 3 & $0.91$ & $-21$ \\
Bioprocess Analytes Mettler Toledo & 3 & $0.89$ & $-36$ \\
Bioprocess Analytes Anton 785 & 3 & $0.89$ & $-35$ \\
Bioprocess Analytes Tec5 & 3 & $0.86$ & $-38$ \\
Yeast Fermentation & 4 & $0.85$ & $-9$ \\
Gasoline Properties (Handheld) & 12 & $0.84$ & $-16$ \\
Adenine (Colloidal Silver) & 1 & $0.84$ & $-25$ \\
Bioprocess Analytes Tornado & 3 & $0.82$ & $-58$ \\
Bio-Catalysis Monitoring of AXP & 4 & $0.80$ & $-27$ \\
Adenine (Solid Silver) & 1 & $0.77$ & $-15$ \\
\textit{E.~coli} Fermentation & 2 & $0.71$ & $-25$ \\
Adenine (Solid Gold) & 1 & $0.62$ & $-16$ \\
AIT Blood Glucose (SERS) & 1 & $0.26$ & $-27$ \\
Microgel Size & 1 & $0.21$ & $-8$ \\
Microgel Synthesis Flow vs. Batch & 1 & $0.21$ & $-33$ \\
\bottomrule
\end{tabular}
\end{minipage}\hfill
\begin{minipage}[t]{0.46\linewidth}\centering
\begin{tabular}[t]{@{}lrrr@{}}
\toprule
\multicolumn{4}{@{}l}{\textit{Classification, per target}} \\
Dataset & \multicolumn{2}{c}{\acrshort{ba}} & $\Delta$\acrshort{ba} (pp) \\
 & chance & \texttt{none} & oracle \\
\midrule
CSPP Serum Metabolites & $0.33$ & $0.99$ & $+3.3$ \\
ML Raman Open Dataset (MLROD) & $0.06$ & $0.99$ & $+1.5$ \\
Chlorinated Sample Identification & $0.50$ & $0.98$ & $+2.3$ \\
RRUFF Minerals & $0.01$ & $0.96$ & $+17.6$ \\
Mutant Wheat & $0.25$ & $0.93$ & $+1.3$ \\
Locust Phase State (Hemolymph) & $0.50$ & $0.92$ & $+3.6$ \\
Stroke SERS Serum & $0.50$ & $0.91$ & $+3.2$ \\
Saliva Alzheimer & $0.50$ & $0.88$ & $+14.3$ \\
Saliva Parkinson & $0.50$ & $0.83$ & $+6.8$ \\
Saliva COVID-19 & $0.33$ & $0.77$ & $+6.2$ \\
Prostate Cancer SERS Serum & $0.33$ & $0.69$ & $+1.5$ \\
Synthetic Organic Pigments & $0.20$ & $0.59$ & $+16.1$ \\
\bottomrule
\end{tabular}
\end{minipage}
\end{table*}

\subsection{Dataset families as the unit}
\label{sec:appendix_family_unit}

Datasets of one family (column Family in \cref{tab:datasets}) share samples or a measurement campaign, so they are not independent either.
\Cref{tab:family_sensitivity} repeats the main summaries with families as the unit: every family weighted equally and a bootstrap over the 14 regression and 11 classification families.
In regression this cuts the gains of the global and family recipes by more than half and widens the intervals, but none of the summaries that is significant over datasets loses significance, and per-task \gls{cv} still gains most.
In classification, where most families hold a single dataset, the result barely changes.

\begin{table}[tbp]
\centering
\footnotesize
\caption{\textbf{With dataset families as the unit the regression gains of the recipes chosen in advance shrink and the intervals widen; per-task \acrshort{cv} still gains most of the three rules.}
Change against \texttt{none}. Datasets: median over (model, target) pairs with the 95\% interval of a bootstrap over datasets, as in the main article; families: median with every dataset family weighted equally and the 95\% interval of a bootstrap over families (14 regression and 11 classification families). Gray: interval includes zero.}
\label{tab:family_sensitivity}
\setlength{\tabcolsep}{4pt}
\begin{tabular}{@{}lrlrl@{}}
\toprule
 & \multicolumn{2}{c}{Datasets} & \multicolumn{2}{c}{Families} \\
\cmidrule(lr){2-3}\cmidrule(l){4-5}
Rule & Median & 95\% interval & Median & 95\% interval \\
\midrule
\multicolumn{5}{@{}l}{\emph{Regression: \acrshort{rmse} (\%) $\downarrow$}} \\[0.1em]
Global recipe & $-10.8$ & $[-15.8,\,-6.4]$ & $-4.5$ & $[-10.2,\,-0.1]$ \\
Family recipe & $-11.3$ & $[-16.1,\,-8.3]$ & $-4.1$ & $[-9.8,\,-0.4]$ \\
Per-task \acrshort{cv} & $-16.9$ & $[-22.8,\,-12.8]$ & $-9.5$ & $[-17.4,\,-5.9]$ \\
Oracle & $-25.8$ & $[-32.7,\,-21.3]$ & $-21.4$ & $[-27.7,\,-15.8]$ \\
\addlinespace
\multicolumn{5}{@{}l}{\emph{Classification: \acrshort{ba} (pp) $\uparrow$}} \\[0.1em]
Global recipe & $+1.6$ & $[+0.4,\,+5.0]$ & $+1.3$ & $[+0.3,\,+5.0]$ \\
Family recipe & \textcolor{gray}{$+0.6$} & \textcolor{gray}{$[-0.0,\,+1.9]$} & \textcolor{gray}{$+0.6$} & \textcolor{gray}{$[-0.1,\,+1.8]$} \\
Per-task \acrshort{cv} & $+1.8$ & $[+1.1,\,+5.9]$ & $+1.7$ & $[+1.0,\,+4.0]$ \\
Oracle & $+3.6$ & $[+2.2,\,+7.0]$ & $+3.2$ & $[+2.1,\,+7.9]$ \\
\bottomrule
\end{tabular}
\end{table}

\subsection{Results for each model}
\label{sec:appendix_per_model}

Over the models, the gain under per-task \gls{cv} rises with the distance to the best configuration without preprocessing (\cref{fig:model_gap} of the main article): the Spearman correlation between the two is 0.91 in regression (14 models) and 0.92 in classification (15 models).
Chosen on a random half of the dataset families, the model's best recipe lowers the median error on the other half for 13 of the 14 regression models, significantly for nine of them (column Held-out of \cref{tab:oracle_vs_used}); the tree ensembles, \gls{knn} and the \gls{svm} gain most there, as they do on all targets.
For ridge, \gls{pls} and \gls{pcr} the gain is not significant.
In classification it is significant for \gls{rf}, \gls{gbm}, ridge and the \gls{svm}.

\begin{figure*}[tbp]
  \centering
  \includegraphics[width=\linewidth,height=0.4\textheight,keepaspectratio]{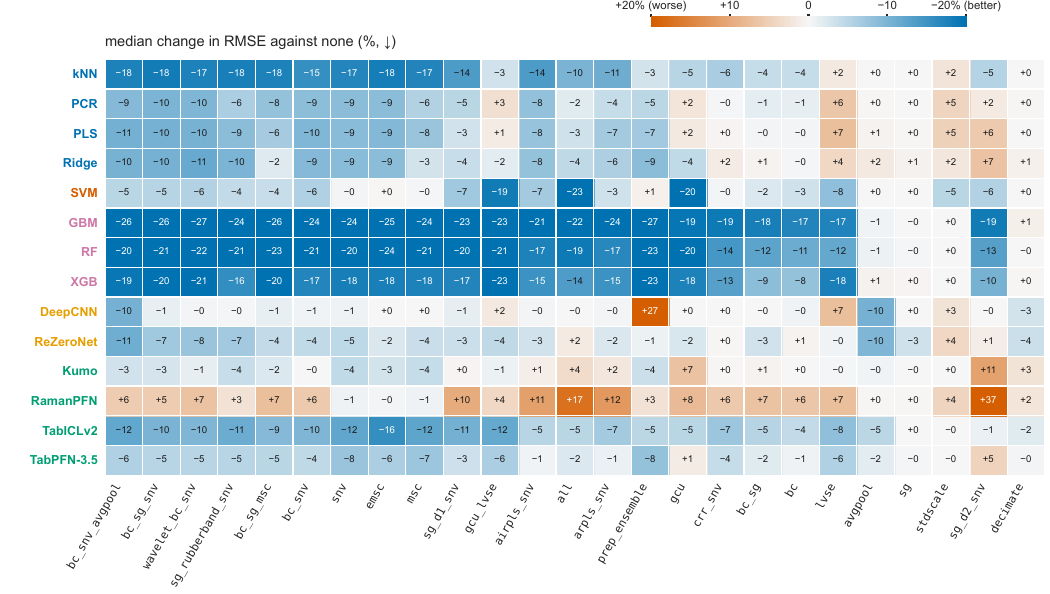}\\[4pt]
  \includegraphics[width=\linewidth,height=0.4\textheight,keepaspectratio]{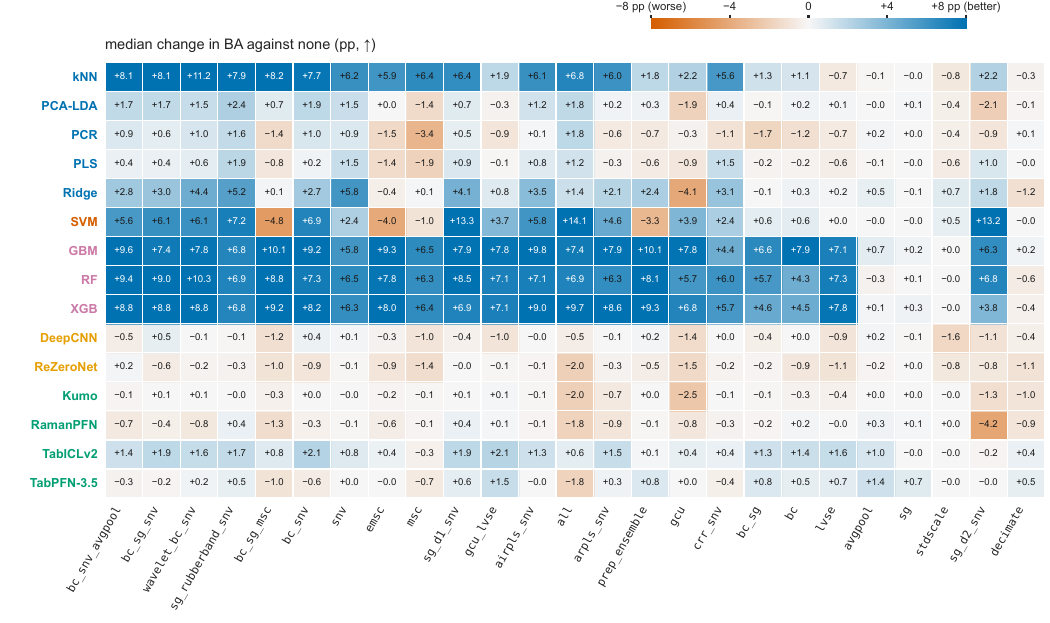}
  \caption{\textbf{The best recipe depends on the model, and for most models no preprocessing (\texttt{none}) is among their weaker options.}
  Exceptions: in regression RamanPFN, which computes its own representation and is worse under most recipes; in classification the deep networks and \acrshortpl{tfm}, whose recipes stay within 2~pp of \texttt{none}, and \acrshort{pls} and \acrshort{pcr}, for which \texttt{none} sits mid-table.
  Median change of every recipe (columns) against \texttt{none} over each model's targets (rows): \acrshort{rmse} in \% (top) and \gls{ba} in pp (bottom); \acrshort{pcalda} is fitted to classification targets only.}
  \label{fig:model_recipe_change}
\end{figure*}

A model's best recipe is chosen as in \cref{sec:outcomes} of the main article, and a model's gain interval comes from a paired bootstrap that re-selects the recipe in every resample.
A dataset drawn several times by the bootstrap stays with its family on one side of every split.
\Cref{tab:native_model_gains} gives for each model the change against \texttt{none} in the native metric under the global and family recipes, per-task \gls{cv} and the oracle.
\Cref{fig:model_recipe_change} shows the median change of every recipe for every model, the recipe-by-model matrix from which a recipe for a given model can be read.
\Cref{tab:oracle_vs_used} summarizes each model: its typical recipe, the recipes better than \texttt{none}, its best recipe, its distance to the best configuration of each target under each rule, its held-out gain and the targets it wins.

\begin{table*}[tbp]
\centering
\renewcommand{\baselinestretch}{1}\footnotesize
\caption{\textbf{Preprocessing helps the classical models far more than the strongest \acrshortpl{tfm}: chosen per task by \acrshort{cv}, a recipe lowers the regression error by a median of 34\% for \acrshort{rf} and 17\% for \acrshort{pls}, but by at most 4\% for Kumo and RamanPFN.}
Change against \texttt{none}, median over the model's targets with its 95\% bootstrap interval; rules as in \cref{sec:outcomes}; oracle: the best recipe per target, an upper bound; gray: the interval includes zero; bold: the largest gain among the three rules.}
\label{tab:native_model_gains}
\setlength{\tabcolsep}{4pt}
\begin{tabular}{@{}lr@{}l@{\,}lr@{}l@{\,}lr@{}l@{\,}l@{\hspace{14pt}}r@{}l@{\,}l@{}}
\toprule
Model & \multicolumn{3}{l}{Global} & \multicolumn{3}{l}{Family} & \multicolumn{3}{l}{Per-task \acrshort{cv}} & \multicolumn{3}{l}{Oracle} \\
\midrule
\multicolumn{13}{@{}l}{\emph{Regression: \acrshort{rmse}, \% $\downarrow$; global recipe:} \texttt{bc\_snv\_avgpool}} \\[0.1em]
\acrshort{pls} & \textcolor{gray}{$-10$} & \textcolor{gray}{$.5$} & \textcolor{gray}{${}_{[-19.4,\,+0.7]}$} & \textcolor{gray}{$-7$} & \textcolor{gray}{$.9$} & \textcolor{gray}{${}_{[-16.0,\,+2.5]}$} & $\mathbf{-17}$ & $\mathbf{.1}$ & ${}_{[-25.7,\,-7.1]}$ & $-21$ & $.6$ & ${}_{[-31.2,\,-16.9]}$ \\
\acrshort{pcr} & $-9$ & $.1$ & ${}_{[-16.3,\,-0.0]}$ & \textcolor{gray}{$-7$} & \textcolor{gray}{$.6$} & \textcolor{gray}{${}_{[-13.8,\,+0.8]}$} & $\mathbf{-14}$ & $\mathbf{.2}$ & ${}_{[-21.6,\,-8.9]}$ & $-19$ & $.3$ & ${}_{[-27.4,\,-15.9]}$ \\
Ridge & \textcolor{gray}{$-10$} & \textcolor{gray}{$.2$} & \textcolor{gray}{${}_{[-31.4,\,+14.1]}$} & \textcolor{gray}{$-9$} & \textcolor{gray}{$.2$} & \textcolor{gray}{${}_{[-30.2,\,+1.9]}$} & $\mathbf{-21}$ & $\mathbf{.2}$ & ${}_{[-33.1,\,-12.5]}$ & $-28$ & $.0$ & ${}_{[-36.9,\,-20.2]}$ \\
\acrshort{knn} & $-17$ & $.6$ & ${}_{[-23.0,\,-10.9]}$ & $-17$ & $.6$ & ${}_{[-21.2,\,-8.4]}$ & $\mathbf{-21}$ & $\mathbf{.7}$ & ${}_{[-28.7,\,-13.5]}$ & $-29$ & $.1$ & ${}_{[-39.7,\,-22.9]}$ \\
\acrshort{svm} & $-4$ & $.9$ & ${}_{[-14.6,\,-0.1]}$ & $-23$ & $.3$ & ${}_{[-34.3,\,-13.0]}$ & $\mathbf{-34}$ & $\mathbf{.1}$ & ${}_{[-42.7,\,-23.0]}$ & $-35$ & $.3$ & ${}_{[-43.3,\,-24.2]}$ \\
\acrshort{rf} & $-19$ & $.9$ & ${}_{[-27.2,\,-16.2]}$ & $-22$ & $.7$ & ${}_{[-33.1,\,-16.9]}$ & $\mathbf{-33}$ & $\mathbf{.5}$ & ${}_{[-42.4,\,-22.2]}$ & $-37$ & $.9$ & ${}_{[-47.6,\,-27.0]}$ \\
\acrshort{gbm} & $-25$ & $.9$ & ${}_{[-38.8,\,-18.6]}$ & $-26$ & $.9$ & ${}_{[-41.3,\,-20.7]}$ & $\mathbf{-31}$ & $\mathbf{.0}$ & ${}_{[-39.4,\,-25.3]}$ & $-35$ & $.5$ & ${}_{[-46.6,\,-27.5]}$ \\
\acrshort{xgb} & $-19$ & $.2$ & ${}_{[-28.0,\,-14.5]}$ & $-23$ & $.4$ & ${}_{[-30.5,\,-14.9]}$ & $\mathbf{-30}$ & $\mathbf{.8}$ & ${}_{[-34.4,\,-22.3]}$ & $-36$ & $.6$ & ${}_{[-44.9,\,-31.2]}$ \\
DeepCNN & $-10$ & $.3$ & ${}_{[-18.3,\,-2.4]}$ & $-5$ & $.6$ & ${}_{[-13.6,\,-0.2]}$ & $\mathbf{-10}$ & $\mathbf{.8}$ & ${}_{[-25.5,\,-6.1]}$ & $-20$ & $.3$ & ${}_{[-32.0,\,-12.4]}$ \\
ReZeroNet & $-10$ & $.9$ & ${}_{[-20.7,\,-4.4]}$ & $-6$ & $.6$ & ${}_{[-12.4,\,-0.8]}$ & $\mathbf{-14}$ & $\mathbf{.7}$ & ${}_{[-23.7,\,-6.6]}$ & $-23$ & $.7$ & ${}_{[-34.4,\,-18.1]}$ \\
TabPFN-3.5 & $-5$ & $.7$ & ${}_{[-14.0,\,-0.8]}$ & $-7$ & $.3$ & ${}_{[-11.7,\,-4.6]}$ & $\mathbf{-7}$ & $\mathbf{.8}$ & ${}_{[-13.2,\,-2.9]}$ & $-22$ & $.1$ & ${}_{[-38.4,\,-14.1]}$ \\
TabICLv2 & $-12$ & $.0$ & ${}_{[-28.3,\,-6.0]}$ & $-12$ & $.2$ & ${}_{[-20.8,\,-7.6]}$ & $\mathbf{-13}$ & $\mathbf{.5}$ & ${}_{[-24.6,\,-8.6]}$ & $-29$ & $.5$ & ${}_{[-48.8,\,-18.7]}$ \\
Kumo & \textcolor{gray}{$-3$} & \textcolor{gray}{$.1$} & \textcolor{gray}{${}_{[-9.3,\,+1.9]}$} & $\mathbf{-3}$ & $\mathbf{.9}$ & ${}_{[-8.1,\,-2.5]}$ & $\mathbf{-3}$ & $\mathbf{.9}$ & ${}_{[-10.5,\,-0.9]}$ & $-16$ & $.2$ & ${}_{[-29.4,\,-10.7]}$ \\
RamanPFN & $+5$ & $.5$ & ${}_{[+1.0,\,+18.2]}$ & \textcolor{gray}{$-0$} & \textcolor{gray}{$.8$} & \textcolor{gray}{${}_{[-4.1,\,+1.7]}$} & \textcolor{gray}{$\mathbf{-2}$} & \textcolor{gray}{$\mathbf{.1}$} & \textcolor{gray}{${}_{[-5.1,\,+0.9]}$} & $-9$ & $.3$ & ${}_{[-17.8,\,-6.4]}$ \\
\midrule
\multicolumn{13}{@{}l}{\emph{Classification: \acrshort{ba}, pp $\uparrow$; global recipe:} \texttt{sg\_rubberband\_snv}} \\[0.1em]
\acrshort{pls} & $+1$ & $.9$ & ${}_{[+0.8,\,+5.9]}$ & \textcolor{gray}{$+1$} & \textcolor{gray}{$.2$} & \textcolor{gray}{${}_{[-1.2,\,+5.9]}$} & $\mathbf{+2}$ & $\mathbf{.1}$ & ${}_{[+0.0,\,+11.6]}$ & $+2$ & $.5$ & ${}_{[+1.6,\,+13.5]}$ \\
\acrshort{pcr} & \textcolor{gray}{$+1$} & \textcolor{gray}{$.6$} & \textcolor{gray}{${}_{[-0.2,\,+6.2]}$} & \textcolor{gray}{$+0$} & \textcolor{gray}{$.5$} & \textcolor{gray}{${}_{[-1.2,\,+6.2]}$} & \textcolor{gray}{$\mathbf{+1}$} & \textcolor{gray}{$\mathbf{.8}$} & \textcolor{gray}{${}_{[-0.7,\,+10.0]}$} & $+2$ & $.8$ & ${}_{[+1.5,\,+13.8]}$ \\
Ridge & $+5$ & $.2$ & ${}_{[+1.2,\,+9.7]}$ & $+4$ & $.2$ & ${}_{[+0.6,\,+10.1]}$ & $\mathbf{+7}$ & $\mathbf{.1}$ & ${}_{[+1.8,\,+14.4]}$ & $+7$ & $.2$ & ${}_{[+3.6,\,+14.4]}$ \\
\acrshort{knn} & $+7$ & $.9$ & ${}_{[+1.1,\,+17.0]}$ & $+3$ & $.7$ & ${}_{[+0.5,\,+13.6]}$ & $\mathbf{+9}$ & $\mathbf{.6}$ & ${}_{[+1.9,\,+16.7]}$ & $+12$ & $.8$ & ${}_{[+2.3,\,+20.0]}$ \\
\acrshort{pcalda} & $\mathbf{+2}$ & $\mathbf{.4}$ & ${}_{[+0.9,\,+7.9]}$ & \textcolor{gray}{$+1$} & \textcolor{gray}{$.7$} & \textcolor{gray}{${}_{[-1.2,\,+7.9]}$} & $+2$ & $.0$ & ${}_{[+1.2,\,+11.9]}$ & $+3$ & $.3$ & ${}_{[+2.3,\,+13.2]}$ \\
\acrshort{svm} & $+7$ & $.2$ & ${}_{[+0.9,\,+18.4]}$ & $+9$ & $.4$ & ${}_{[+0.8,\,+31.4]}$ & $\mathbf{+15}$ & $\mathbf{.1}$ & ${}_{[+7.3,\,+32.4]}$ & $+16$ & $.6$ & ${}_{[+8.0,\,+32.9]}$ \\
\acrshort{rf} & \textcolor{gray}{$+6$} & \textcolor{gray}{$.9$} & \textcolor{gray}{${}_{[-0.0,\,+14.0]}$} & $+5$ & $.3$ & ${}_{[+0.8,\,+12.2]}$ & $\mathbf{+11}$ & $\mathbf{.5}$ & ${}_{[+1.3,\,+15.1]}$ & $+12$ & $.7$ & ${}_{[+3.1,\,+16.9]}$ \\
\acrshort{gbm} & $+6$ & $.8$ & ${}_{[+0.3,\,+14.1]}$ & $+6$ & $.7$ & ${}_{[+1.7,\,+11.4]}$ & $\mathbf{+10}$ & $\mathbf{.3}$ & ${}_{[+1.5,\,+16.6]}$ & $+11$ & $.5$ & ${}_{[+4.7,\,+17.4]}$ \\
\acrshort{xgb} & $+6$ & $.8$ & ${}_{[+0.3,\,+13.2]}$ & \textcolor{gray}{$+7$} & \textcolor{gray}{$.1$} & \textcolor{gray}{${}_{[-0.3,\,+10.5]}$} & $\mathbf{+10}$ & $\mathbf{.8}$ & ${}_{[+1.0,\,+16.5]}$ & $+13$ & $.3$ & ${}_{[+2.9,\,+18.3]}$ \\
DeepCNN & \textcolor{gray}{$-0$} & \textcolor{gray}{$.1$} & \textcolor{gray}{${}_{[-2.4,\,+1.2]}$} & $-1$ & $.1$ & ${}_{[-2.7,\,-0.0]}$ & \textcolor{gray}{$\mathbf{+1}$} & \textcolor{gray}{$\mathbf{.4}$} & \textcolor{gray}{${}_{[-0.3,\,+3.2]}$} & $+2$ & $.3$ & ${}_{[+1.3,\,+4.0]}$ \\
ReZeroNet & \textcolor{gray}{$-0$} & \textcolor{gray}{$.3$} & \textcolor{gray}{${}_{[-1.9,\,+1.0]}$} & $-1$ & $.6$ & ${}_{[-3.5,\,-0.2]}$ & $\mathbf{+0}$ & $\mathbf{.9}$ & ${}_{[+0.2,\,+1.2]}$ & $+1$ & $.3$ & ${}_{[+0.6,\,+4.3]}$ \\
TabPFN-3.5 & \textcolor{gray}{$+0$} & \textcolor{gray}{$.5$} & \textcolor{gray}{${}_{[-2.5,\,+5.9]}$} & \textcolor{gray}{$-0$} & \textcolor{gray}{$.1$} & \textcolor{gray}{${}_{[-3.6,\,+4.2]}$} & $\mathbf{+1}$ & $\mathbf{.2}$ & ${}_{[+0.2,\,+4.4]}$ & $+1$ & $.6$ & ${}_{[+1.0,\,+7.7]}$ \\
TabICLv2 & \textcolor{gray}{$\mathbf{+1}$} & \textcolor{gray}{$\mathbf{.7}$} & \textcolor{gray}{${}_{[-0.4,\,+4.3]}$} & \textcolor{gray}{$+0$} & \textcolor{gray}{$.1$} & \textcolor{gray}{${}_{[-0.7,\,+1.7]}$} & $+1$ & $.2$ & ${}_{[+0.2,\,+3.2]}$ & $+3$ & $.6$ & ${}_{[+1.8,\,+6.2]}$ \\
Kumo & \textcolor{gray}{$-0$} & \textcolor{gray}{$.0$} & \textcolor{gray}{${}_{[-1.0,\,+1.0]}$} & \textcolor{gray}{$-0$} & \textcolor{gray}{$.4$} & \textcolor{gray}{${}_{[-2.1,\,+0.0]}$} & \textcolor{gray}{$\mathbf{+0}$} & \textcolor{gray}{$\mathbf{.2}$} & \textcolor{gray}{${}_{[-0.4,\,+0.7]}$} & $+1$ & $.2$ & ${}_{[+0.4,\,+2.1]}$ \\
RamanPFN & \textcolor{gray}{$\mathbf{+0}$} & \textcolor{gray}{$\mathbf{.4}$} & \textcolor{gray}{${}_{[-0.5,\,+1.1]}$} & \textcolor{gray}{$-0$} & \textcolor{gray}{$.8$} & \textcolor{gray}{${}_{[-3.6,\,+0.5]}$} & \textcolor{gray}{$+0$} & \textcolor{gray}{$.0$} & \textcolor{gray}{${}_{[-0.5,\,+0.5]}$} & $+1$ & $.5$ & ${}_{[+0.6,\,+2.5]}$ \\
\bottomrule
\end{tabular}
\end{table*}

\begin{table*}[tbp]
\centering
\renewcommand{\baselinestretch}{1}\footnotesize
\caption{\textbf{A model's best recipe improves most models.}
Typical: median of the model's 25 recipe effects against \texttt{none}; Better: recipes better than \texttt{none}; Model's best: the recipe chosen for the model on all datasets; Change: its median change against \texttt{none}.
Distance to best: median \acrshort{rmse} above (\acrshort{ba} below) each target's best configuration, under the rules of \cref{sec:outcomes}.
Held-out: Change when the recipe is chosen on seven of 14 regression and five of 11 classification dataset families and scored on the rest (median over 200 random splits); subscripts: 95\% bootstrap intervals; Wins: targets on which the model has the best configuration; bold: best per column and task type.}
\label{tab:oracle_vs_used}
\setlength{\tabcolsep}{3pt}
\resizebox{\linewidth}{!}{%
\begin{tabular}{@{}lllrlllllllr@{}}
\toprule
 & & & & & & \multicolumn{4}{c}{Distance to best $\downarrow$} & & \\
\cmidrule(lr){7-10}
Family & Model & Typical & Better & Model's best recipe & Change & None & Best & Per-task \acrshort{cv} & Oracle & Held-out & Wins \\
\midrule
\multicolumn{12}{@{}l}{\emph{Regression: \acrshort{rmse} (\%) $\downarrow$}} \\[0.1em]
Chemometric & \acrshort{pls} & $-3.2$ & 16 & \texttt{bc\_snv\_avgpool} & $-10.5_{[-19.4,\,+0.7]}$ & 111.5 & 119.5 & 62.7 & 49.0 & $-8.4_{[-16.1,\,+1.2]}$ & 2 \\
 & \acrshort{pcr} & $-3.9$ & 17 & \texttt{bc\_sg\_snv} & $-9.9_{[-16.3,\,-3.5]}$ & 119.3 & 114.8 & 73.9 & 56.1 & $-6.9_{[-14.2,\,+2.3]}$ & 3 \\
 & Ridge & $-3.8$ & 17 & \texttt{wavelet\_bc\_snv} & $-11.4_{[-34.5,\,+2.9]}$ & 135.8 & 110.6 & 70.8 & 48.7 & $-4.1_{[-24.7,\,+7.8]}$ & 1 \\
 & \acrshort{knn} & $-10.1$ & 20 & \texttt{bc\_sg\_snv} & $-18.3_{[-22.9,\,-12.2]}$ & 261.6 & 173.0 & 126.1 & 118.2 & $-16.2_{[-21.2,\,-9.4]}$ & 0 \\
Kernel method & \acrshort{svm} & $-4.1$ & 20 & \texttt{all} & $-23.3_{[-34.3,\,-13.0]}$ & 264.0 & 159.0 & 115.1 & 108.2 & $-18.0_{[-31.6,\,-5.3]}$ & 1 \\
Tree ensembles & \acrshort{rf} & $-19.8$ & 24 & \texttt{emsc} & $-23.9_{[-34.8,\,-16.4]}$ & 186.4 & 97.4 & 79.0 & 66.5 & $-19.5_{[-26.6,\,-14.7]}$ & 1 \\
 & \acrshort{gbm} & $-23.0$ & 23 & \texttt{prep\_ensemble} & $-26.9_{[-41.3,\,-20.7]}$ & 152.5 & 53.2 & 63.6 & 43.5 & $-20.9_{[-31.4,\,-16.9]}$ & 0 \\
 & \acrshort{xgb} & $-17.0$ & 21 & \texttt{prep\_ensemble} & $-23.4_{[-30.5,\,-14.9]}$ & 201.0 & 96.7 & 93.7 & 67.0 & $-21.5_{[-25.7,\,-13.0]}$ & 0 \\
Deep networks & DeepCNN & $-0.3$ & 16 & \texttt{avgpool} & $-10.4_{[-17.9,\,-1.2]}$ & 118.7 & 77.7 & 73.3 & 43.1 & $-6.2_{[-15.7,\,-0.3]}$ & 0 \\
 & ReZeroNet & $-3.2$ & 20 & \texttt{bc\_snv\_avgpool} & $-10.9_{[-20.7,\,-4.4]}$ & 85.4 & 55.5 & 56.0 & 32.6 & $-7.2_{[-13.4,\,-1.3]}$ & 1 \\
\acrshort{tfm} & TabPFN-3.5 & $-3.9$ & 23 & \texttt{prep\_ensemble} & $-7.9_{[-14.2,\,-4.1]}$ & 40.0 & 22.4 & 26.6 & 6.2 & $-5.1_{[-9.8,\,-2.3]}$ & 29 \\
 & TabICLv2 & $-7.2$ & 24 & \texttt{emsc} & $-15.7_{[-30.9,\,-5.8]}$ & 69.0 & 30.8 & 36.1 & 13.7 & $-12.3_{[-21.3,\,-4.9]}$ & 9 \\
 & Kumo & $-0.2$ & 14 & \texttt{snv} & $-4.3_{[-9.1,\,-1.9]}$ & \textbf{24.0} & \textbf{21.1} & \textbf{18.2} & \textbf{1.5} & $-2.8_{[-7.1,\,+0.9]}$ & 47 \\
 & RamanPFN & $+5.9$ & 3 & \texttt{msc} & $-0.8_{[-4.1,\,+1.7]}$ & 36.6 & 28.2 & 31.1 & 14.7 & $+0.5_{[-2.8,\,+3.1]}$ & 12 \\
\midrule
\multicolumn{12}{@{}l}{\emph{Classification: \acrshort{ba} (pp) $\uparrow$}} \\[0.1em]
Chemometric & \acrshort{pls} & $-0.0$ & 11 & \texttt{sg\_rubberband\_snv} & $+1.9_{[+0.8,\,+5.9]}$ & 11.6 & 11.6 & 8.0 & 6.2 & $+1.3_{[-1.1,\,+7.6]}$ & 1 \\
 & \acrshort{pcr} & $-0.3$ & 12 & \texttt{all} & $+1.8_{[-4.6,\,+11.7]}$ & 13.5 & 10.5 & 11.0 & 8.9 & $+0.2_{[-2.5,\,+7.9]}$ & 0 \\
 & Ridge & $+1.4$ & 20 & \texttt{snv} & $+5.8_{[+1.0,\,+9.5]}$ & 13.6 & 9.4 & 7.1 & 5.4 & $+3.3_{[+0.4,\,+9.9]}$ & 0 \\
 & \acrshort{knn} & $+5.9$ & 20 & \texttt{wavelet\_bc\_snv} & $+11.2_{[-0.5,\,+17.1]}$ & 18.6 & 11.5 & 10.4 & 8.3 & $+4.6_{[-0.3,\,+14.0]}$ & 0 \\
 & \acrshort{pcalda} & $+0.2$ & 17 & \texttt{sg\_rubberband\_snv} & $+2.4_{[+0.9,\,+7.9]}$ & 12.9 & 7.8 & 7.4 & 6.2 & $+2.0_{[-2.6,\,+6.5]}$ & 0 \\
Kernel method & \acrshort{svm} & $+2.4$ & 18 & \texttt{all} & $+14.1_{[+1.7,\,+31.4]}$ & 33.4 & 8.2 & 7.2 & 6.4 & $+11.0_{[+0.7,\,+24.2]}$ & 0 \\
Tree ensembles & \acrshort{rf} & $+6.9$ & 22 & \texttt{wavelet\_bc\_snv} & $+10.3_{[+0.7,\,+13.2]}$ & 14.1 & 8.4 & 7.5 & 4.5 & $+7.3_{[+0.3,\,+12.3]}$ & 0 \\
 & \acrshort{gbm} & $+7.4$ & 25 & \texttt{prep\_ensemble} & $+10.1_{[+1.7,\,+12.6]}$ & 13.0 & 7.9 & 4.7 & 3.7 & $+7.2_{[+0.2,\,+13.4]}$ & 0 \\
 & \acrshort{xgb} & $+6.9$ & 23 & \texttt{all} & $+9.7_{[-3.2,\,+14.1]}$ & 14.2 & 9.7 & 5.3 & 4.4 & $+7.2_{[-0.1,\,+13.3]}$ & 0 \\
Deep networks & DeepCNN & $-0.3$ & 7 & \texttt{bc\_sg\_snv} & $+0.5_{[-2.0,\,+1.6]}$ & 5.2 & 4.1 & 3.6 & 2.3 & $-0.3_{[-2.1,\,+1.4]}$ & 2 \\
 & ReZeroNet & $-0.5$ & 2 & \texttt{bc\_snv\_avgpool} & $+0.2_{[-1.4,\,+2.4]}$ & 4.5 & 4.2 & 2.8 & 1.9 & $-0.4_{[-2.4,\,+0.8]}$ & 2 \\
\acrshort{tfm} & TabPFN-3.5 & $+0.0$ & 14 & \texttt{gcu\_lvse} & $+1.5_{[-0.3,\,+7.3]}$ & 4.6 & 2.5 & 2.7 & 1.0 & $+0.9_{[-0.6,\,+5.6]}$ & 1 \\
 & TabICLv2 & $+1.0$ & 21 & \texttt{bc\_snv} & $+2.1_{[-1.7,\,+4.2]}$ & 5.4 & 3.5 & 3.5 & 1.5 & $+1.6_{[-0.4,\,+3.9]}$ & 0 \\
 & Kumo & $-0.1$ & 8 & \texttt{gcu\_lvse} & $+0.1_{[-0.5,\,+0.6]}$ & \textbf{2.7} & \textbf{2.2} & 2.6 & \textbf{0.5} & $-0.1_{[-1.3,\,+0.7]}$ & 5 \\
 & RamanPFN & $-0.2$ & 7 & \texttt{sg\_rubberband\_snv} & $+0.4_{[-0.5,\,+1.1]}$ & 2.9 & 2.7 & \textbf{2.0} & 1.4 & $-0.2_{[-1.7,\,+0.6]}$ & 1 \\
\bottomrule
\end{tabular}%
}
\end{table*}

\subsection{Chemometric models against the foundation models}

\begin{figure}[htbp]
  \centering
  \includegraphics[width=0.9\linewidth]{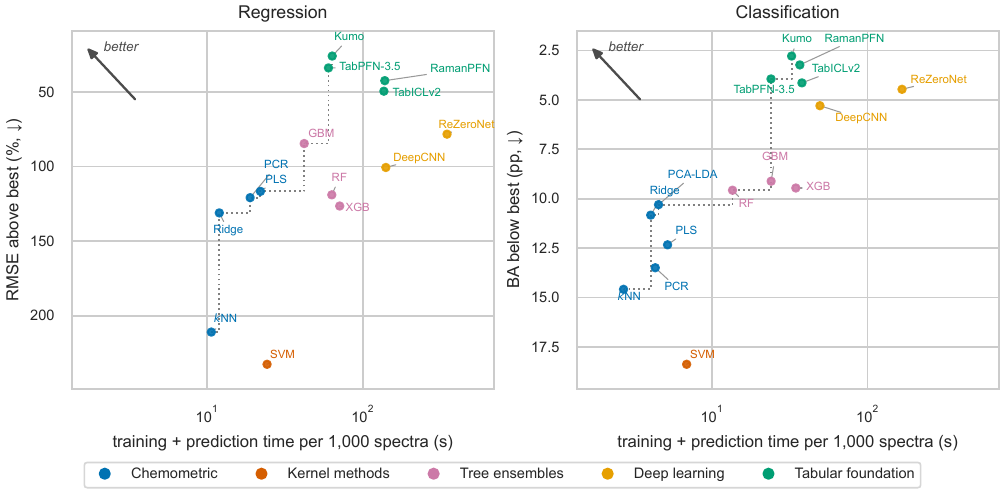}
  \caption{\textbf{The \acrshortpl{tfm} come closest to each target's best configuration; Kumo and TabPFN-3.5 take about as long as the tree ensembles, whereas the deep networks are among the slowest models and approach the \acrshortpl{tfm} only in classification.}
  One point per model: median over its fits of training plus prediction time per 1,000 spectra (the training and test spectra of the fold) against the median distance of its configurations to each target's best configuration (\acrshort{rmse} above it in \%, \acrshort{ba} below it in pp; better models higher).
  Colors: model families; dotted line: models that no other model beats in both time and distance (Pareto frontier).}
  \label{fig:speed_vs_score}
\end{figure}

Recipe selection narrows the gap between the chemometric models and the \glspl{tfm} without closing it (\cref{tab:chem_vs_tfm}): with its per-task recipe the best chemometric model of a regression target lies a median of 37\% above the best model family, against 64\% without preprocessing.
With its oracle recipe, the best of the other models beats the best \gls{tfm} without preprocessing on 40 of the \numStudyOneRegTargets{} regression targets.
\Cref{fig:speed_vs_score} sets each model's median distance to the best configuration of each target against its median training and prediction time per 1,000 spectra.

\begin{table}[tbp]
\centering
\renewcommand{\baselinestretch}{1}\footnotesize
\caption{\textbf{Without preprocessing the best \acrshort{tfm} of each target is at least as good as the best other model with its recipe: ahead in regression under every rule but the oracle, on par or ahead in classification.}
Rule: how the other models' recipes are chosen (\cref{sec:outcomes}); the \acrshortpl{tfm} of the first two columns are without preprocessing.
Best other: how far the best of the other models (ten in regression, eleven in classification) lies behind the best \acrshort{tfm} of each target, median over targets with its 95\% interval (positive: the \acrshort{tfm} is better; gray: the interval includes zero); Wins: targets on which the other model is better.
\acrshort{tfm} best: targets whose best model is a \acrshort{tfm} when all models follow the rule; Chemometric: median distance of the best chemometric model to the best model family.}
\label{tab:chem_vs_tfm}
\setlength{\tabcolsep}{4pt}
\begin{tabular}{@{}llrrr@{}}
\toprule
Rule & Best other & Wins & \acrshort{tfm} best & Chemometric \\
\midrule
\multicolumn{5}{@{}l}{\emph{Regression: \acrshort{rmse}, \%}} \\[0.1em]
None & $+29.9_{[+16.7,\,+44.5]}$ & 14/106 & 92/106 & 63.9 \\
Global & $+14.2_{[+5.9,\,+26.2]}$ & 27/106 & 96/106 & 51.4 \\
Family & $+14.1_{[+8.8,\,+26.6]}$ & 24/106 & 96/106 & 54.9 \\
Per-task \acrshort{cv} & $+10.2_{[+6.2,\,+16.0]}$ & 22/106 & 90/106 & 37.0 \\
Oracle & \textcolor{gray}{$+4.7_{[-0.6,\,+8.6]}$} & 40/106 & 99/106 & 49.0 \\
\midrule
\multicolumn{5}{@{}l}{\emph{Classification: \acrshort{ba}, pp}} \\[0.1em]
None & \textcolor{gray}{$+1.5_{[0,\,+3.4]}$} & 3/12 & 9/12 & 7.1 \\
Global & \textcolor{gray}{$+1.3_{[-0.7,\,+2.0]}$} & 4/12 & 8/12 & 4.8 \\
Family & $+1.1_{[+0.2,\,+4.1]}$ & 3/12 & 5/12 & 5.0 \\
Per-task \acrshort{cv} & \textcolor{gray}{$-0.4_{[-0.6,\,+0.8]}$} & 7/12 & 7/12 & 5.2 \\
Oracle & \textcolor{gray}{$-0.6_{[-2.3,\,+0.2]}$} & 8/12 & 7/12 & 5.2 \\
\bottomrule
\end{tabular}
\end{table}

Tuning narrows the gap further but does not close it: the best tuned model of each target, with its recipe chosen in hindsight, still has a median \gls{rmse} 11.1\% above the best \gls{tfm} of the target on the raw spectra, and in classification it is on par with the best \gls{tfm} (\cref{tab:tuned_hyperparameters}).

\subsection{Recipe choice from dataset descriptors}
\label{sec:results_meta_selector}

This subsection tests, as an exploratory check, whether a recipe for a new dataset can be chosen from descriptors of the dataset instead of by fitting every recipe on it.
For every target we computed 386 descriptors in six groups: the spectral axis (point spacing, range, coverage of the fingerprint region); spectroscopic properties of the spectra (spread of the scatter estimated by \gls{msc}, signal-to-noise ratio, baseline height, peak width, number of principal components needed); how strongly each preprocessing step changes the spectra; time-series features of the mean and of single spectra (catch22\citep{lubba2019catch22}); general dataset statistics from the meta-learning library pymfe;\citep{alcobaca2020mfe} and cross-validated scores of quick probe models, logistic regression or \gls{pls} and $k$-nearest neighbors under eight preprocessing steps.
The descriptors that use the labels, the probe scores and part of the pymfe statistics, were computed from the training spectra of the outer fold only.
Since the best recipe depends on the model (\cref{sec:results_model_vs_recipe} of the main article), the selectors receive the model as well as the descriptors and choose a recipe per (model, target) pair.
Each selector is a regression model that predicts from the descriptors every recipe's change against \texttt{none} for a model, and the recipe with the best prediction is chosen: a ridge regression per model, a ridge regression per model family, or one LightGBM model over all models.
They were trained on all dataset families but one and chose the recipes for the family left out; which selector to use was chosen the same way within the training families.
A chosen recipe is scored by its change against \texttt{none} on an outer fold that the selector did not use, with bootstrap intervals that resample dataset families.

The selectors are compared with the family recipe of the main article, chosen on the training families, and with per-task \gls{cv}, which fits every recipe on the dataset, as the upper reference.
In regression the selectors lowered \gls{rmse} by a median of 11.6\% over the (model, target) pairs and the family recipe by 11.0\%, a difference of $-0.7$\% ($-2.8$ to $+1.9$\%).
In classification they raised \gls{ba} by 1.0~pp and the family recipe by 0.8~pp, a difference of 0.2~pp ($-0.6$ to 1.1~pp).
Per-task \gls{cv} gains 16.9\% and 1.8~pp on the same pairs.

\section{Small data}
\label{sec:tiny_datasets}
\label{sec:appendix_tiny_results}

The benchmark's \numStudyNineTargets{} targets with fewer than 50 labeled spectra test whether its conclusions hold when the held-out folds are small, in particular whether per-task \gls{cv} becomes less reliable, since it then chooses the recipe on small validation folds.
The 17 datasets of RamanBench v1 with fewer than 50 spectra hold 42 targets.
The provider filter removes 20 of them and RamanBench's trivial and not-learnable filters another nine (\cref{tab:benchmark_funnel} of the main article), which leaves 13 targets from eight datasets.
These are five acid titrations, a fermentation-monitoring dataset (\texttt{streptococcus\_\allowbreak{}thermophilus\_\allowbreak{}fermentation\_\allowbreak{}kaiser}), a Microgel synthesis and a blood-glucose \gls{sers} dataset (\texttt{ait\_\allowbreak{}glucose\_\allowbreak{}blood\_\allowbreak{}sers}).
The motor octane number of \texttt{fuel\_benchtop} and \texttt{fuel\_handheld} adds two.
\texttt{fuel\_benchtop} and \texttt{fuel\_handheld} record the same gasoline samples on a benchtop and a handheld spectrometer, with identical octane-number labels, so the rank tests below count them as one dataset.

The rules and recipes are those of the benchmark (\cref{sec:outcomes} of the main article; global: \texttt{bc\_snv\_avgpool}).
The benchmark's targets with 50 or more labeled spectra, with the same models, serve as the reference.
\Gls{gbm} predicts a constant on every fold of every target (\cref{sec:models} of the main article); these all-tied (model, target) pools are dropped, so the results use 13 models.

On small data per-task \gls{cv} keeps its lead over the family recipe and its safety (\cref{tab:small_data}).
Taking each target's median over the models, it beats the global recipe on 10 of the \numStudyNineTargets{} targets and the family recipe on 9, as on the larger targets, where it beats both on most (\cref{fig:selection_by_size} of the main article).
It avoids large failures, (model, target) pairs whose \gls{rmse} a rule raises by more than 50\% over \texttt{none}, because it can fall back on \texttt{none}; the 50\% threshold is a choice that marks an error clearly worse than without preprocessing.

The five acid titrations, which hold ten of the \numStudyNineTargets{} targets, decide which recipes help.
\texttt{sg\_rubberband\_snv} and \texttt{emsc} lead with about 14\% lower \gls{rmse}, mainly on these targets, and \texttt{sg\_d2\_snv}, the only recipe that ranks significantly below \texttt{none} (eight rank above it), raises \gls{rmse} on them by a median of 55\%.

Counting a target as failed when its median change over the models is above zero, all three rules fail more often below 100 spectra than above, without a sharp threshold.
The difference is clear for the global and family recipes but not for per-task \gls{cv}, and no rule shows a clear trend over the five size groups.
On the targets with 50--100 spectra per-task \gls{cv} is worse than \texttt{none} on 8\% of the targets, against 54\% for the global recipe and 46\% for the family recipe (\cref{fig:selection_by_size} of the main article).

\begin{table}[tbp]
\centering
\renewcommand{\baselinestretch}{1}\footnotesize
\caption{\textbf{On small data per-task \acrshort{cv} keeps its lead over the family recipe and avoids most large failures.}
The 15 benchmark targets (all regression) with fewer than 50 labeled spectra, 13 models; global and family recipes as in the benchmark (\cref{sec:outcomes} of the main article).
Median: change in \acrshort{rmse} against \texttt{none} (\%), median over the models, then over the targets; Titrations, Other: median over the (model, target) pairs of the ten acid titrations and of the other five targets; \acrshort{cv} better: targets on which per-task \acrshort{cv} beats the rule; $>$50\% worse: share of pairs whose \acrshort{rmse} the rule raises by more than 50\%.
The model explains a median of 79\% of the variance in log \acrshort{rmse} across a target's configurations, the recipe 6\%; without preprocessing, Kumo and TabPFN-3.5 each beat \acrshort{pls} with its per-task \acrshort{cv} recipe on 10 of the 15 targets.}
\label{tab:small_data}
\setlength{\tabcolsep}{4pt}
\begin{tabular}{@{}lrrrrr@{}}
\toprule
Rule & Median & Titrations & Other & \acrshort{cv} better & $>$50\% worse \\
\midrule
Global & $-10.2$ & $-20.2$ & $-0.2$ & 10/15 & 15.9 \\
Family & $-12.1$ & $-22.4$ & $+1.3$ & 9/15 & 9.7 \\
Per-task \acrshort{cv} & $-25.3$ & $-33.7$ & $-6.6$ & -- & 5.1 \\
\bottomrule
\end{tabular}
\end{table}

\section{Robustness checks}
\label{sec:appendix_protocols}
\label{sec:appendix_robustness_results}

This section gives the protocols and full results of the robustness checks in \cref{sec:robustness_setup,sec:results_robustness} of the main article.

\subsection{Model hyperparameters}
\label{sec:results_tuned_models}

The benchmark fixes every model's hyperparameters (\cref{sec:models} of the main article); this check asks whether tuning them changes which recipes help and which recipe is best for a model.
\Gls{pls}, \gls{pcr}, \gls{pcalda}, ridge and the \gls{svm} were refitted on all \numRecipes{} recipes and all \numStudyOneTargets{} benchmark targets, with their hyperparameters chosen on each training fold of the benchmark from the values in \cref{tab:tuned_hyperparameters}.
As in the benchmark, these choices use the metrics with which RamanBench validates its models, \gls{rmse} in regression and log loss in classification (\gls{rocauc} on binary targets), but every result is reported in our primary metrics: \gls{rmse} and \gls{ba}.
The other models enter the comparison with their benchmark fits too.

\begin{table*}[tbp]
\centering
\renewcommand{\baselinestretch}{1}\footnotesize
\caption{\textbf{Tuning helps the \acrshort{svm} most, raising \acrshort{ba} by 7.4~pp and lowering \acrshort{rmse} by 20.3\%; the linear models by at most 2.6~pp and 2.7\%; in regression the best tuned model still trails the best \acrshort{tfm} on the raw spectra.}
Default: the benchmark's value (\cref{sec:models} of the main article); the grids in braces are searched by an inner five-fold \acrshort{cv} on each training fold, the \acrshort{svm} draws ten random configurations of $C$ and $\gamma$.
$\Delta$: median change of the tuned against the default fit over the (recipe, target) pairs; subscripts, gray and bold as in \cref{tab:study2_best}; --: \acrshort{pcalda} only classifies. Best tuned: the best tuned model of each target with its best recipe against the best \acrshort{tfm} without preprocessing, median over the targets.}
\label{tab:tuned_hyperparameters}
\setlength{\tabcolsep}{3pt}
\begin{tabular}{@{}llllr@{}l@{\,}lr@{}l@{\,}l@{}}
\toprule
Model & Hyperparameter & Default & Candidate values & \multicolumn{3}{c}{$\Delta$\,\acrshort{ba} (pp) $\uparrow$} & \multicolumn{3}{c}{$\Delta$\,\acrshort{rmse} (\%) $\downarrow$} \\
\midrule
\acrshort{pls} & latent components & 10 & $\{1, \ldots, 30\}$ & $+1$ & $.0$ & ${}_{[+0.4,\,+2.8]}$ & $-1$ & $.7$ & ${}_{[-2.9,\,-0.7]}$ \\
\addlinespace[3pt]
\acrshort{pcr} & principal components & 20 & $\{1, \ldots, 50\}$ & $+2$ & $.6$ & ${}_{[+0.6,\,+3.9]}$ & $-0$ & $.7$ & ${}_{[-1.5,\,-0.1]}$ \\
\addlinespace[3pt]
\acrshort{pcalda} & principal components & 30 & $\{1, \ldots, 60\}$ & \textcolor{gray}{$0$} &  & \textcolor{gray}{${}_{[-2.6,\,+0.7]}$} & \multicolumn{3}{c}{--} \\
\addlinespace[3pt]
Ridge & penalty $\alpha$ & 1 & $\{10^{-6}, 10^{-5.5}, \ldots, 10^{6}\}$ & \textcolor{gray}{$+0$} & \textcolor{gray}{$.4$} & \textcolor{gray}{${}_{[0,\,+1.1]}$} & $-2$ & $.7$ & ${}_{[-4.7,\,-1.0]}$ \\
\addlinespace[3pt]
\multirow[t]{3}{*}{\acrshort{svm}} & penalty $C$ & 1 & log-uniform on $[10^{-2}, 10^{2}]$ & $\mathbf{+7}$ & $\mathbf{.4}$ & ${}_{[+3.6,\,+9.8]}$ & $\mathbf{-20}$ & $\mathbf{.3}$ & ${}_{[-26.2,\,-15.1]}$ \\
 & kernel width $\gamma$ & \texttt{"scale"} & $\{$\texttt{"scale"}, \texttt{"auto"}$\}$ &  &  &  &  \\
 & tube width $\varepsilon$ (\acrshort{svr}) & 0.1 & -- &  &  &  &  \\
\midrule
Best tuned & \multicolumn{3}{l}{against the best \acrshort{tfm} on the raw spectra} & \textcolor{gray}{$-1$} & \textcolor{gray}{$.2$} & \textcolor{gray}{${}_{[-2.8,\,+0.3]}$} & $+11$ & $.1$ & ${}_{[+4.5,\,+19.8]}$ \\
\bottomrule
\end{tabular}
\end{table*}

In regression the recipe ordering by median change against \texttt{none} stays nearly the same (Spearman correlation 0.98 with the ordering under default hyperparameters), and \texttt{bc\_snv\_avgpool} still leads.
In classification the correlation is 0.97: \texttt{sg\_d1\_snv} rises from second to first and \texttt{sg\_rubberband\_snv} falls from first to third, while \texttt{none} barely moves.
In the rank tests (\cref{fig:cd_diagrams} of the main article) every recipe that ranks significantly above \texttt{none} by default still does when tuned, and \texttt{msc} and \texttt{sg\_rubberband\_snv} join them in regression, where \texttt{sg\_d2\_snv} still ranks below \texttt{none}; in classification nine recipes rank above \texttt{none} instead of seven.
The best recipe changes for three of the four tuned regression models (all but ridge) and for three of the five tuned classification models (\gls{pcalda}, \gls{pcr} and ridge), in every case but the \gls{svm} in regression (\texttt{bc\_sg\_msc}) to a recipe that contains \gls{snv}.
Tuning helps the \gls{svm} most, lowering its \gls{rmse} by a median of 20.3\% and raising its \gls{ba} by 7.4~pp.

\subsection{Preprocessing parameters}
\label{sec:appendix_param_results}

The parameter sweep asks how much the benchmark gives up by fixing its preprocessing parameters, measured against a local sweep around each default, and whether tuning would change its conclusions.
It covers the \numStudyOneTargets{} benchmark targets from \numStudyOneDatasets{} datasets.
It sweeps 12 parameter groups, which cover every tunable preprocessing method of the recipes; \cref{tab:study2_best} gives each parameter's default, the values tested and the best of them.

The sweep answers two questions.
First, how much does the best value of a parameter gain over its default?
For each parameter group and task type, the best value is the one with the largest median change against the default over all (model, target) pairs; its interval comes from a dataset-clustered bootstrap that picks the best value anew in every resample.
Second, would the best values change the benchmark's conclusions?
For each model, every recipe that contains a swept step takes the sweep's scores with that step at its best value for the model's family; \texttt{bc\_snv} for \gls{pls}, for example, then uses the baseline correction with the best values for the chemometric models.
The model's order of the recipes by median change against \texttt{none} is then recomputed.
It is compared with the order after the same replacement with the sweep's default values.

Where a value beats the default, the median change is at most 1.5~pp of \gls{ba}, from a larger \gls{gcu} $\rho$, and 3.4\% in \gls{rmse}, from a wider first-derivative window.
On the same models and targets, the benchmark recipe with the largest median gain over \texttt{none} raises \gls{ba} by 4.9~pp (\texttt{sg\_d1\_snv}) and lowers \gls{rmse} by 16.2\% (\texttt{wavelet\_bc\_snv}).

\begin{table*}[tbp]
\centering
\renewcommand{\baselinestretch}{1}\footnotesize
\caption{\textbf{Tuning a preprocessing parameter raises \acrshort{ba} by at most 1.5~pp and lowers the regression error by at most 3.4\% against its default, less than the choice of recipe gains.}
Default: the benchmark's value (\cref{sec:appendix_theory}); best: the tested value with the largest median change against the default on the test folds, an upper bound, per step and task type, pooled over models, on the \numStudyOneTargets{} benchmark targets (\cref{sec:appendix_protocols}).
$\Delta$: median change of the best against the default value over the (model, target) pairs; subscripts: 95\% bootstrap intervals that re-select the best value in every resample; gray: the interval includes zero; bold: largest gain per column; --: the default is itself the best value.
\acrshort{gcu} $\rho$: refits on identical folds differ by a median of 0.00~pp and 0.11\%.}
\label{tab:study2_best}
\setlength{\tabcolsep}{3pt}
\begin{tabularx}{\textwidth}{@{}lll>{\raggedright\arraybackslash}Xlr@{}l@{\,}llr@{}l@{\,}l@{}}
\toprule
 & & & & \multicolumn{4}{c}{Classification} & \multicolumn{4}{c}{Regression} \\
\cmidrule(lr){5-8}\cmidrule(lr){9-12}
Step & Parameter & Default & Candidate values & Best & \multicolumn{3}{c}{$\Delta$\,\acrshort{ba} (pp) $\uparrow$} & Best & \multicolumn{3}{c}{$\Delta$\,\acrshort{rmse} (\%) $\downarrow$} \\
\midrule
\multirow[t]{2}{*}{\acrshort{sg} smoothing} & window $w$ & $9$ & $\{7$, $9$, $11$, $15$, $17$, $21\}$ & -- & \textcolor{gray}{$0$} &  & \textcolor{gray}{${}_{[0,\,0]}$} & $7$ & \textcolor{gray}{$0$} &  & \textcolor{gray}{${}_{[-0.1,\,0]}$} \\
 & polynomial order $o$ & $3$ & $\{2$, $3\}$ & -- &  &  & $3$ &  &  \\
\addlinespace[3pt]
\acrshort{sg} first derivative & $(w, o)$ & $(11, 2)$ & $\{(9, 2)$, $(9, 3)$, $(11, 2)$, $(21, 2)$, $(21, 3)\}$ & $(21, 2)$ & \textcolor{gray}{$+0$} & \textcolor{gray}{$.9$} & \textcolor{gray}{${}_{[0,\,+1.6]}$} & $(21, 2)$ & $\mathbf{-3}$ & $\mathbf{.4}$ & ${}_{[-6.2,\,-1.4]}$ \\
\addlinespace[3pt]
\multirow[t]{2}{*}{\acrshort{asls}} & smoothness $\lambda$ & $10^5$ & $\{10^4$, $10^5$, $10^6$, $10^7\}$ & $10^6$ & \textcolor{gray}{$+0$} & \textcolor{gray}{$.1$} & \textcolor{gray}{${}_{[0,\,+0.8]}$} & $10^6$ & \textcolor{gray}{$0$} &  & \textcolor{gray}{${}_{[-1.1,\,0]}$} \\
 & asymmetry $\alpha$ & $0.01$ & $\{0.005$, $0.01\}$ & $0.005$ &  &  & $0.01$ &  &  \\
\addlinespace[3pt]
\acrshort{airpls} & smoothness $\lambda$ & $10^5$ & $\{10^2$, $10^3$, $10^4$, $10^5$, $10^6\}$ & $10^6$ & \textcolor{gray}{$+0$} & \textcolor{gray}{$.3$} & \textcolor{gray}{${}_{[0,\,+1.0]}$} & $10^6$ & \textcolor{gray}{$-0$} & \textcolor{gray}{$.6$} & \textcolor{gray}{${}_{[-2.3,\,0]}$} \\
\addlinespace[3pt]
\acrshort{arpls} & smoothness $\lambda$ & $10^5$ & $\{10^4$, $10^5$, $10^6$, $10^7\}$ & $10^6$ & $+0$ & $.8$ & ${}_{[+0.5,\,+1.6]}$ & $10^7$ & $-1$ & $.6$ & ${}_{[-5.1,\,-0.1]}$ \\
\addlinespace[3pt]
\acrshort{emsc} & polynomial order $Q$ & $4$ & $\{2$, $4$, $6\}$ & $2$ & \textcolor{gray}{$+0$} & \textcolor{gray}{$.2$} & \textcolor{gray}{${}_{[0,\,+0.5]}$} & $2$ & \textcolor{gray}{$-0$} & \textcolor{gray}{$.1$} & \textcolor{gray}{${}_{[-0.6,\,0]}$} \\
\addlinespace[3pt]
Wavelet denoising & levels $L$ & $4$ & $\{3$, $4$, $5\}$ & -- & \textcolor{gray}{$0$} &  & \textcolor{gray}{${}_{[0,\,0]}$} & $3$ & \textcolor{gray}{$0$} &  & \textcolor{gray}{${}_{[0,\,0]}$} \\
\addlinespace[3pt]
\multirow[t]{2}{*}{\acrshort{crr}} & threshold $\tau$ & $6$ & $\{4$, $6$, $8$, $10\}$ & $6$ & \textcolor{gray}{$0$} &  & \textcolor{gray}{${}_{[0,\,+0.3]}$} & $10$ & $-1$ & $.3$ & ${}_{[-2.6,\,-0.5]}$ \\
 & neighbor half-width $m$ & $3$ & $\{2$, $3$, $5\}$ & $5$ &  &  & $5$ &  &  \\
\addlinespace[3pt]
\acrshort{gcu} & requested rank $\rho$ & $16$ & $\{8$, $16$, $32$, $64\}$ & $64$ & $\mathbf{+1}$ & $\mathbf{.5}$ & ${}_{[+0.3,\,+3.2]}$ & -- & \textcolor{gray}{$0$} &  & \textcolor{gray}{${}_{[-0.3,\,0]}$} \\
\addlinespace[3pt]
\multirow[t]{2}{*}{\acrshort{lvse}} & regions $R$ & $16$ & $\{8$, $16$, $24$, $32\}$ & $24$ & \textcolor{gray}{$+0$} & \textcolor{gray}{$.1$} & \textcolor{gray}{${}_{[0,\,+0.4]}$} & $32$ & $-0$ & $.3$ & ${}_{[-1.0,\,-0.1]}$ \\
 & per-region rank $\kappa$ & $4$ & $\{2$, $4$, $6$, $8\}$ & $6$ &  &  & $4$ &  &  \\
\addlinespace[3pt]
Average pooling & window and stride $q$ & $5$ & $\{2$, $3$, $5$, $10$, $20\}$ & $2$ & \textcolor{gray}{$0$} &  & \textcolor{gray}{${}_{[0,\,+0.1]}$} & $2$ & \textcolor{gray}{$-0$} & \textcolor{gray}{$.2$} & \textcolor{gray}{${}_{[-0.5,\,0]}$} \\
\addlinespace[3pt]
Decimation & stride $q$ & $5$ & $\{2$, $3$, $5$, $10$, $20\}$ & $3$ & \textcolor{gray}{$+0$} & \textcolor{gray}{$.1$} & \textcolor{gray}{${}_{[0,\,+0.3]}$} & $2$ & \textcolor{gray}{$-0$} & \textcolor{gray}{$.1$} & \textcolor{gray}{${}_{[-0.6,\,0]}$} \\
\bottomrule
\end{tabularx}
\end{table*}

Against the order with the default values, a recipe moves by a median of one place in regression and two in classification.
A model's best recipe changes in 5 of 108 classification and 1 of 96 regression cases.
In classification three of the changes concern XGBoost, whose best recipe \texttt{all} gives way to \texttt{sg\_d1\_snv}, \texttt{emsc} or \texttt{lvse} with the best values of the first derivative, \gls{emsc} or \gls{lvse}; the first derivative also moves \texttt{sg\_d1\_snv} ahead of \texttt{wavelet\_bc\_snv} for \gls{rf}, and \gls{emsc} moves \texttt{emsc} ahead of \texttt{prep\_ensemble} for \gls{gbm}.
In regression the best \gls{emsc} values make \texttt{emsc} the best recipe of \gls{knn} in place of \texttt{bc\_sg\_snv}.

\section{Spectral quality}
\label{sec:spectral_quality}
\label{sec:appendix_quality_results}

\begin{figure}[tbp]
\centering
\includegraphics[width=\linewidth]{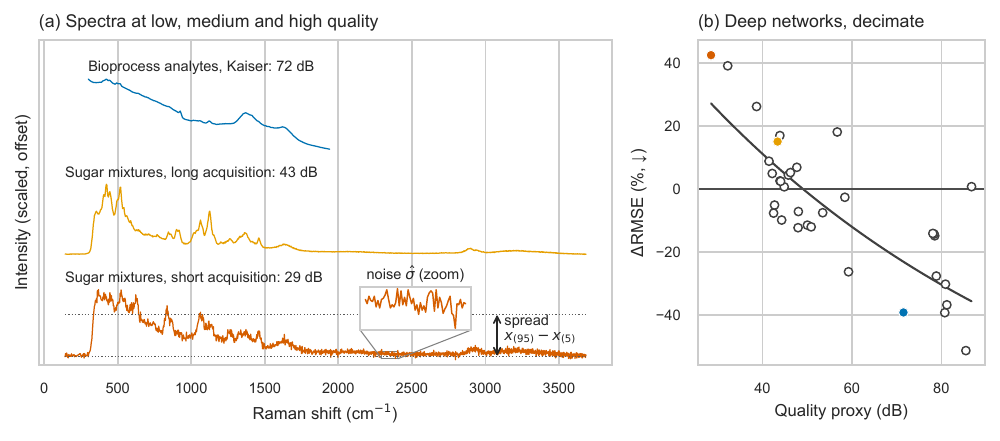}
\caption{\textbf{The quality proxy compares the spread of a spectrum with its noise; for some model families a recipe's gain grows with it, as for the deep networks with \texttt{decimate}.}
(a) One spectrum from each of three datasets of low, medium and high quality proxy (\cref{eq:quality_proxy}).
On the lowest-quality spectrum, the dotted lines mark the 5th and 95th percentiles of the intensities, whose distance is the spread, and the zoom shows the channel-to-channel noise.
(b) Change in \gls{rmse} ($\Delta$\gls{rmse}) of the deep networks with \texttt{decimate} against \texttt{none} per regression dataset, against the dataset's quality; the fitted lines fall because the recipe helps more on cleaner spectra.
}
\label{fig:quality_proxy}
\end{figure}

\paragraph{Quality proxy}
If a recipe mainly removes noise, it should help more on noisy spectra; if it needs a clear signal to work on, it should help more on clean ones.
This check asks whether a recipe's gain over \texttt{none} changes with the quality of a dataset's spectra.
Most datasets come without a noise measurement, so quality is estimated from the spectra themselves (\cref{fig:quality_proxy}a).
For a spectrum $\mathbf{x}$, the proxy divides the spread of its intensities by its channel-to-channel noise, in decibels:
\begin{equation}
  q = 20 \log_{10} \frac{x_{(95)} - x_{(5)}}{\hat{\sigma}},
  \qquad
  \hat{\sigma} = \frac{\operatorname{MAD}(\boldsymbol{\Delta})}{0.6745\,\sqrt{2}},
  \label{eq:quality_proxy}
\end{equation}
where $x_{(95)}$ and $x_{(5)}$ are the 95th and 5th percentiles of the intensities, and $\boldsymbol{\Delta}$ and $\operatorname{MAD}$ are the first differences and the median absolute deviation of \cref{eq:appendix_crr}.
If the noise is white with standard deviation $\sigma$, the difference of two neighboring channels has standard deviation $\sqrt{2}\,\sigma$, the basis of the first-difference noise estimate of \citet{rice_bandwidth_1984}.
Raman bands change little from one channel to the next and cosmic-ray spikes affect only a few differences, so the median absolute deviation, divided by 0.6745 to estimate a standard deviation, measures the noise and not the bands.
A dataset's quality is the median of $q$ over its spectra.

For each recipe and model family, the gain over \texttt{none} is averaged per dataset, and a straight line is fitted through the datasets' gains against their quality; its slope is the change in gain per 10~dB (\cref{fig:quality_proxy}b).
The line is fitted within each application domain, so that a domain whose datasets are both cleaner and easier does not produce a slope on its own, and its interval comes from resampling datasets.
With 25 recipes, five model families and two task types, this gives 250 slopes.

Of the 250 slopes, 32 are significant, more than twice the 12 expected by chance if no slope were real.
Their signs differ: in 25 the recipe helps more on cleaner spectra, in seven on noisier ones, six of them tree ensembles in regression with recipes that contain \gls{snv}.
The significant slopes come from all five model families.

\paragraph{Acquisition time}
The Sugar source measured the same mixtures at high \gls{snr} (5~s) and low \gls{snr} (0.5~s), for four regression targets.
It uses the benchmark fits of all models on both acquisitions.
For every model, recipe and target, the contrast is the recipe's change in \gls{rmse} against \texttt{none} on the low-\gls{snr} acquisition relative to that on the high-\gls{snr} one, negative when the recipe helps more on the noisier spectra.

The sign of the contrast depends on the model, and the contrast cannot be attributed to spectral quality alone: the low-\gls{snr} acquisition also has four times as many spectra, which cannot be matched without mixture identifiers.
The two acquisitions differ by 15~dB in the quality proxy, and over the 1{,}400 model--recipe--target configurations the median contrast is $-3.6$\%, negative in 57\% of them.
It is strongest for \gls{pls}, \gls{pcr} and ridge (median $-51$\%), whose error the median recipe triples on the high-\gls{snr} acquisition and raises by 39\% on the low-\gls{snr} one.
It is also negative for the deep networks and for three of the four \glspl{tfm}, but positive for the tree ensembles and \gls{knn}.

\paragraph{Averaging spectra of one sample}
Averaging spectra of the same sample raises the \gls{snr} per sample but leaves fewer spectra to train on.
For replicate spectra from one instrument, groups are spectra with identical target values; ten datasets have dense groups, with 33 regression targets.
The \numStudyOneRegModels{} regression models are fitted on raw spectra and on group means under \texttt{none}, \texttt{emsc} and \texttt{prep\_ensemble}.
Both arms are scored per group, the raw arm on its predictions averaged within each group, and the effect is the change in \gls{rmse} of the averaged arm against the raw arm.
For spectra of one sample from different instruments, the 44 mixtures that \citet{lange2025comparing} measured on all eight spectrometers are averaged over 1, 2, 4 or 8 instruments, with three regression targets and all \numRecipes{} recipes.

\begin{figure}[tbp]
\centering
\includegraphics[width=\linewidth]{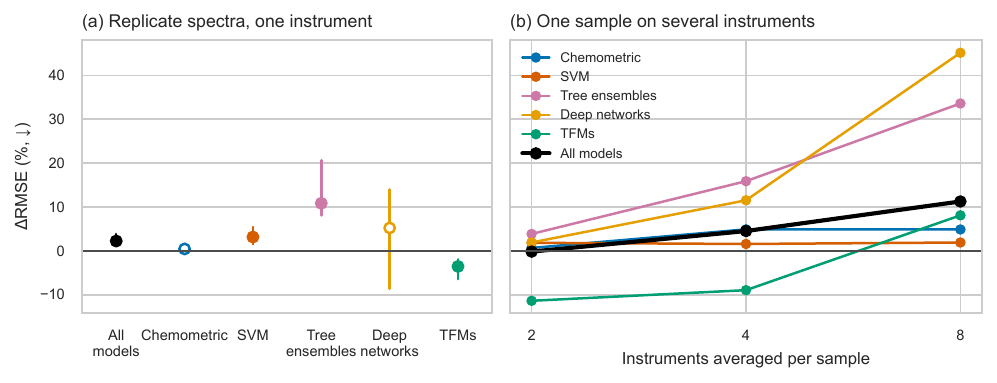}
\caption{\textbf{Averaging spectra before modeling is worse than averaging the predictions for every model family except the \glspl{tfm}, most for the tree ensembles and with more instruments.}
$\Delta$\gls{rmse}: change in \gls{rmse} of a model trained on averaged spectra against the same model trained on the single spectra with its predictions averaged over the same spectra, both scored on the averaged unit; positive: averaging the spectra is worse.
(a) Replicate spectra of one instrument, ten datasets: median over (model, recipe, target) with its 95\% dataset-clustered bootstrap interval, filled where the interval excludes zero.
(b) Spectra of one sample from two, four or eight instruments, three targets of one mixture design: medians, without intervals.
}
\label{fig:averaging}
\end{figure}

A group holds 2 to 5 replicates on average.
Averaging the spectra gives a median of 2.2\% higher \gls{rmse} than averaging the predictions (95\% interval 1.1 to 3.8\%), under each recipe and on all ten datasets (\cref{fig:averaging}a).
Averaging the predictions itself lowers \gls{rmse} by 4.3\% (3.1 to 6.8\%) against single predictions.
The tree ensembles lose most, 10.8\%, and the chemometric models are about unaffected, plausibly because the averaged arm trains on 2 to 5 times fewer rows.
The \glspl{tfm} are the exception: averaged spectra lower their \gls{rmse} by 3.6\% (1.9 to 6.5\%), most for Kumo (15.9\%).

Across instruments, scored per sample, a model trained on spectra averaged over two instruments does better than one trained on single spectra (median 6.2\% lower \gls{rmse}), but averaging four or eight does not (0.1 and 11.2\% higher).
Against averaging the predictions over the same instruments, averaged spectra are about equal at two instruments (0.2\% lower \gls{rmse}) and worse at four and eight, by 4.5 and 11.2\% (\cref{fig:averaging}b).
Again only the \glspl{tfm} gain from averaged spectra, by 11.4\% at two and 9.0\% at four instruments.

\section{Spectral regions}
\label{sec:source_regions_setup}

The checks use controlled, source-defined spectral intervals; no interval is inferred or generalized to another dataset.
The Microgel and Sugar region checks are model-input crops, in which the model only sees the restricted channels, whereas the \gls{msc} fitting-region check estimates \gls{msc} coefficients on a restricted interval but applies the correction to the complete spectrum in both arms.

\subsection{Microgel fingerprint region}
\label{sec:results_microgel_fp}

This check asks whether a model does better with only the fingerprint region than with the full spectrum, and whether the answer depends on the recipe.
It uses two variants of the Microgel dataset with the same 235 spectra, both the provider's exports without its baseline correction and normalization: the full spectrum from 100 to 3425~cm$^{-1}$ (\texttt{microgel\_\allowbreak{}size\_\allowbreak{}raw\_\allowbreak{}global}, a benchmark dataset, \cref{tab:datasets}) and the fingerprint region from 800 to 1850~cm$^{-1}$ (\texttt{microgel\_\allowbreak{}size\_\allowbreak{}raw\_\allowbreak{}fingerprint}).
The fingerprint variant is fitted like the benchmark datasets, on the same folds as the global variant, and compared with the global variant's benchmark fits.
For every recipe and model, the effect is the change in \gls{rmse} of the fingerprint input against the full spectrum, negative when the fingerprint input is better; with one dataset the results are descriptive, without intervals.

On this dataset cropping to the fingerprint region does not help in general; its effect depends on the model and on the recipe.
Over the 364 recipe--model configurations the median change in \gls{rmse} is $+1.1$\%, and the fingerprint input has the lower \gls{rmse} in 133 of them.
The \glspl{tfm} lose most, by a median of 4.9\%, and Kumo under every recipe, whereas the \gls{svm} gains under 24 of the 26 recipes, by a median of 1.5\%.
Ridge and \gls{pls} lose when the baseline is corrected first: the ridge error rises by 39 to 108\% under seven of the nine recipes that combine baseline correction with \gls{snv} or \gls{msc}, and the \gls{pls} error by 2 to 25\% under every recipe with baseline correction except \texttt{all} and \texttt{prep\_ensemble}.

\subsection{Sugar spectral range}
\label{sec:results_sugar_region}

This check asks the same for the 400--1800~cm$^{-1}$ input interval that Sugar's source pipeline defines, a factor distinct from the acquisition-time contrast.
Global and restricted input are each evaluated on both acquisitions and the four Sugar targets with the \numStudyOneRegModels{} regression models.
The region benefit is defined as for Microgel, with the restricted input in place of the fingerprint input; with four targets from one source the results are descriptive, without intervals.

The effect of the restricted range depends on the model and on the acquisition.
In the median it raises \gls{rmse} by 3.6\% at high \gls{snr} and 0.3\% at low \gls{snr}, and it lowers it in 43\% and 49\% of the 1{,}400 model--recipe--target configurations of each acquisition (\texttt{prep\_ensemble} is left out, because its blocks run without the crop).
\Gls{pls} and \gls{pcr} lose 15 to 42\%, ridge 21\% at high \gls{snr}, the \gls{svm} 15 to 18\% and ReZeroNet 4 to 5\%, whereas the tree ensembles, \gls{knn} and DeepCNN change by at most 3.4\%.
The \glspl{tfm} gain on the low-\gls{snr} acquisition, by a median of 8.4\% (Kumo by 17\%, RamanPFN by 12\%), but at high \gls{snr} TabPFN-3.5 loses 61\%.
The \gls{svm}, which gained slightly from the Microgel fingerprint input under every recipe, loses here.

\subsection{\texorpdfstring{\acrshort{msc}}{MSC} fitting region}
\label{sec:results_lange_msc}

This check asks whether \gls{msc} is better estimated on a nominally peak-free interval than on the whole spectrum.
\Gls{msc} offset and slope are fitted either on the full spectrum or on the nominally peak-free 1500--2000~cm$^{-1}$ interval, and the correction is then applied to the complete spectrum in both arms.
It uses the eight regression targets of the bioprocess substrate-mixture dataset of \citet{lange2026deep}, with plain \gls{msc} and \gls{bc}+\gls{sg}+\gls{msc} as contexts.
Each variant is compared with the full-spectrum fit and with \texttt{none} by the change in \gls{rmse} for the same model and target.

On this dataset the peak-free interval is not a better place to estimate the scatter correction than the whole spectrum.
The restricted fit raises \gls{rmse} by a median of about 2\% over the \numStudyOneRegModels{} regression models, and it is worse on seven of the eight targets for plain \gls{msc} (sign test $p = 0.070$) and on all eight for \gls{bc}+\gls{sg}+\gls{msc} ($p = 0.008$).

\section{Compute resources}
\label{sec:appendix_compute}
\newcommand{\computeFits}{451{,}219}
\newcommand{\computeHours}{15{,}008}
\newcommand{\computeSweepShare}{69}
\newcommand{\computeTreeShare}{69}
\newcommand{\computeGpuHours}{1{,}447}

\label{sec:hardware}
The CPU fits ran on AMD EPYC 7452 processors and GPU fits on NVIDIA A100 80~GB GPUs.
\Cref{tab:compute_resources} gives the training time by analysis.

\begin{table}[htbp]
\centering
\caption{\textbf{The parameter sweep takes most of the 15{,}008 training hours (69\%), and the benchmark about 16\%.}
Only fits whose results enter a reported analysis are counted, each once.
A fit is one training run of a (model, recipe or parameter variant, target, fold or seed) configuration; hours are summed wall-clock training times (all bag folds), without queueing, data loading or failed attempts.
Other checks: tuned model hyperparameters, replicate and cross-instrument averaging, and the spectral-quality and spectral-region checks.}
\label{tab:compute_resources}
\small
\begin{tabular}{lrrr}
\toprule
Analysis & Fits & CPU hours & GPU hours \\
\midrule
Benchmark & 129,781 & 1,227 & 1,191 \\
Parameter sweep & 237,582 & 10,418 & -- \\
Other checks & 83,856 & 1,916 & 256 \\
\midrule
Total & 451,219 & 13,561 & 1,447 \\
\bottomrule
\end{tabular}
\end{table}

\end{document}